%% file: main.tex
\documentclass[a4paper,fleqn]{cas-sc}

\usepackage[authoryear]{natbib}

\usepackage{amsmath,amssymb}
\usepackage{booktabs}
\usepackage{multirow}
\usepackage{graphicx}
\usepackage{xspace}
\usepackage{url}
\usepackage{placeins}
\usepackage{tabularx}
\usepackage{tabularray}

\newcommand{\method}{MedSliM\xspace}

\newcommand{\figref}[1]{Fig.~\ref{#1}}
\newcommand{\subfigref}[2]{Fig.~\ref{#1}#2}
\newcommand{\tableref}[1]{Table~\ref{#1}}
\newcommand{\secref}[1]{Section~\ref{#1}}
\newcommand{\eqnref}[1]{Eq.~\eqref{#1}}

\newcommand{\appref}[1]{Appendix~\ref{#1}}

\usepackage{medslim-cas-fonts}
\RenewDocumentCommand{\printorcid}{}{}

\begin{document}
\let\WriteBookmarks\relax
\def\floatpagepagefraction{1}
\def\textpagefraction{.001}

\shorttitle{Model-agnostic 2D-to-3D medical representation learning}
\shortauthors{Chang et al.}

\title[mode=title]{MedSliM: Adaptive Routing of Heterogeneous 2D Foundation Model Features for Volumetric Representation Learning in Medicine}

\author[1]{Chia-Hao Chang}
\author[1,2]{Patrick Wienholt}
\author[1,2]{Daniel Truhn}
\author[1,2]{Dennis Eschweiler}

\affiliation[1]{organization={Lab for Artificial Intelligence in Medicine, Department of Diagnostic and Interventional Radiology, University Hospital RWTH Aachen},
            city={Aachen},
            country={Germany}}
\affiliation[2]{organization={Department of Diagnostic and Interventional Radiology, University Hospital RWTH Aachen},
            city={Aachen},
            country={Germany}}


\begin{abstract}
Foundation models (FMs) for volumetric medical imaging exist as two-dimensional (2D) image encoders that process slices and three-dimensional (3D) volume encoders that process voxel data directly.
Pretraining directly on 3D volumes is computationally demanding, and differences in anisotropy and resolution between pretraining and downstream data can complicate transfer. 
Many pretrained 2D FMs already provide informative slice features, but choosing which encoder to use for a given diagnostic task remains challenging. 
We introduce MedSliM, a self-supervised framework that learns volume representations from precomputed slice features of multiple frozen 2D FMs. 
MedSliM adaptively weights features from different FM subsets at each slice, models the slice sequence, and aligns representations of the same volume through contrastive pretraining.
At inference, MedSliM can aggregate features from FMs excluded from pretraining.
In this study, we pretrain MedSliM separately by modality and evaluate each model within its respective domain on knee MRI (MRNet, kneeMRI, SKM-TEA) and chest CT (CT-RATE, RadChestCT, COVID-CT-MD).
On external RadChestCT, classifiers trained on CT-RATE reach a mean macro area under the receiver operating characteristic curve (AUROC) of 0.702 without refitting, above CT-CLIP and 3DINO and comparable to a supervised slice-based baseline (0.694).
On kneeMRI and COVID-CT-MD, MedSliM's highest scores are obtained by aggregating features from an FM excluded from pretraining.
MedSliM's best observed results by AUROC show nominally higher mean macro AUROC and lower estimated downstream emissions than 3DINO, a 3D FM baseline, on the same hardware.
These findings support feature-space pretraining as a way to reuse existing 2D FMs across volumetric diagnostic tasks.
\end{abstract}

\begin{highlights}
\item Model-agnostic learning converts heterogeneous 2D features into 3D representations.
\item Self-supervised pretraining learns reusable aggregation without diagnostic labels.
\item Feature reuse supports efficient diagnostic transfer across tasks and cohorts.
\end{highlights}


\maketitle

\input{sections/01_introduction}
\input{sections/02_related_work}
\input{sections/03_method}
\input{sections/04_experiment_setup}
\input{sections/05_results}

\input{sections/06_discussion}
\input{sections/07_conclusion}

\section*{Data availability}
\noindent
The datasets used in this study are available from the following sources:
\href{https://stanfordmlgroup.github.io/competitions/mrnet/}{MRNet},
\href{https://fastmri.med.nyu.edu/}{fastMRI},
KMAR-50K (\href{https://data.mendeley.com/datasets/xw7mrg7ntg/6}{Part 1}
and \href{https://data.mendeley.com/datasets/95w9f5tzz8/6}{Part 2}),
\href{https://nda.nih.gov/oai}{OAI},
\href{https://www.kaggle.com/competitions/rsna-knee-abnormality-detection}{RSNA Knee Abnormality Detection},
\href{https://zenodo.org/records/14789903}{kneeMRI},
\href{https://aimi.stanford.edu/datasets/skm-tea-knee-mri}{SKM-TEA},
\href{https://huggingface.co/datasets/ibrahimhamamci/CT-RATE}{CT-RATE},
\href{https://zenodo.org/records/6406114}{RadChestCT}, 
and \href{https://figshare.com/collections/COVID-CT-MD_COVID-19_Computed_Tomography_CT_Scan_Dataset_Applicable_in_Machine_Learning_and_Deep_Learning/5129081}{COVID-CT-MD}.
Dataset access is subject to the providers' registration, approval, licensing, and data-use requirements, where applicable.

\section*{Code availability}
\noindent
The pretrained MedSliM model and source code are publicly available via GitHub at \href{https://github.com/gary8564/MedSliM}{https://github.com/gary8564/MedSliM}.

AI coding assistants (Sonnet 5.5 and GPT-6.1) helped revise data-preprocessing scripts and debug code, while the core MedSliM architecture was implemented primarily by the authors.
The authors reviewed and edited the AI-assisted code and retain responsibility for the implementation and reported results.

\section*{CRediT authorship contribution statement}
\noindent
\textbf{Chia-Hao Chang:} Conceptualization, Methodology, Software, Validation, Formal analysis, Investigation, Data curation, Visualization, Writing -- original draft.\\
\textbf{Patrick Wienholt:} Conceptualization, Methodology, Supervision, Writing -- review \& editing.\\
\textbf{Daniel Truhn:} Resources, Supervision, Writing -- review \& editing.\\
\textbf{Dennis Eschweiler:} Conceptualization, Methodology, Supervision, Project administration, Writing -- review \& editing.

\section*{Funding}
\noindent
This research project was funded by the START-Programme of the Faculty of Medicine RWTH Aachen University (117/24) and by the German Federal Ministry of Research, Technology and Space (TRANSFORM LIVER - 031L0312C).

\section*{Declaration of generative AI and AI-assisted technologies in the manuscript preparation process}
\noindent
During the preparation of this work, the authors used Gemini (Google) and Claude (Anthropic) to proofread the manuscript, check the consistency of numbers and claims between text, tables, and figures, and revise the phrasing. After using these tools, the authors reviewed and edited the content as needed and take full responsibility for the content of the published article.

\section*{Declaration of competing interest}
\noindent
D.T. holds shares in StratifAI GmbH, Germany, and Synagen GmbH, Germany, and has received honoraria for lectures from AstraZeneca, Bayer, Boehringer Ingelheim, Debiopharm, GE HealthCare, Gilead, medtastic, MSD, Orthomol, Pfizer, Philips, and Roche.
All other authors declare that they have no competing interests.

\section*{Acknowledgements}
\noindent
The authors gratefully acknowledge the computing time provided to them at the NHR Center NHR4CES at RWTH Aachen University (project number p0021834). This is funded by the Federal Ministry of Research, Technology and Space, and the state governments participating on the basis of the resolutions of the GWK for national high performance computing at universities (www.nhr-verein.de/unsere-partner). 

\input{supplement/supplement}

\bibliographystyle{cas-model2-names}
\bibliography{references}

\end{document}

%% file: sections/01_introduction.tex
\section{Introduction}
\label{sec:introduction}
Foundation models (FMs) have become an important paradigm in medical image analysis, providing reusable pretrained representations for downstream tasks such as classification, segmentation, detection, and image registration \citep{ZHANG2024102996, RAJENDRAN2027104293}. 
As pretrained FMs continue to proliferate, however, selecting an appropriate representation has become increasingly non-trivial. 
Pretrained FMs available for medical imaging differ substantially in how their representations are learned.
Some originate from general-domain image pretraining, others from increasingly specialized medical or radiological data, while multimodal models additionally exploit paired image–text supervision \citep{Paschali_2025}. 
Transfer performance can in turn vary with model architecture, pretraining data and objective, and the amount of downstream supervision \citep{HOSSEINZADEHTAHER2025103487}. 
Recent comparisons further indicate that no single representation is consistently optimal.
Domain-specific pretraining can be advantageous when source and target distributions are closely aligned, or supervision is limited, whereas broader pretraining can remain competitive under larger domain shifts or stronger downstream supervision \citep{Napravnik2025LessonsLF, Li2025FromET}. 
The performance variance caused by the choice of frozen representation can even exceed that introduced by the downstream classifier itself \citep{Li2025FromET}.
This suggests a generalization–specialization trade-off and motivates approaches that can exploit complementary FM representations rather than committing to a single encoder a priori.

Extending pretrained representations to volumetric computed tomography (CT) and magnetic resonance imaging (MRI) introduces an additional representation challenge, as models must capture information both within individual slices and across the through-plane dimension.  
Existing approaches broadly address this challenge by operating directly on three-dimensional image volumes, or by processing two-dimensional slices individually and subsequently integrating information across them \citep{Li20262D2O}.
The former underlies volumetric foundation models such as 3DINO \citep{xu2025_3dino}, which learns representations directly from 3D medical images through large-scale self-supervised pretraining. 
Large-scale 3D pretraining, however, requires substantial data and computational resources.
Heterogeneous clinical acquisition and reconstruction protocols can yield substantial variation in voxel spacing, anisotropy, and through-plane extent, creating geometric differences between pretraining and downstream volumes \citep{xu2025_3dino, claessens2026scalingselfsupervisedcrossmodalpretraining}.
The latter instead preserves 2D image encoding while introducing mechanisms for volume-level aggregation  \citep{Bien2018DeeplearningassistedDF, Draelos_2021}.

More recent work has extended this slice-based approach by reusing representations from pretrained 2D FMs, providing a complementary route to volumetric modeling without requiring a dedicated volumetric FM to be pretrained from scratch \citep{M_ller_Franzes_2025}.
Such approaches demonstrate that strong 2D FM representations can be transferred to volumetric imaging through learned inter-slice aggregation. 
However, the resulting volume representation remains tied to a single pretrained visual encoder and therefore to a single representation space. 
Consequently, the choice among FMs with different pretraining domains and objectives must still be made before volumetric representation learning begins.

Feature-space learning across multiple FMs offers a possible way to relax this constraint. 
In computational pathology, COBRA \citep{lenz2025cobra} demonstrated that embeddings produced by different pretrained FMs can serve as alternative feature-space views for self-supervised slide-level representation learning. 
In radiology, related strategies have combined dedicated 2D and 3D encoders \citep{shi2025med2e32denhanced3dmedical}, or adapted a single pretrained 2D FM to volumetric tasks using task-specific supervision \citep{liu2026revisiting2dfoundationmodels}.
To the best of our knowledge, no prior work has combined self-supervised volume-level representation learning from multiple frozen 2D FMs with adaptive per-slice weighting and sequence modeling over the resulting ordered slice representations.

\begin{figure}[pos=htbp]
    \centering
    \includegraphics[width=\linewidth]{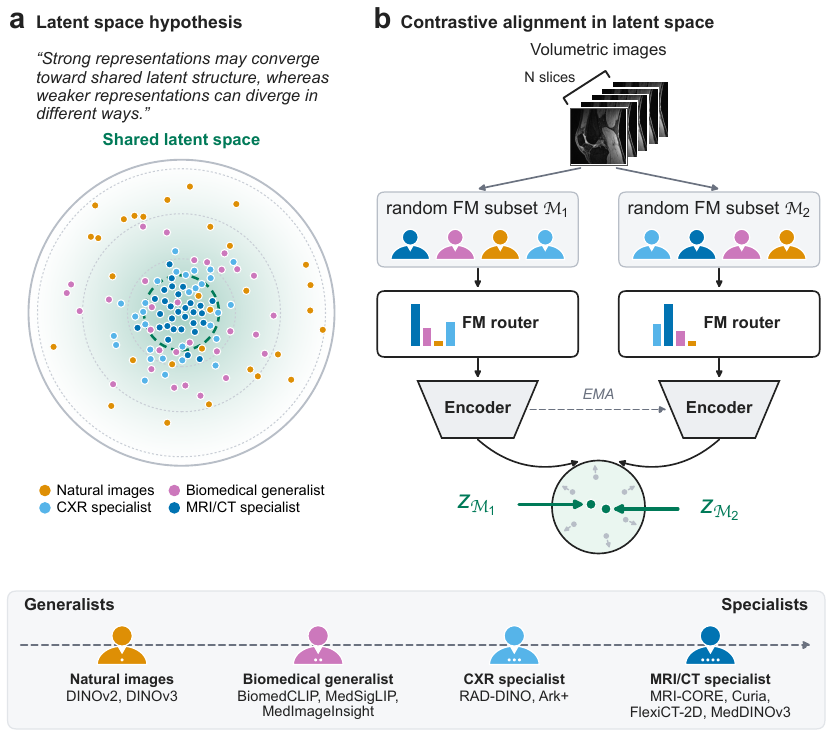}
    \caption{%
    \textbf{Motivation behind MedSliM.}
    \textbf{(a)} Schematic FM representations illustrate the conceptual latent-space motivation. Points represent feature embeddings of the same data sample produced by different FMs, and colors indicate the FM groups listed in the bar below the panels, ordered from generalist to specialist models. This motivates combining general-purpose and domain-specific feature spaces rather than selecting a single representation a priori.
    \textbf{(b)} Conceptual MedSliM pretraining, where different FMs provide complementary feature-space views that contrastively learn and align at the volume level.
    }
    \label{fig:motivation_overview}
\end{figure}

To address this gap, we introduce \method\ (\underline{Med}ical \underline{Sli}ce-level Representation Learning with \underline{M}amba), a self-supervised framework that learns volume-level representations from the slice features of multiple pretrained 2D FMs. 
Building on the feature-space self-supervision of COBRA \citep{lenz2025cobra}, MedSliM learns how strongly each FM should contribute to the representation of each slice and subsequently models context across the ordered slice sequence to obtain a single volume representation. 
In this way, MedSliM can draw on complementary representations learned by general-purpose and domain-specific FMs within a unified volumetric representation, rather than requiring one representation source to be selected in advance. 
The design is motivated by the hypothesis that heterogeneous medical observations may reflect a shared underlying representation \citep{Patel2025LatentSpace}.
Figure~\ref{fig:motivation_overview} illustrates the motivation behind MedSliM and the proposed idea.

Our main contributions are as follows:
\begin{itemize}
    \item We introduce an adaptive multi-FM framework for volumetric medical representation learning, in which the contribution of each pretrained encoder is learned at the slice level rather than fixed in advance or restricted to a single FM.

    \item We propose an FM-subset pretraining strategy for ordered radiological volumes, in which the same slices are encoded with different sets of FMs, so that positive views differ in feature space but not in anatomy.

    \item We evaluate MedSliM on volumetric knee-MRI and chest-CT classification tasks against other slice-based and direct 3D baselines and analyze key design choices, including slice correspondence between contrastive views, adaptive FM routing, downstream pooling, and single- versus multi-FM inference.
\end{itemize}

%% file: sections/02_related_work.tex
\section{Related work}
\label{sec:related}

\subsection{Foundation models for medical image representation learning}
\label{sec:related_fm}

Pretraining modality and degree of domain specialization are two major dimensions along which medical imaging foundation models (FMs) differ.
In terms of the pretrained data modality, current approaches include vision-only FMs and multi-modal FMs trained jointly on images and other modalities, most commonly paired text, as in vision--language models \citep{RAJENDRAN2027104293,Paschali_2025}. 
With respect to domain specialization, pretraining may range from general-domain data, broad
biomedical collections, to modality-, anatomy-, and task-specific cohorts \citep{ZHANG2024102996}. 
For instance, BiomedCLIP \citep{zhang2025biomedclipmultimodalbiomedicalfoundation} learns vision--language representations from large-scale biomedical figure--caption pairs collected from scientific literature, MedSigLIP \citep{sellergren2026medgemmatechnicalreport} adapts vision--language pretraining to diverse medical image--text data, and RAD-DINO \citep{perezgarcia2025raddino} specializes self-supervised visual pretraining to chest radiographs. 
Ark$^+$ \citep{MA2026103828}, on the other hand, employs a different pretraining strategy, using heterogeneous supervised learning across multiple CXR datasets with differently defined labels to accumulate and reuse expert knowledge. 
These differences in data, supervision, and specialization lead to substantially different representation spaces.

As outlined in \secref{sec:introduction}, no single pretrained representation is consistently optimal across downstream settings, which motivates moving beyond committing to a single FM a priori and instead considering how information from distinct pretrained feature spaces can be exploited jointly.

\subsection{Volumetric and slice-based representation learning}
\label{sec:related_volume}

Native 3D representation learning offers a direct way to capture spatial context in volumetric medical images.
Early approaches such as SwinUNETR~\citep{tang2022selfsupervisedpretrainingswintransformers} demonstrated the value of self-supervised volumetric pretraining for 3D medical image analysis, while recent methods have substantially increased its scale and scope. 
VoCo~\citep{Wu2024VoCoAS} learns geometric context from large CT collections. 
3DINO~\citep{xu2025_3dino} extends self-distillation to nearly 100,000 multi-organ and multi-modal 3D scans. Triad~\citep{WANG2026103992} develops MRI-specific representations from more than 100,000 volumes. 
CT-CLIP~\citep{hamamci2026ctrate} further extends volumetric pretraining to vision--language learning by aligning 3D CT scans with radiology reports. 
These studies demonstrate the growing capability of representation learning directly from volumetric inputs.

This capability, however, comes with substantial computational and geometric challenges.
Extending modern self-supervised pipelines to volumetric inputs requires considerably greater memory and computation \citep{xu2025_3dino}. 
For 3D Transformers, the problem is amplified because reducing the 3D patch size rapidly increases the token sequence and hence the cost of self-attention.
FM-HCT~\citep{Zhu20253DFM} demonstrates this trade-off empirically, with smaller 3D patches improving downstream performance at substantially increased computational cost.
SPECTRE~\citep{claessens2026scalingselfsupervisedcrossmodalpretraining} likewise identifies extreme token scaling and geometric anisotropy as central challenges to whole-volume Transformer modelling and addresses them through separate local and global volumetric Transformers. 
Beyond computation, such methods must additionally accommodate substantial variation in voxel spacing and through-plane resolution across clinical volumes from different acquisition protocols \citep{xu2025_3dino,claessens2026scalingselfsupervisedcrossmodalpretraining}.

To address these challenges, an alternative is to factorize volumetric learning into 2D slice encoding followed by volume-level aggregation. 
MRNet~\citep{Bien2018DeeplearningassistedDF} provides an early example, processing MRI slices with an ImageNet-pretrained CNN and aggregating their features by max pooling. 
Subsequent methods explicitly model relationships across slices. 
CNN--LSTM architectures encode individual CT slices through CNN and process their embeddings as an ordered sequence to capture inter-slice dependencies via LSTM \citep{Burduja2020AccurateAE}, while M3T~\citep{jang2022m3t} combines pretrained 2D and native 3D features with Transformer-based reasoning across multiple slices and anatomical planes. 
These approaches illustrate the progression from simple slice pooling toward explicit modelling of through-plane context.

The availability of increasingly capable pretrained 2D FMs has made this decomposition increasingly attractive by providing richer slice-level representations. 
Medical Slice Transformer (MST) \citep{M_ller_Franzes_2025}, for example, combines DINOv2 features extracted from individual CT or MRI slices with Transformer-based inter-slice modeling for classification tasks. 
Curia~\citep{dancette2025curia} extends a radiology-specific 2D FM to volumetric tasks through pooling or cross-attention. 
AnyMC3D~\citep{liu2026revisiting2dfoundationmodels} decouples in-plane representation learning from through-plane reasoning using lightweight adaptation and attention-based aggregation.
A related direction is to adapt slice representations conditionally before volume-level aggregation.
For head CT classification, \citet{yoo2026specializingfoundationmodelsmixture} apply a mixture of low-rank adaptation experts to slice features extracted by a single pretrained 2D FM, with input-dependent routing before attention-weighted pooling into a volume representation.

This slice-based volume aggregation concept has also been extended to multimodal learning.
RadCLIP~\citep{Lu2025RadCLIP} couples a 2D radiological image encoder with an attention-based slice-pooling adapter and pretrains the resulting volumetric representation through image--text contrastive learning. 
MS-VLM~\citep{lee2026msvlm} similarly constructs volumetric representations from pretrained 2D slice features while explicitly modelling their through-plane dependencies for volumetric vision--language reasoning. 
Med-2E3~\citep{shi2025med2e32denhanced3dmedical} instead follows a hybrid strategy, combining a pretrained 2D image encoder with a separate 3D encoder and uses text-guided inter-slice weighting to aggregate the 2D features before fusing them with the 3D representation for report generation and visual question answering. 
~\citet{yoo2026specializingfoundationmodelsmixture} take a different task-specific approach, adapting individual pretrained FMs for head CT classification through an input-dependent mixture of low-rank experts before volume-level attention pooling.

Together, these studies show that strong pretrained 2D representations can support volumetric learning without requiring the entire visual representation to be learned directly from 3D inputs. 
They also demonstrate that the way slice representations are adapted, contextualized, and aggregated is itself an important modelling choice.

Recent work has also questioned which two-dimensional views should represent a volume.
Raptor~\citep{an2025raptorscalabletrainfreeembeddings} extracts patch-level FM features from orthogonal cross-sections and compresses them into compact, training-free volume embeddings, whereas TomoGraphView~\citep{KIECHLE2026104174} samples omnidirectional cross-sections and explicitly models their spatial relationships with a graph neural network.
These studies broaden the 2D-to-3D design space from aggregation alone to the selection and spatial organization of views. 
Most such approaches, however, still begin from a single pretrained representation space. 
Given that different FMs encode distinct and potentially complementary information, as discussed in Section~\ref{sec:related_fm}, an important remaining question is how heterogeneous FM feature spaces can be integrated within a unified volumetric representation.

\subsection{Learning from multiple foundation-model feature spaces}
\label{sec:related_multifm}

The growing diversity of pretrained FMs has motivated approaches that integrate multiple feature spaces rather than selecting a single representation source. 
BioFuse~\citep{Hossain2026BioFuseAE} selects task-specific FM combinations and concatenates their embeddings for downstream prediction across diverse biomedical imaging tasks. 
In computational pathology, Meta-Encoder~\citep{Gao2026MetaencoderAU} compares feature-level integration through concatenation, attention-based, and contrastive integration strategies, while \(\mathrm{FM}^{2}\)~\citep{YU2026103840} disentangles consensus and divergent information across FMs before aligning them into a unified representation.
More recently, AdaFusion~\citep{xiao2026understandingsynergisticinteractionspathology} introduces sample-conditioned gating to adaptively reweight representations from multiple frozen pathology FMs. 
These studies establish the feasibility of multi-FM integration, but do not address self-supervised representation learning over ordered radiological volumes.

A closer methodological precursor is COBRA \citep{lenz2025cobra}, which uses embeddings from different frozen pathology FMs as feature-space augmentations for contrastive slide-level learning and aggregates them with a Mamba-2 encoder and gated attention.
MedSliM extends this principle to volumetric radiological imaging.
Contrastive views are constructed from different FM subsets, whose representations are fused adaptively at each slice before modelling the ordered inter-slice context. 
It therefore couples adaptive multi-FM integration with self-supervised volume-level representation learning.

%% file: sections/03_method.tex
\section{Methodology}\label{sec:method}

\subsection{Model architecture}
\label{sec:medslim-overview}

\begin{figure}[pos=htbp]
    \centering
    \includegraphics[width=\textwidth]{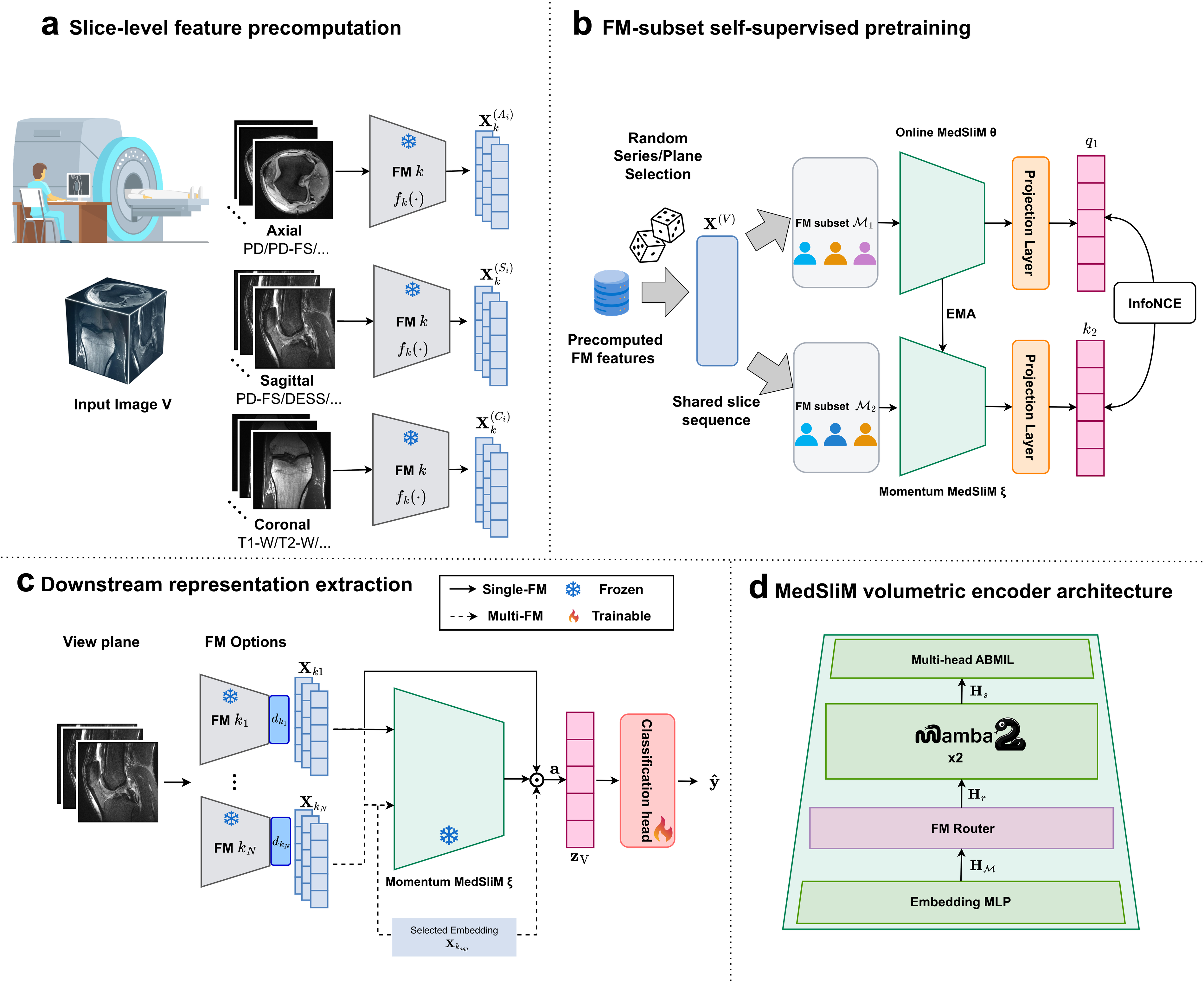}
    \caption{
        \textbf{Overview of MedSliM.}
        \textbf{(a)} Slice-level feature precomputation. Each frozen 2D foundation model (FM) $f_k$ encodes the slices of an input volume $\mathbf{V}$ offline. The resulting slice embedding $\mathbf{X}_k$ are stored separately for each acquisition series, here axial ($A_i$), sagittal ($S_i$), and coronal ($C_i$) series.
        \textbf{(b)} FM-subset self-supervised pretraining. For a randomly selected series, the precomputed features $\mathbf{X}^{(V)}$ of two non-identical FM subsets $\mathcal{M}_1$ and $\mathcal{M}_2$ represent the same slice sequence. Each view passes through the embedding MLP (projection adapters), the FM router, two Mamba-2 layers, and gated attention-based multiple-instance learning (ABMIL) pooling, followed by a projection layer. The online model (parameters $\theta$) yields the embedding $q_1$ and the momentum model (parameters $\xi$), which has the same architecture and is updated by an exponential moving average (EMA) of the online model, yields $k_2$. Both embeddings form a positive pair in the InfoNCE objective. The resulting representations are aligned using a momentum-based contrastive objective.
        \textbf{(c)} Downstream representation extraction with the frozen momentum model. Projected features $\mathbf{H}_\mathcal{M}$ of one (single-FM, solid arrows) or several (multi-FM, dashed arrows) FMs are routed into $H_r$ and contextualized into $H_s$, from which the slice-attention weights $\mathbf{a}$ are computed. These weights aggregate the original embeddings $\mathbf{X}_{k_{agg}}$ of a selected FM into the volume embedding $\mathbf{z}_\mathrm{V}$, on which a classification head is trained to predict the classification label $\hat{\mathbf{y}}$.
        \textbf{(d)} Volumetric encoder architecture, comprising FM-specific adapters to project slice embeddings into a shared latent space, the FM router to weight their contributions, two Mamba-2 layers to model the inter-slice relationships, and multi-head ABMIL pooling to aggregate the final volume representation.
    }
    \label{fig:medslim_overview}
\end{figure}

MedSliM comprises an offline feature-extraction stage and a trainable model for volumetric representation learning, as shown in \figref{fig:medslim_overview}.
In the offline stage, selected frozen two-dimensional foundation models (FMs) first encode each slice into a feature embedding, which is precomputed and stored for subsequent training (\subfigref{fig:medslim_overview}{a}).

The trainable model consists of projection adapters, a slice-wise soft FM router, and a volumetric encoder.
Its design is inspired by work on slide-level representation learning in computational histopathology, in particular COBRA~\citep{lenz2025cobra} and CHIEF~\citep{wang2024chief}. 
The adapters map heterogeneous FM features to a common dimension, and the router combines them into one representation per slice.
The resulting sequence follows anatomical slice order and is processed by a Mamba-2 encoder \citep{dao2024mamba2} to model inter-slice dependencies.
Gated attention-based multiple-instance learning (ABMIL) \citep{ilse2018abmil} then aggregates the contextualized slice features into a volume embedding.

\subsubsection{Offline slice-level feature extraction}
\label{sec:slice_reps}

Given a 3D medical image volume from a single acquisition series, we represent it as an ordered slice sequence \(\mathbf{V}=(v_1,\ldots,v_D)\), where \(D\) is the number of slices.
We encode each slice independently using \(K\) frozen pretrained 2D FMs, denoted by \(\mathcal{F}=\{f_1,\ldots,f_K\}\).
Each sliced image is preprocessed according to the input requirements of the corresponding FM, including image size and intensity normalization. 
Applying \(f_k\) slice-wise yields \(\mathbf{X}_k=f_k(\mathbf{V})\in\mathbb{R}^{D\times d_k}\), where each row represents a slice embedding with dimension \(d_k\) extracted from FM \(k\).
Depending on the FM architecture, we use the \texttt{[CLS]} token embedding or obtain a pooled representation of the patch tokens.

The selected FMs and their preprocessing requirements are specified in \secref{sec:fm_choices}, with acquisition-series preprocessing described in \secref{sec:implementation}.

\FloatBarrier

\subsubsection{Adaptive foundation model routing}
\label{sec:fm_router}

\begin{figure}[pos=htbp]
    \centering
    \includegraphics[width=0.35\columnwidth]{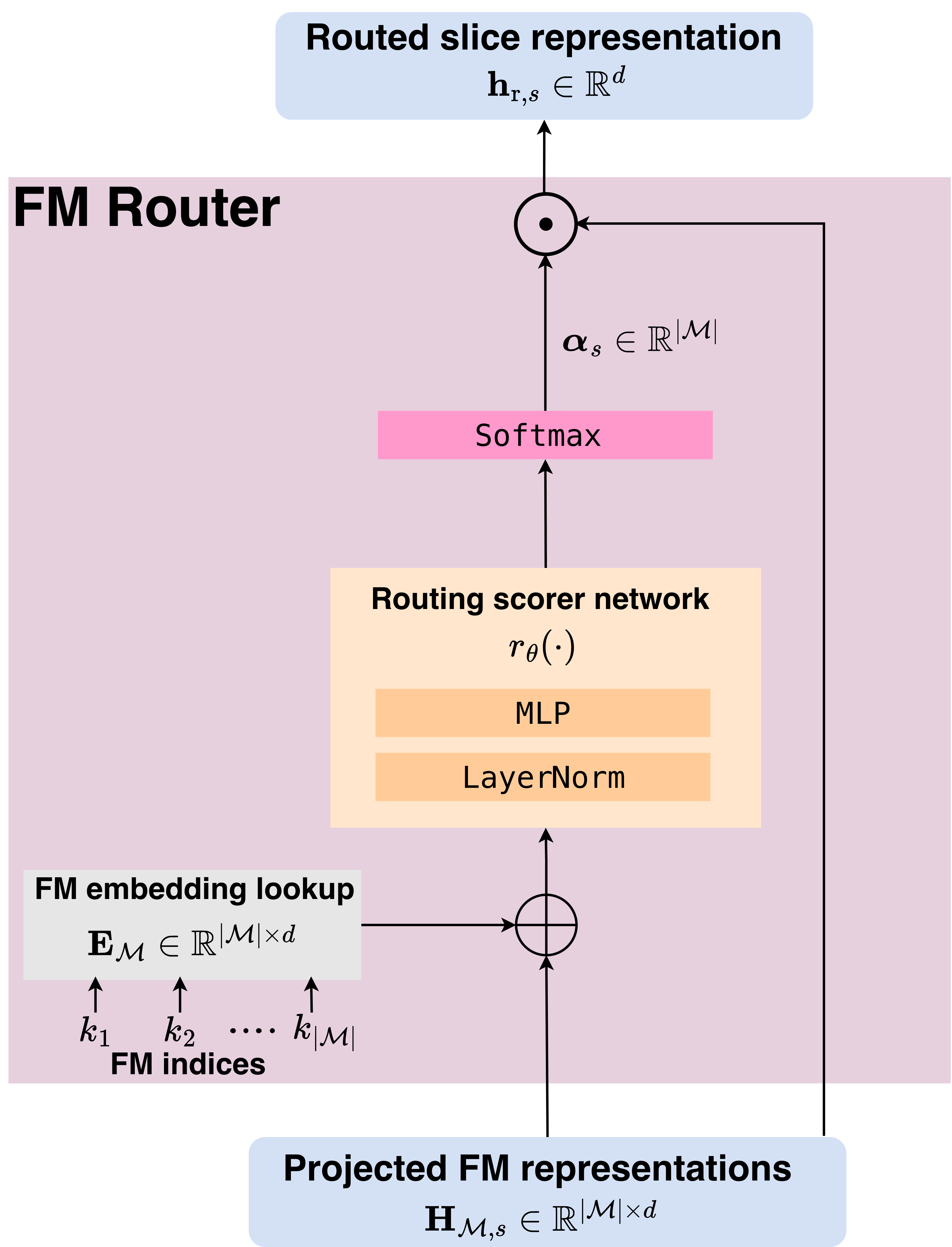}
    \caption{
        \textbf{Slice-wise adaptive FM routing.}
        At slice \(s\), \(\mathbf{H}_{\mathcal{M},s}\) contains the projected features from the selected FMs, and \(\mathbf{E}_{\mathcal{M}}\) contains their corresponding learned identity embeddings.
        The shared scorer \(r_\theta\) processes each projected feature with its identity embedding to compute routing logits.
        A temperature-scaled softmax across the selected FMs then normalizes these logits into routing weights \(\boldsymbol{\alpha}_s\).
        The weights aggregate the original projected features into \(\mathbf{h}_{\mathrm{r},s}=\mathbf{H}_{\mathcal{M},s}^{\mathsf{T}}\boldsymbol{\alpha}_s\).
        Identity embeddings affect scoring only. The additive FM-specific logit bias \(b_k\) in \eqnref{eq:router_scores} is omitted for clarity.
    }
    \label{fig:fm_router}
\end{figure}

A slice-wise soft router learns to combine multiple FM representations within each contrastive view (\figref{fig:fm_router}).
Before routing, an FM-specific projection adapter \(\phi_k\) maps \(\mathbf{X}_k\) to the shared feature space, yielding \(\mathbf{H}_k=\phi_k(\mathbf{X}_k)\in\mathbb{R}^{D\times d}\).
Each adapter comprises layer normalization and a two-layer MLP with SiLU activation and dropout.

The projected sequences from a selected FM subset \(\mathcal{M}\subseteq\{1,\ldots,K\}\) are stacked in \(\mathbf{H}_{\mathcal{M}}\in\mathbb{R}^{|\mathcal{M}|\times D\times d}\).
At slice \(s\), the corresponding projected embeddings form \(\mathbf{H}_{\mathcal{M},s}\in\mathbb{R}^{|\mathcal{M}|\times d}\).
The router learns the relative contributions of the selected FMs separately at each slice.
For slice \(s\) and FM \(k\), a shared scorer \(r_\theta\) uses the projected embedding \(\mathbf{h}_{s,k}\in\mathbb{R}^{d}\) from \(\mathbf{H}_k\), together with a learned FM identity embedding \(\mathbf{e}_k\) and an additive FM-specific bias \(b_k\), to compute the routing logit by

\begin{equation}
    \ell_{s,k}
    =
    r_\theta\!\left(
        \mathbf{h}_{s,k}+\mathbf{e}_k
    \right)
    +
    b_k,
    \qquad
    k\in\mathcal{M}.
    \label{eq:router_scores}
\end{equation}
The scorer comprises layer normalization, a linear layer, GELU activation, dropout, and a scalar output layer.
Its parameters are shared across FMs, while each FM has its own identity embedding and bias.

A temperature-scaled softmax normalizes scores over the selected subset, yielding the resulting coefficients as
\begin{equation}
    \alpha_{s,k}
    =
    \frac{
        \exp\!\left(\ell_{s,k}/\tau_r\right)
    }{
        \displaystyle
        \sum_{j\in\mathcal{M}}
        \exp\!\left(\ell_{s,j}/\tau_r\right)
    },
    \qquad
    \sum_{k\in\mathcal{M}}\alpha_{s,k}=1,
    \label{eq:router_weights}
\end{equation}
where \(\tau_r>0\) controls the concentration of the routing distribution.

The routed slice representation \(\mathbf{h}_{\mathrm{r},s}\) is formed as the weighted sum of the projected FM features,
\begin{equation}
    \mathbf{h}_{\mathrm{r},s}
    =
    \sum_{k\in\mathcal{M}}
    \alpha_{s,k}\mathbf{h}_{s,k}
    =\mathbf{H}_{\mathcal{M},s}^{\mathsf{T}}\boldsymbol{\alpha}_s
    \in\mathbb{R}^{d}.
    \label{eq:router_fusion}
\end{equation}
Across slices, these representations form the routed feature sequence \(\mathbf{H}_{\mathrm{r}}\in\mathbb{R}^{D\times d}\).

\subsubsection{Volumetric representation encoder}
\label{sec:volume_encoder}

The volumetric encoder consists of a two-layer Mamba-2 encoder followed by multi-head gated attention pooling.
The encoder \(f_{\mathrm{seq}}\) maps the routed sequence \(\mathbf{H}_{\mathrm{r}}\) to contextualized slice features \(\mathbf{H}_{\mathrm{s}}=f_{\mathrm{seq}}(\mathbf{H}_{\mathrm{r}})\in\mathbb{R}^{D\times d}\), using Mamba-2~\citep{dao2024mamba2} with layer normalization and residual connections.

Mamba models dependencies across the ordered slices through state-space updates with linear computational scaling in sequence length, whereas dense Transformer self-attention computes pairwise token interactions with quadratic computational scaling.
This scaling is advantageous for the large numbers of patches processed in histopathology.
MRI and CT slice sequences, however, are typically smaller than histopathology patch sequences, making full self-attention computationally tractable.
Our choice is instead supported by the controlled encoder ablation replacing only the sequence encoder, in which Mamba-2 achieves comparable predictive performance with fewer parameters than the evaluated Transformer configuration (Appendix \tableref{tab:app_mamba_transformer_ablation}).

The state-space formulation also permits slice sequences of different lengths to be concatenated into a single packed sequence without padding, with recurrent states reset at sequence boundaries to prevent information transfer between acquisitions~\citep{dao2024mamba2}.

Within the Mamba family, we opt for Mamba-2's state space dual (SSD) modules based on their reported greater computational efficiency at larger state-space dimensions compared to the original Mamba modules~\citep{dao2024mamba2}.

Multi-head gated attention-based multiple-instance learning (ABMIL)~\citep{ilse2018abmil, Jaume2024MultistainPF} then aggregates the contextualized slice features using weights computed by the attention function \(f_{\mathrm{att}}\).
Each \(d\)-dimensional slice feature vector is split into \(H\) subvectors of dimension \(d/H\), assigning one to each attention head.
Each head applies its own gated attention network to its assigned subvector, and the resulting scores are averaged across heads to produce one unnormalized score per slice.
A softmax normalizes the averaged scores across slices to obtain attention weights. 
During pretraining, the volume embedding is computed as the attention-weighted sum of the full contextualized slice representations.

\subsection{Training}
\label{sec:ssl}

An examination may contain multiple acquisition series acquired in different imaging view planes (e.g., sagittal, coronal, or axial) or, for MRI, with different pulse sequences (e.g., T1, T2, FLAIR).
At each training iteration, we randomly select one series from each sampled examination.

Series with different slice counts are brought to a fixed length $T$ for batching.
After optional cropping along the slice axis, a series retains \(D\) slices.
For \(D>T\), we select \(T\) slices spanning the full series at approximately evenly spaced indices,
\begin{equation}
    i_j=1+\operatorname{round}\!\left(\frac{j-1}{T-1}(D-1)\right),
    \qquad j=1,\ldots,T,\quad T\geq 2,
    \label{eq:slice_sampling}
\end{equation}
where \(\operatorname{round}\) denotes rounding to the nearest integer.
For \(D\leq T\), all slices are retained and zero-padding extends the feature sequence to length \(T\). 
A validity mask then excludes padded positions from attention aggregation.
The retained indices are applied to every FM in both views.
Appendix \tableref{tab:app_slice_sampling} compares this default strategy with packed sequences that retain all slices.

We construct two views $v \in \{1, 2\}$ of each selected series from two non-identical FM subsets \(\mathcal{M}_1\) and \(\mathcal{M}_2\). Each subset contains $m$ FMs $(|\mathcal{M}_1| = |\mathcal{M}_2| = m)$ and the number of FMs shared between the two subsets is constrained between \(o_{\min}\) and \(o_{\max}\).
Each view is processed by the projection adapters, soft router, and volume encoder described above.
Because both views encode the same slices in the same anatomical order, they differ only in the feature spaces from which they are built. 
The two views of a series form a positive pair, whose volume representations are pulled together by the contrastive objective, whereas the representations of other series in the batch serve as negatives.
Varying the FM subsets therefore acts as a feature-space augmentation that encourages volume representations to be consistent across different compositions of pretrained features.
Appendix \tableref{tab:app_router_vs_random_pair} compares this FM-subset adaptive router pretraining approach with a COBRA-style cross-FM random-pair baseline~\citep{lenz2025cobra}, in which the two views use features from two randomly selected FMs.

The two views are used for momentum-based contrastive learning based on MoCo-v3~\citep{chen2021mocov3}.
For each acquisition series, the online representation of one FM-subset view and the momentum representation of the other form a positive pair.
Momentum representations of other series in the batch serve as negatives.

Let \(\mathbf{q}_v\) and \(\bar{\mathbf{q}}_v\) denote the online and momentum contrastive embeddings of view $v$ across a batch, respectively (labelled as $q$ and $k$ in \figref{fig:medslim_overview}).
We align the two FM-subset representations using a symmetric InfoNCE objective~\citep{oord2019representationlearningcontrastivepredictive},
\begin{equation}
    \mathcal{L}_{\mathrm{contrast}}
    =
    \mathcal{L}_{\mathrm{NCE}}
    \left(
        \mathbf{q}_1,\bar{\mathbf{q}}_2
    \right)
    +
    \mathcal{L}_{\mathrm{NCE}}
    \left(
        \mathbf{q}_2,\bar{\mathbf{q}}_1
    \right).
    \label{eq:contrastive_loss}
\end{equation}
Here, \(\mathcal{L}_{\mathrm{NCE}}\) denotes the batch-averaged InfoNCE loss following the MoCo-v3 convention.

Motivated by importance balancing in mixture-of-experts models~\citep{shazeer2017outrageously,riquelme2021scaling}, we additionally regularize aggregate routing weights to discourage persistent domination by a small number of FMs.
The complete pretraining objective is
\begin{equation}
    \mathcal{L}_{\mathrm{SSL}}=
    \mathcal{L}_{\mathrm{contrast}}
    +\lambda_{\mathrm{bal}}\mathcal{L}_{\mathrm{bal}},
    \label{eq:ssl_loss}
\end{equation}
where \(\lambda_{\mathrm{bal}}\) controls the contribution of the routing-balancing penalty relative to the contrastive loss.
The penalty is defined in \appref{app:pretraining}, and its coefficient used in this study is specified in \tableref{tab:app_training_hyperparameters}.

\subsection{Inference}
\label{sec:downstream}

At inference, the momentum encoder is retained for downstream evaluation.
A volume embedding is computed in two steps.
In the first step, the precomputed features of one or more FMs pass through the pretrained projection adapters, the router, the Mamba-2 encoder, and the attention function. 
This yields one attention weight per slice, \(\mathbf{a}=f_{\mathrm{att}}(\mathbf{H}_{\mathrm{s}}) \in \mathbb{R}^D\).
In the second step, these weights are applied to the original, unprojected slice embeddings of a selected aggregation FM, indexed by \(k_{\mathrm{agg}}\).

\begin{equation}
    \mathbf{z}_{\mathrm{V}}
    =
    \mathbf{X}_{k_{\mathrm{agg}}}^{\mathsf{T}}\mathbf{a}
    \in\mathbb{R}^{d_{k_{\mathrm{agg}}}}.
    \label{eq:raw_pooling}
\end{equation}
The contextualized features $\mathbf{H}_s$ are thus used only to determine how strongly each slice contributes. 
The volume embedding itself is an attention-weighted sum of original FM embeddings and retains the feature space and dimension of the aggregation FM. 
This original feature aggregation follows CHIEF and COBRA \citep{wang2024chief, lenz2025cobra}.

The second step requires only slice embeddings and no pretrained adapter. 
The aggregation FM therefore neither has to be among the FMs used to compute attention nor among the FMs seen during pretraining. 
Its embeddings do not pass through the projection adapters, the router, or the sequence encoder.
They only have to be computed for the same slices, so that each attention weight is applied to the embedding of the corresponding slice. 
This separation gives rise to the three inference modes.

\begin{itemize}
    \item \emph{Single-FM inference.} One pretraining FM provides both the features used to compute attention and the original embeddings that are aggregated.
    \item \emph{Multi-FM inference.} The router combines features from several pretraining FMs to compute attention weights, which are applied to the original embeddings of one of those FMs.
    \item \emph{Hybrid-FM inference.} Attention is computed from one or more pretraining FMs and applied to the original embeddings of a different FM that does not contribute to attention computation. This aggregation FM may or may not have been included in pretraining.
\end{itemize}

Detailed formulations and comparisons with aggregation of projected and contextualized features are provided in \appref{app:inference_modes}.

Each acquisition series is independently encoded into a volume embedding, which is passed to a downstream classifier for single-series evaluation.
For examinations with multiple anatomical planes or MRI pulse sequences, we employ two late-fusion strategies.
Logistic regression combines per-series predictions, following MRNet~\citep{Bien2018DeeplearningassistedDF}.
Task-query attention pooling, adapted from AnyMC3D~\citep{liu2026revisiting2dfoundationmodels}, uses a learned task query to weight and combine the series embeddings into an examination representation before classification.
Details are provided in \appref{app:multiseries_fusion_ablation}.

\FloatBarrier

%% file: sections/04_experiment_setup.tex
\section{Experimental setup}
\label{sec:experimental_setup}

We assess MedSliM in two clinical imaging domains, knee MRI and chest CT, using a separately pretrained model for each domain.

\subsection{Datasets}
\label{sec:datasets}

\par\addvspace{0.5\baselineskip}
\noindent\textbf{Knee MRI.}\par\nobreak\smallskip
MedSliM is pretrained without clinical labels on the MRNet training cohort~\citep{Bien2018DeeplearningassistedDF}, fastMRI~\citep{knoll2020fastmri,zbontar2018fastmri}\footnote{Data used for MRI pretraining were obtained from the \href{https://fastmri.med.nyu.edu/}{NYU fastMRI Initiative database}. The NYU fastMRI investigators provided data but did not participate in the analysis or writing of this report.}, KMAR-50K series~\citep{xi2025kmar}, OAI knee MRI~\citep{peterfy2008oai}, and the RSNA-Knee training cohort~\citep{rsna-knee-abnormality-detection}.

Downstream evaluation spans binary detection, multiclass severity grading, and multilabel pathology detection.
We use MRNet's public tuning cohort as the held-out test set for three binary tasks, covering detection of abnormalities, anterior cruciate ligament (ACL) tears, and meniscal tears~\citep{Bien2018DeeplearningassistedDF}.
For ACL severity grading, since kneeMRI~\citep{stajduhar2017knee} has no official split, 20\% of kneeMRI examinations are held out for testing.
For multilabel pathology detection, SKM-TEA~\citep{desai2021skmtea} is used with its official training, validation, and test split.
Neither kneeMRI nor SKM-TEA is used for MedSliM pretraining.

\par\addvspace{0.5\baselineskip}
\noindent\textbf{Chest CT.}\par\nobreak\smallskip
To stay within the storage quota for our NHR4CES project at RWTH Aachen University, we used subsets of the official CT-RATE cohorts~\citep{hamamci2026ctrate}.
We used 6,019 volumes from 5,000 patients in the official training cohort for MedSliM pretraining and downstream classifier training, and 606 volumes from 500 patients in the official validation cohort for held-out testing.
There is no patient overlap between the training and test subsets.
The subsets were selected to approximate the prevalence of findings in their respective official cohorts (Appendix \tableref{tab:app_ctrate_prevalence}).

For external evaluation, all 3,630 publicly available RadChestCT volumes~\citep{Draelos_2021} are considered, with 16 findings mapped to the CT-RATE vocabulary without classifier refitting.
For multiclass diagnosis on COVID-CT-MD~\citep{afshar2021covidctmd}, 20\% of the patients were held out for testing through diagnosis-stratified splitting.

Additional dataset details are provided in \appref{app:datasets}.

\subsection{Pretrained FMs}
\label{sec:fm_choices}

We consider candidate FMs pretrained on natural images, general biomedical data, chest radiographs, and volumetric MRI or CT, as summarized in Appendix \tableref{tab:app_foundation_models}.
The main knee MRI configuration uses seven pretrained FMs, namely RAD-DINO~\citep{perezgarcia2025raddino}, MedSigLIP~\citep{sellergren2026medgemmatechnicalreport}, BiomedCLIP~\citep{zhang2025biomedclipmultimodalbiomedicalfoundation}, Ark~\citep{MA2026103828}, MRI-CORE~\citep{mricore2025}, MedImageInsight~\citep{codella2024medimageinsight}, and Curia~\citep{dancette2025curia}.
For chest CT, MRI-CORE is replaced by MedDINOv3~\citep{meddinov32025} and FlexiCT-2D~\citep{flexict2d}, both pretrained specifically on CT images, yielding a collection of eight FMs.
Additional ablations include DINOv2 and DINOv3 to assess how the choice of pretrained FMs used for MedSliM pretraining affects downstream performance (Appendix \tableref{tab:app_fm_collection_ablation}).

Two further encoders are used only as aggregation FMs in hybrid-FM inference (\secref{sec:downstream}) and are excluded from MedSliM pretraining and from attention computation. 
UniMedCLIP~\citep{khattak2024unimedclip} is a vision-language model pretrained on image--text pairs from several medical imaging modalities, and Curia-2~\citep{saporta2026curia2} is the successor of Curia. 
They serve to test whether the pretrained aggregation model can be applied to an FM it has never seen.  
All image encoders remain frozen.
Of all encoders, only FlexiCT-2D reports one of our evaluation datasets (CT-RATE) among its pretraining sources (Appendix \tabref{tab:app_foundation_models}).
FlexiCT-2D is the default single-FM encoder for chest CT, so CT-RATE results may be optimistic for it and for the MedSliM variants built on it, whereas RadChestCT and COVID-CT-MD are not listed among its sources. 
The CT-RATE test volumes used here were not part of FlexiCT-2D pretraining, so the encoder has not seen the evaluation volumes. 

\subsection{Baselines}
\label{sec:baselines}

We compare MedSliM with MRNet~\citep{Bien2018DeeplearningassistedDF} and CT-CLIP~\citep{hamamci2026ctrate}, the baseline models introduced with the MRNet and CT-RATE datasets, respectively.
MRNet extracts features from individual slices using an AlexNet and combines them through max pooling across slices.
CT-CLIP pairs a 3D vision Transformer with a text encoder and learns aligned representations through contrastive pretraining on CT volumes and radiology reports.
We also include MST~\citep{M_ller_Franzes_2025}, which follows a slice-based pipeline similar to MedSliM but uses a Transformer trained with diagnostic labels to aggregate 2D slice features.
3DINO~\citep{xu2025_3dino} provides a complementary comparison with a 3D vision Transformer pretrained through self-supervised learning directly on volumetric imaging.

MRNet and MST use ImageNet and DINOv2 initialization, respectively, followed by supervised fitting on the MRNet training cohort.
CT-CLIP pretraining uses image--report pairs from the official CT-RATE training cohort~\citep{hamamci2026ctrate}.
As for 3DINO~\citep{xu2025_3dino}, none of our six evaluation datasets is listed among its reported pretraining sources.
Volume embeddings are first extracted from CT-CLIP and 3DINO, then a task-specific two-layer MLP classifier is applied on top following the same protocol as MedSliM (\appref{app:downstream}).

As an additional supervised reference using the same slice features as single-FM MedSliM, an adapted implementation of AnyMC3D~\citep{liu2026revisiting2dfoundationmodels} is evaluated.
It learns query-based attention pooling and a task-specific MLP from downstream diagnostic labels on frozen MRI-CORE features for knee MRI and FlexiCT-2D features for chest CT.
The pretrained slice encoders are used without LoRA adaptation to preserve the same frozen features as single-FM MedSliM.
Supervised query pooling therefore complements MedSliM's attention-based aggregation pretrained without diagnostic labels.
Average pooling of the same features, followed by the same task-specific MLP as MedSliM, is also evaluated to assess whether learned aggregation improves on uniform slice weighting.

\subsection{Inference configurations}
\label{sec:inference_configurations}

In the main comparisons, MedSliM\textsubscript{single} denotes single-FM inference, which uses MRI-CORE for knee MRI and FlexiCT-2D for chest CT to compute slice attention and provide original embeddings for aggregation.
MedSliM\textsubscript{multi} denotes multi-FM inference, which computes attention using all seven knee MRI FMs or all eight chest CT FMs described in Section~\ref{sec:fm_choices}, while choosing MRI-CORE and FlexiCT-2D as the respective aggregation sources.
MedSliM\textsubscript{hybrid} denotes hybrid-FM inference, which uses MRI-CORE for knee MRI and FlexiCT-2D for chest CT to compute slice attention, then applies these weights to original UniMedCLIP embeddings for aggregation in both domains.

MRI-CORE and FlexiCT-2D were selected before downstream evaluation based on their modality-specific pretraining.
UniMedCLIP was selected for hybrid aggregation after examining test-set results in the aggregation-feature study (Appendix Table~\ref{tab:app_pooling_targets}), and the same pairing was then applied to chest CT without a separate selection study.
We therefore treat this hybrid configuration as exploratory.

\subsection{Implementation details}
\label{sec:implementation}

\par\addvspace{0.5\baselineskip}
\noindent\textbf{Image preprocessing.}\par\nobreak\smallskip
For both MRI and CT domains, we use TorchIO\footnote{TorchIO documentation: \url{https://docs.torchio.org/}.} to first standardize volume orientation to RAS+ using the image affine, then move the slice axis to the last spatial dimension.
No additional resampling is performed along the slice axis.

Each slice is adapted to the required input size and normalized according to the pretrained encoder's specifications. 
Details are provided in \appref{app:feature_extraction}.

\par\addvspace{0.5\baselineskip}
\noindent\textbf{Pretraining details.}\par\nobreak\smallskip

MedSliM is pretrained on precomputed slice embeddings extracted once from frozen FMs.
Unless otherwise specified for an ablation, we construct each positive pair by randomly sampling two disjoint subsets of three FMs from those selected for the corresponding imaging domain in \secref{sec:fm_choices}.

Slice sequences are cropped and brought to length $T$ as described in \secref{sec:ssl}, with $T=32$ for knee MRI and $T=128$ for chest CT. 
For knee MRI configurations with central cropping enabled, we retain the central 80\% of the feature sequence before subsampling to reduce the contribution of peripheral slices with limited joint anatomy, following the rationale for excluding uninformative end slices in prior 3D DESS classification studies~\citep{guida2021kneeoa,berrimi2023meniscus}.
For chest CT, we generally retain the entire slice sequence before subsampling to avoid removing lung tissue at the sequence ends. This choice is motivated by studies highlighting the importance of complete lung coverage~\citep{cohen2020ctcoverage,demircioglu2021scanrange}.

To evaluate our subsampling strategy, we compare downstream performance after pretraining on knee MRI with either centrally-cropped-and-subsampled sequences or complete sequences packed without padding (Appendix \tableref{tab:app_slice_sampling}).

We use AdamW with a global batch size of 512 and a training budget of 2,000 epochs on 1 NVIDIA H100 GPU.
The knee MRI model is pretrained on 90,290 acquisition series from 22,093 imaging studies, while the chest CT model is pretrained separately on 6,019 CT-RATE volumes from 5,000 patients.
Pretraining takes approximately 14 hours for knee MRI and 9 hours for chest CT.
Architectural and optimization settings are detailed in \appref{app:pretraining}, and ablation configurations are specified in \appref{app:ablations}.

\subsection{Evaluation protocol}
\label{sec:evaluation_protocol}

We evaluate MedSliM's pretrained volume embeddings using task-specific two-layer MLP classifiers trained with class-weighted loss to account for class imbalance.
For the main comparisons, one classifier is fitted per task and configuration.
Official training, validation, and test splits are retained when available.
When no official splits are provided, a stratified 20\% of the data is first held out for testing.
When no official validation set is provided, a stratified 20\% of the training data remaining after test-set separation is reserved for validation.
The resulting training, validation, and test splits are summarized in \tableref{tab:app_evaluation_datasets}.
Training stops after 15 consecutive epochs without improvement in validation AUROC, and the checkpoint with the highest validation AUROC is retained.
Architectural and training details are provided in \appref{app:downstream}.

We additionally assess pretrained representation quality using \(k\)-nearest-neighbor (kNN) classification on frozen volume embeddings.
Details are provided in \appref{app:knn_evaluation}.

We evaluate classification performance using the area under the receiver operating characteristic curve (AUROC).
For the main classification comparisons, test-set AUROC is reported with standard deviation estimated from 1,000 bootstrap resamples.
This standard deviation describes the sampling uncertainty of the test set conditional on the fitted classifier.
Pairwise AUROC differences are assessed using two-sided paired permutation tests with 10,000 permutations.
Reported \(p\)-values are not adjusted for multiple comparisons.

The model design ablations in \appref{app:ablations}, pretraining data scaling, and downstream data efficiency use 5-fold cross-validation to assess sensitivity to the training and validation split, reporting AUROC as the mean \(\pm\) standard deviation across the five folds.
When a dataset provides no official test set, 20\% of it is held out as the test set, and stratified 5-fold cross-validation is applied to the remaining training data, so the test set is excluded from the folds. 
Multi-series fusion follows the single-split protocol and bootstrap uncertainty estimation used for the main comparisons.

%% file: sections/05_results.tex
\section{Results}
\label{sec:results}

\subsection{MLP downstream classification}
\label{sec:mlp_results}

We evaluate frozen MedSliM volume embeddings using task-specific MLP classifiers, following \secref{sec:evaluation_protocol}.

The baselines are described in \secref{sec:baselines}, and MedSliM\textsubscript{single}, MedSliM\textsubscript{multi}, and MedSliM\textsubscript{hybrid} denote single-FM, multi-FM, and hybrid-FM inference, as defined in \secref{sec:inference_configurations}.

\subsubsection{Knee MRI}
\label{sec:knee_mri_results}

\tableref{tab:knee_mri_results} summarizes downstream classification on MRNet across acquisition planes, ACL grading on kneeMRI, and multilabel pathology classification on SKM-TEA across the two qDESS echoes.
To compare transferability across tasks, MRNet and MST are trained on abnormality detection separately for each acquisition plane, and their learned backbones are transferred to the remaining downstream tasks.
This evaluates whether representations learned with abnormality supervision generalize to other diagnostic targets compared with self-supervised representations.

Despite using no diagnostic labels during pretraining, single-FM MedSliM achieves the highest mean AUROC for sagittal abnormality detection (0.931), followed by multi-FM inference (0.924), exceeding both supervised baselines (0.755 for MRNet and 0.883 for MST).
MST remains strongest for coronal and axial abnormality detection.

For transfer to ACL and meniscal-tear detection, MedSliM generally achieves higher mean AUROC than the abnormality-supervised baselines and voxel-based 3DINO.
Single-FM MedSliM leads on axial ACL-tear detection (0.878), followed by multi-FM inference (0.873).
3DINO leads on coronal ACL-tear detection, whereas MRNet leads on axial meniscal-tear detection, with MedSliM ranking second in both comparisons.

\begin{table*}[pos=!htbp,width=\textwidth]
\centering
\normalfont\small
\renewcommand{\arraystretch}{1.16}
\setlength{\tabcolsep}{3pt}
\begin{minipage}{\textwidth}
\caption{\textbf{Downstream classification on knee MRI.} Results are reported as AUROC (mean \(\pm\) standard deviation), with macro AUROC for kneeMRI ACL grading and SKM-TEA multilabel pathology classification. Standard deviation is estimated by bootstrapping the held-out test set with 1,000 resamples. Bold and underlining indicate the highest and second-highest mean AUROC across models within each classification task. MedSliM\textsubscript{single}, MedSliM\textsubscript{multi} and MedSliM\textsubscript{hybrid} denote single-FM, multi-FM, and hybrid-FM inference, respectively.}
\label{tab:knee_mri_results}
\footnotesize
\begin{tabularx}{\linewidth}{@{}>{\raggedright\arraybackslash}m{0.11\linewidth}>{\centering\arraybackslash}m{0.08\linewidth}*{6}{>{\centering\arraybackslash}X}@{}}
\toprule
\multirow{2}{*}{Task} & \multirow{2}{*}{Plane/Echo} & \multicolumn{6}{c}{Model} \\
\cmidrule(l){3-8}
 & & MRNet & MST & 3DINO & MedSliM\textsubscript{single} & MedSliM\textsubscript{multi} & MedSliM\textsubscript{hybrid} \\
\midrule
\multicolumn{8}{@{}l@{}}{\textit{MRNet}} \\
\addlinespace[2pt]
\multirow{3}{=}{\raggedright Abnormality} & Sagittal & \(0.755\!\pm\!0.052\) & \(0.883\!\pm\!0.042\) & \(0.846\!\pm\!0.041\) & \(\mathbf{0.931\!\pm\!0.026}\) & \(\underline{0.924\!\pm\!0.025}\) & \(0.899\!\pm\!0.032\) \\
 & Coronal & \(0.807\!\pm\!0.052\) & \(\mathbf{0.925\!\pm\!0.027}\) & \(0.794\!\pm\!0.054\) & \(\underline{0.870\!\pm\!0.045}\) & \(0.861\!\pm\!0.044\) & \(0.861\!\pm\!0.047\) \\
 & Axial & \(\underline{0.916\!\pm\!0.030}\) & \(\mathbf{0.943\!\pm\!0.021}\) & \(0.909\!\pm\!0.029\) & \(0.874\!\pm\!0.042\) & \(0.878\!\pm\!0.041\) & \(0.871\!\pm\!0.043\) \\
\addlinespace[4pt]
\multirow{3}{=}{\raggedright ACL tear} & Sagittal & \(0.903\!\pm\!0.030\) & \(0.763\!\pm\!0.045\) & \(0.887\!\pm\!0.033\) & \(\underline{0.907\!\pm\!0.026}\) & \(\mathbf{0.915\!\pm\!0.025}\) & \(0.906\!\pm\!0.027\) \\
 & Coronal & \(0.832\!\pm\!0.037\) & \(0.681\!\pm\!0.048\) & \(\mathbf{0.855\!\pm\!0.034}\) & \(0.818\!\pm\!0.039\) & \(0.820\!\pm\!0.039\) & \(\underline{0.852\!\pm\!0.035}\) \\
 & Axial & \(0.846\!\pm\!0.035\) & \(0.748\!\pm\!0.046\) & \(0.863\!\pm\!0.034\) & \(\mathbf{0.878\!\pm\!0.031}\) & \(\underline{0.873\!\pm\!0.032}\) & \(0.841\!\pm\!0.037\) \\
\addlinespace[4pt]
\multirow{3}{=}{\raggedright Meniscal tear} & Sagittal & \(0.697\!\pm\!0.049\) & \(0.665\!\pm\!0.053\) & \(0.742\!\pm\!0.045\) & \(0.759\!\pm\!0.044\) & \(\underline{0.766\!\pm\!0.043}\) & \(\mathbf{0.818\!\pm\!0.038}\) \\
 & Coronal & \(0.760\!\pm\!0.047\) & \(0.719\!\pm\!0.049\) & \(0.743\!\pm\!0.046\) & \(\mathbf{0.786\!\pm\!0.044}\) & \(\underline{0.785\!\pm\!0.044}\) & \(0.760\!\pm\!0.046\) \\
 & Axial & \(\mathbf{0.772\!\pm\!0.043}\) & \(0.713\!\pm\!0.047\) & \(0.742\!\pm\!0.047\) & \(0.759\!\pm\!0.046\) & \(0.756\!\pm\!0.046\) & \(\underline{0.761\!\pm\!0.043}\) \\
\midrule
\multicolumn{8}{@{}l@{}}{\textit{kneeMRI}} \\
\addlinespace[2pt]
ACL grading & Sagittal & \(0.766\!\pm\!0.042\) & \(0.644\!\pm\!0.050\) & \(0.731\!\pm\!0.045\) & \(\underline{0.790\!\pm\!0.036}\) & \(0.784\!\pm\!0.036\) & \(\mathbf{0.805\!\pm\!0.038}\) \\
\midrule
\multicolumn{8}{@{}l@{}}{\textit{SKM-TEA}} \\
\addlinespace[2pt]
\multirow{2}{=}{\raggedright Pathology classification} & DESS E1 & \(0.597\!\pm\!0.063\) & \(0.522\!\pm\!0.058\) & \(0.647\!\pm\!0.049\) & \(0.597\!\pm\!0.041\) & \(\underline{0.650\!\pm\!0.049}\) & \(\mathbf{0.654\!\pm\!0.052}\) \\
 & DESS E2 & \(\mathbf{0.715\!\pm\!0.053}\) & \(0.604\!\pm\!0.063\) & \(0.623\!\pm\!0.060\) & \(\underline{0.671\!\pm\!0.048}\) & \(0.661\!\pm\!0.046\) & \(0.664\!\pm\!0.044\) \\
\bottomrule
\end{tabularx}
\end{minipage}
\end{table*}
\FloatBarrier

On kneeMRI, all three MedSliM inference modes outperform MST in macro AUROC with statistical significance (\(p<0.05\)).
Hybrid inference yields the highest mean macro AUROC, although its differences from MRNet, 3DINO, and the other MedSliM modes are not statistically significant (all \(p>0.05\)).
More detailed results regarding per-label AUROC scores for ACL grading and pairwise \(p\)-values are reported in Appendix \tableref{tab:app_kneemri_per_class} and \tableref{tab:app_pvalues_kneemri}, respectively.

On SKM-TEA, 3DINO, multi-FM MedSliM, and hybrid-FM MedSliM show relatively small changes in macro AUROC between echoes, whereas MRNet, MST, and single-FM MedSliM improve more on DESS E2, particularly for effusion detection, possibly reflecting the second echo's higher T2 weighting~\citep{chaudhari2021qdess}.
For cartilage lesions, 3DINO leads on DESS E1 (0.771), whereas hybrid MedSliM leads on DESS E2 (0.691).
Limited ligament-tear discrimination across models may partly reflect reported challenges in assessing low- and moderate-grade sprains with qDESS~\citep{chaudhari2021qdess}.
Detailed per-finding results and changes in performance between echoes are presented in Appendix \tableref{tab:app_skmtea_echo_results} and \figref{fig:skmtea_echo_change}.

Hybrid inference uses slice-attention weights computed from MRI-CORE features to aggregate UniMedCLIP embeddings, achieving the highest mean AUROC for sagittal meniscal-tear detection (0.818), kneeMRI ACL grading (0.805), and SKM-TEA pathology classification on DESS-E1 series (0.654).

\subsubsection{Chest CT}
\label{sec:chest_ct_results}

\begin{figure*}[pos=!htbp]
\centering
\includegraphics[width=\textwidth]{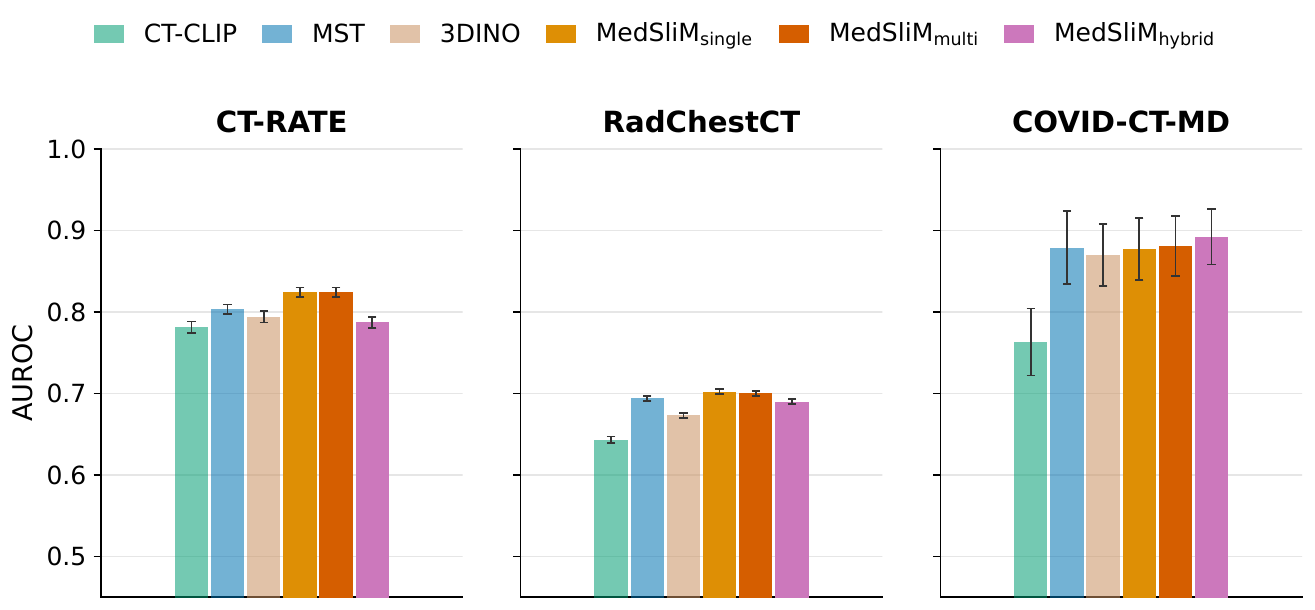}
\caption{\textbf{Chest CT classification and external transfer.} Bars show macro AUROC with standard deviation for CT-RATE, RadChestCT, and COVID-CT-MD. RadChestCT evaluates CT-RATE-trained classifiers without refitting. In the legend, MedSliM\textsubscript{single}, MedSliM\textsubscript{multi}, and MedSliM\textsubscript{hybrid} denote single-FM, multi-FM, and hybrid-FM inference, respectively. Complete scores and cohort sizes are provided in \tableref{tab:chest_ct_results}.}
\label{fig:chest_ct_summary}
\end{figure*}

\figref{fig:chest_ct_summary} and \tableref{tab:chest_ct_results} summarize chest CT classification and external transfer.
For external evaluation, classifiers trained on CT-RATE are applied to all 3,630 publicly available RadChestCT volumes without refitting, using the same frozen volume encoders and 16 mapped findings.

Single-FM MedSliM achieves the highest macro AUROC on RadChestCT (0.702), followed by multi-FM inference (0.700), and ties with it on CT-RATE (0.824).
Both modes outperform CT-CLIP and 3DINO with statistical significance p < 0.001, but their differences from MST are not statistically significant on RadChestCT (\(p=0.074\) and \(p=0.162\), respectively).
Single-FM inference achieves a small AUROC advantage of 0.002 over multi-FM inference on RadChestCT, which is nominally significant in the paired permutation test (\(p=0.002\)).
Complete pairwise \(p\)-values are reported in Appendix \tableref{tab:app_pvalues_radchestct}.

\begin{table*}[pos=!htbp,width=\textwidth]
\centering
\normalfont\small
\renewcommand{\arraystretch}{1.12}
\setlength{\tabcolsep}{5pt}
\begin{minipage}{\textwidth}
\caption{\textbf{Macro AUROC for chest CT classification and external transfer.} Results are macro AUROC \(\pm\) standard deviation from 1,000 bootstrap resamples for 18 CT-RATE findings, 16 mapped RadChestCT findings, and three COVID-CT-MD diagnoses. RadChestCT uses CT-RATE-trained classifiers without refitting. Bold and underlining indicate the highest and second-highest AUROC per cohort, respectively. MedSliM\textsubscript{single}, MedSliM\textsubscript{multi}, and MedSliM\textsubscript{hybrid} denote single-FM, multi-FM, and hybrid-FM inference.}
\label{tab:chest_ct_results}
\begin{tabularx}{\linewidth}{@{}*{4}{>{\centering\arraybackslash}X}@{}}
\toprule
\multirow{2}{*}{Model} & \multicolumn{3}{c}{Datasets} \\
\cmidrule(l){2-4}
 & CT-RATE & RadChestCT & COVID-CT-MD  \\
\midrule
CT-CLIP & \(0.781\pm0.007\) & \(0.643\pm0.004\) & \(0.763\pm0.041\) \\
MST & \({0.803\pm0.006}\) & \(0.694\pm0.003\) & \(0.879\pm0.045\) \\
3DINO & \(0.794\pm0.007\) & \(0.673\pm0.003\) & \(0.870\pm0.038\) \\
MedSliM\textsubscript{single} & \(\mathbf{0.824\pm0.006}\) & \(\mathbf{0.702\pm0.003}\) & \(0.877\pm0.038\) \\
MedSliM\textsubscript{multi} & \(\underline{0.824\pm0.006}\) & \(\underline{0.700\pm0.003}\) & \(\underline{0.881\pm0.037}\) \\
MedSliM\textsubscript{hybrid} & \(0.787\pm0.007\) & \(0.690\pm0.003\) & \(\mathbf{0.892\pm0.034}\) \\
\bottomrule
\end{tabularx}
\end{minipage}
\end{table*}
\FloatBarrier

\begin{figure*}[pos=!htbp]
\centering
\includegraphics[width=\textwidth]{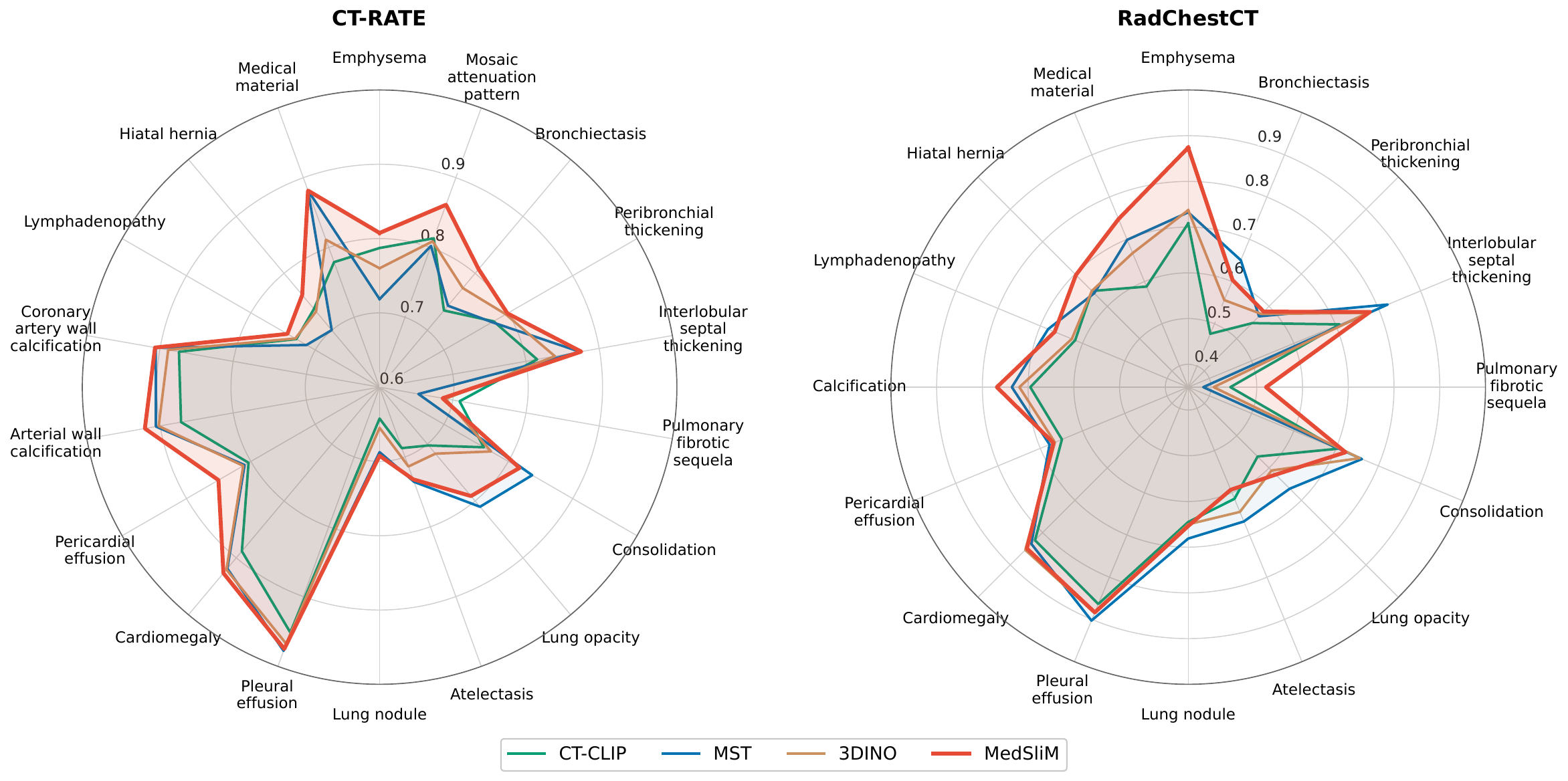}
\caption{\textbf{Finding-specific classification on chest CT.} AUROC is shown for 18 CT-RATE findings and 16 mapped RadChestCT findings. The MedSliM curve represents single-FM inference, which achieves the highest mean macro AUROC among the evaluated MedSliM inference modes on RadChestCT and ties with multi-FM inference on CT-RATE.}
\label{fig:ct_finding_profiles}
\end{figure*}

\figref{fig:ct_finding_profiles} shows that single-FM MedSliM achieves higher finding-specific AUROC than 3DINO and CT-CLIP for most abnormalities on both cohorts, with exceptions such as pulmonary fibrotic sequela on CT-RATE, where CT-CLIP scores 0.71 compared to MedSliM (0.69).
MST retains higher scores for lung opacity and consolidation on both cohorts, and all three baselines outperform MedSliM for atelectasis on RadChestCT.
MedSliM's gains over MST for emphysema, hiatal hernia, and calcification persist across cohorts, with emphysema AUROC reaching 0.877 compared with 0.732 on RadChestCT.
Complete finding-specific results are provided in Appendix Figure~\ref{fig:app_ct_per_finding}.

On COVID-CT-MD, hybrid inference achieves the highest mean macro AUROC (0.892) among the models in \tableref{tab:chest_ct_results} by aggregating UniMedCLIP embeddings with attention computed from FlexiCT-2D features.
Together with the knee MRI findings, this result supports MedSliM's FM-agnostic design, which allows aggregation features to be selected independently of the FMs used to compute attention.
Detailed per-class AUROC scores are presented in Appendix \tableref{tab:app_covid_per_class}, with pairwise significance tests for kneeMRI and RadChestCT additionally reported in \tableref{tab:app_pvalues_kneemri} and \tableref{tab:app_pvalues_radchestct}.

\subsection{Comparison of supervised aggregation approaches}
\label{sec:supervised_pooling_results}

Tables~\ref{tab:knee_aggregation_comparison} and~\ref{tab:chest_aggregation_comparison} compare single-FM MedSliM with average pooling and supervised AnyMC3D query pooling using the same frozen specialist slice features and supervised task-specific MLP protocol (Section~\ref{sec:baselines}).

Among the three aggregation approaches, MedSliM\textsubscript{single} achieves the highest mean AUROC for coronal abnormality detection on MRNet (0.870), while average pooling leads on sagittal ACL-tear detection (0.919).
AnyMC3D leads on the remaining seven task--plane combinations, including sagittal meniscal-tear detection (0.766 versus 0.759 for MedSliM\textsubscript{single}, a difference of 0.007).
On kneeMRI, MedSliM\textsubscript{single} achieves macro AUROC 0.790, compared with 0.781 for AnyMC3D and 0.765 for average pooling.
On SKM-TEA, average pooling leads on DESS E1 (0.659), while MedSliM\textsubscript{single} leads on DESS E2 (0.671).

\begin{table*}[pos=!htbp,width=\textwidth]
\centering
\normalfont\small
\renewcommand{\arraystretch}{1.14}
\setlength{\tabcolsep}{4pt}
\begin{minipage}{\textwidth}
\caption{\textbf{Comparison of aggregation approaches on knee MRI using frozen MRI-CORE features.} All approaches use task-specific MLP classifiers. MedSliM\textsubscript{single} uses aggregation pretrained without diagnostic labels, AnyMC3D learns query-based attention pooling from diagnostic labels, and \(\overline{\text{MRI-CORE}}\) denotes uniform average pooling. Results are AUROC \(\pm\) standard deviation from 1,000 bootstrap resamples, with macro averaging for multiclass and multilabel tasks. Bold indicates the highest mean AUROC per task.}
\label{tab:knee_aggregation_comparison}
\begin{tabularx}{\linewidth}{@{}>{\raggedright\arraybackslash}X>{\centering\arraybackslash}m{0.14\linewidth}*{3}{>{\centering\arraybackslash}X}@{}}
\toprule
Task & Plane/Echo & MedSliM\textsubscript{single} & AnyMC3D & \(\overline{\text{MRI-CORE}}\) \\
\midrule
\multicolumn{5}{@{}l@{}}{\textit{MRNet}} \\
\addlinespace[2pt]
\multirow{3}{=}{\raggedright Abnormality} & Sagittal & \(0.931\!\pm\!0.026\) & \(\mathbf{0.938\!\pm\!0.028}\) & \(0.932\!\pm\!0.026\) \\
 & Coronal & \(\mathbf{0.870\!\pm\!0.045}\) & \(0.866\!\pm\!0.043\) & \(0.858\!\pm\!0.045\) \\
 & Axial & \(0.874\!\pm\!0.042\) & \(\mathbf{0.891\!\pm\!0.038}\) & \(0.880\!\pm\!0.040\) \\
\addlinespace[4pt]
\multirow{3}{=}{\raggedright ACL tear} & Sagittal & \(0.907\!\pm\!0.026\) & \(0.914\!\pm\!0.025\) & \(\mathbf{0.919\!\pm\!0.024}\) \\
 & Coronal & \(0.818\!\pm\!0.039\) & \(\mathbf{0.890\!\pm\!0.032}\) & \(0.817\!\pm\!0.040\) \\
 & Axial & \(0.878\!\pm\!0.031\) & \(\mathbf{0.888\!\pm\!0.029}\) & \(0.863\!\pm\!0.033\) \\
\addlinespace[4pt]
\multirow{3}{=}{\raggedright Meniscal tear} & Sagittal & \(0.759\!\pm\!0.044\) & \(\mathbf{0.766\!\pm\!0.044}\) & \(0.759\!\pm\!0.044\) \\
 & Coronal & \(0.786\!\pm\!0.044\) & \(\mathbf{0.819\!\pm\!0.042}\) & \(0.783\!\pm\!0.045\) \\
 & Axial & \(0.759\!\pm\!0.046\) & \(\mathbf{0.791\!\pm\!0.043}\) & \(0.757\!\pm\!0.046\) \\
\midrule
\multicolumn{5}{@{}l@{}}{\textit{kneeMRI}} \\
\addlinespace[2pt]
ACL grading & Sagittal & \(\mathbf{0.790\!\pm\!0.036}\) & \(0.781\!\pm\!0.040\) & \(0.765\!\pm\!0.045\) \\
\midrule
\multicolumn{5}{@{}l@{}}{\textit{SKM-TEA}} \\
\addlinespace[2pt]
\multirow{2}{=}{\raggedright Pathology classification} & DESS E1 & \(0.597\!\pm\!0.041\) & \(0.642\!\pm\!0.056\) & \(\mathbf{0.659\!\pm\!0.054}\) \\
 & DESS E2 & \(\mathbf{0.671\!\pm\!0.048}\) & \(0.651\!\pm\!0.050\) & \(0.623\!\pm\!0.053\) \\
\bottomrule
\end{tabularx}
\end{minipage}
\end{table*}
\FloatBarrier

For chest CT, average pooling achieves the highest mean macro AUROC on CT-RATE (0.827).
On RadChestCT, AnyMC3D scores slightly higher than average pooling before rounding, with both reported as 0.711.
AnyMC3D also leads on COVID-CT-MD (0.898), compared with 0.882 for average pooling and 0.877 for MedSliM\textsubscript{single}.

\begin{table*}[pos=!htbp,width=\textwidth]
\centering
\normalfont\small
\renewcommand{\arraystretch}{1.14}
\setlength{\tabcolsep}{4pt}
\begin{minipage}{\textwidth}
\caption{\textbf{Comparison of aggregation approaches on chest CT using frozen FlexiCT-2D features.} All approaches use task-specific MLP classifiers. \(\overline{\text{FlexiCT-2D}}\) denotes uniform average pooling. Results are test-set macro AUROC \(\pm\) standard deviation from 1,000 bootstrap resamples. RadChestCT uses CT-RATE-trained classifiers without refitting. Bold indicates the highest mean AUROC per task.}
\label{tab:chest_aggregation_comparison}
\begin{tabularx}{\linewidth}{@{}>{\raggedright\arraybackslash}X*{3}{>{\centering\arraybackslash}X}@{}}
\toprule
Dataset & MedSliM\textsubscript{single} & AnyMC3D & \(\overline{\text{FlexiCT-2D}}\) \\
\midrule
CT-RATE & \(0.824\pm0.006\) & \(0.821\pm0.006\) & \(\mathbf{0.827\pm0.006}\) \\
RadChestCT & \(0.702\pm0.003\) & \(\mathbf{0.711\pm0.003}\) & \(0.711\pm0.003\) \\
COVID-CT-MD & \(0.877\pm0.038\) & \(\mathbf{0.898\pm0.033}\) & \(0.882\pm0.037\) \\
\bottomrule
\end{tabularx}
\end{minipage}
\end{table*}
\FloatBarrier

\subsection{Representation quality}
\label{sec:representation_quality}

Temperature-weighted kNN classification evaluates diagnostic prediction from neighboring volume embeddings without fitting an additional classifier (\appref{app:knn_evaluation}).

\begin{figure}[pos=!htbp]
\centering
\includegraphics[width=0.46\textwidth]{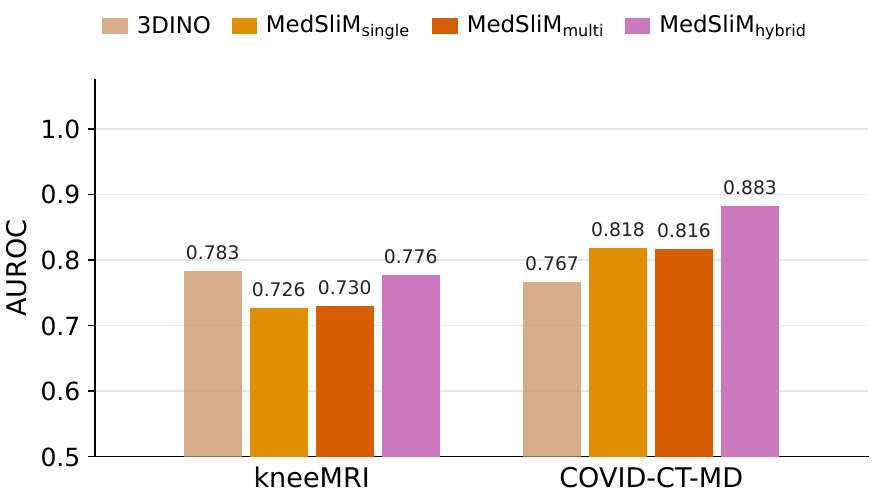}
\caption{\textbf{Nearest-neighbor classification of frozen volume embeddings.} Macro AUROC is shown for kneeMRI ACL grading and COVID-CT-MD diagnosis using 3DINO and MedSliM representations under single-, multi-, and hybrid-FM inference. The kNN protocol is described in \appref{app:knn_evaluation}.}

\label{fig:knn_results}
\end{figure}

On kneeMRI, 3DINO achieves the highest kNN macro AUROC (0.783), followed by MedSliM\textsubscript{hybrid} (0.776), MedSliM\textsubscript{multi} (0.730), and MedSliM\textsubscript{single} (0.726), as shown in \figref{fig:knn_results}.

On COVID-CT-MD, all three MedSliM modes exceed 3DINO (0.767).
Hybrid inference achieves macro AUROC 0.883, compared with 0.818 for single-FM inference and 0.816 for multi-FM inference.

\FloatBarrier

\subsection{Computational efficiency}
\label{sec:computational_efficiency}

\begin{figure*}[pos=!htbp]
\centering
\includegraphics[width=\textwidth]{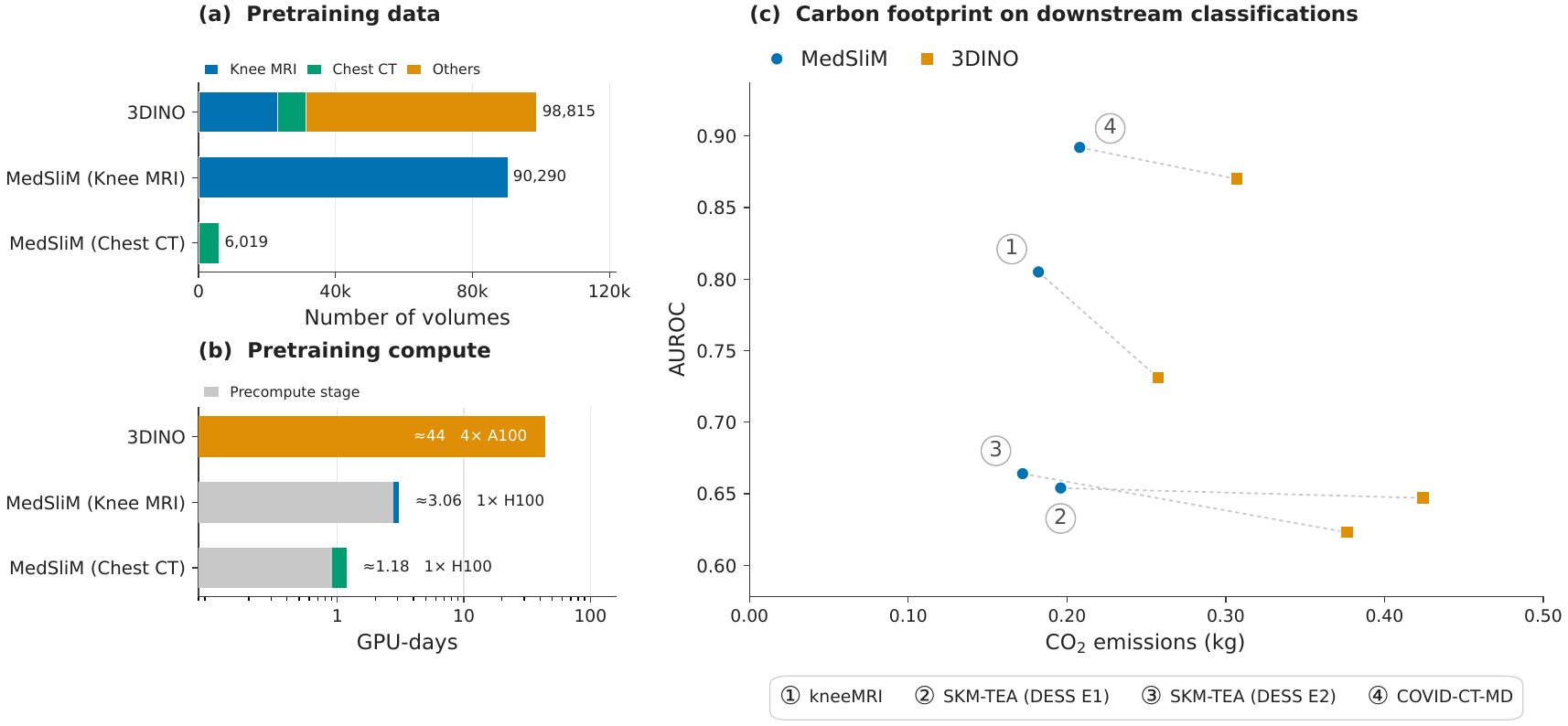}
\caption{\textbf{Pretraining resources and downstream efficiency.} (a) Number of pretraining volumes by imaging domain. (b) Pretraining GPU-days, including slice-feature precomputation (gray) and feature-space contrastive pretraining for MedSliM. MedSliM runs use one H100, while the published 3DINO estimate uses four A100 GPUs and a different pretraining scale~\citep{xu2025_3dino}. These costs are not directly comparable. (c) Mean macro AUROC versus downstream CO\(_2\)-equivalent emissions estimated with CodeCarbon~\citep{codecarbon}. Hybrid-FM inference is used for MedSliM on all four tasks. Both methods are evaluated under the same hardware setup, with emissions covering feature extraction and model inference.}
\label{fig:computational_efficiency}
\end{figure*}

\figref{fig:computational_efficiency} reports pretraining resources and downstream classification performance in relation to estimated emissions.
MedSliM pretraining requires approximately 3.06 GPU-days for knee MRI and 1.18 GPU-days for chest CT on a single H100.
These totals include slice-feature precomputation and feature-space contrastive pretraining, but exclude the original pretraining of the reused 2D FMs.
Feature precomputation accounts for most of the reported cost, and the resulting embeddings can be reused across volume-model training and downstream experiments.
The costs in \figref{fig:computational_efficiency}(b) are not directly comparable because 3DINO cost is taken from its publication and refers to pretraining on nearly 100,000 volumes on different hardware~\citep{xu2025_3dino}, and because MedSliM cost does not include the pretraining of the existing 2D FMs that it reuses.

\FloatBarrier

For the downstream comparison, hybrid-FM inference is used for kneeMRI ACL grading, SKM-TEA pathology classification on DESS E1 and E2, and COVID-CT-MD diagnosis.
Under the same hardware setup, it achieves nominally higher mean macro AUROC and lower estimated CO\(_2\)-equivalent emissions than 3DINO on all four tasks (\figref{fig:computational_efficiency}(c)).
The emissions estimates include feature extraction and model inference.

\subsection{Ablation studies}
\label{sec:results_ablations}

We summarize pretraining and inference ablations, with additional configurations and results provided in \appref{app:ablations}.
We also present analyses of pretraining data scaling and downstream data efficiency, examining how increasing the size of the pretraining corpus and limiting the availability of diagnostic annotations for downstream training affect classification performance.

\subsubsection{Pretraining ablations}
\label{sec:main_pretraining_ablations}

Cross-FM random-pair pretraining adapted from COBRA~\citep{lenz2025cobra} uses one randomly selected FM per contrastive view, while MedSliM uses a learned router to adaptively aggregate features from an FM subset within each view.
MedSliM achieves higher mean AUROC across all three evaluated inference configurations on sagittal MRNet meniscal-tear classification, supporting the combined use of FM subsets and adaptive aggregation during pretraining.
Analysis of the pretrained routers shows different FM weighting profiles in knee MRI and chest CT, indicating that their learned fusion preferences vary between imaging domains (Appendix \figref{fig:app_router_usage}).

To assess the choice of sequence encoder, we replace Mamba-2 with a Transformer while keeping FM routing, ABMIL pooling, and the inference configuration fixed.
Both encoders achieve similar AUROC, while Mamba-2 uses approximately 38\% fewer trainable parameters.

We also examine how the choice of FMs and the slice sampling strategy used in pretraining affect downstream performance and pretraining cost.
Adding the natural-image encoders DINOv2 and DINOv3 to the biomedical collection does not improve mean AUROC, indicating that using more FMs alone does not ensure better performance.
Central cropping and fixed-length slice sampling reduce pretraining time from 20 to 9 hours while achieving a slightly higher mean AUROC than processing all slices.
Detailed configurations and results are provided in \appref{app:pretrain_ablations}.

\paragraph{Data Scaling.}
\label{sec:data_scaling}

Starting with MRNet, we progressively add knee MRI cohorts to assess how broader pretraining data affect downstream classification.
All runs use the same seven biomedical FMs, Mamba-2 encoder, adaptive routing, and ABMIL pooling, with two disjoint subsets of three FMs forming each contrastive view pair.
We evaluate single-FM and multi-FM inference on sagittal MRNet meniscal-tear classification.

\begin{figure*}[pos=!htbp]
\centering
\includegraphics[width=\textwidth]{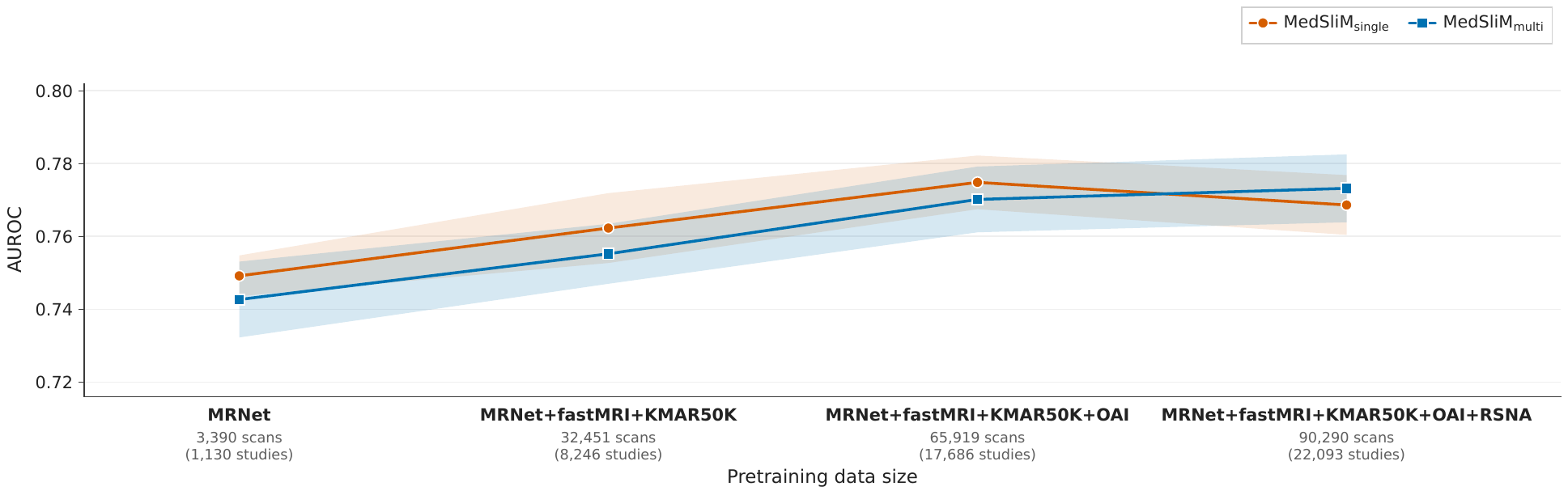}
\caption{\textbf{Pretraining data scaling for MRNet meniscal-tear classification.} Performance is reported as mean AUROC across downstream folds, with shaded bands showing \(\pm1\) standard deviation. MedSliM\textsubscript{single} and MedSliM\textsubscript{multi} compute attention using MRI-CORE and all seven pretraining FMs, respectively. Both aggregate original MRI-CORE embeddings.}
\label{fig:data_scaling}
\label{fig:app_data_scaling}
\end{figure*}
\FloatBarrier

As shown in \figref{fig:data_scaling}, mean AUROC increases for both inference modes as pretraining cohorts are added through OAI. 
Adding RSNA slightly decreases mean AUROC for single-FM inference and slightly increases it for multi-FM inference. 
These changes are small relative to the variation across folds.

\subsubsection{Downstream ablations}
\label{sec:main_inference_ablations}

The inference ablations show that the most effective aggregation features depend on the source FM (Appendix \tableref{tab:app_pooling_targets}).
Post-adapter features improve mean AUROC for several FMs, whereas original MRI-CORE and Curia embeddings remain more effective for kneeMRI ACL grading.
Hybrid inference achieves the highest mean AUROC in this comparison (0.793) by applying attention computed from MRI-CORE features to UniMedCLIP embeddings, demonstrating that aggregation can incorporate an FM excluded from pretraining.
Computing attention from all seven pretraining FMs for the same UniMedCLIP embeddings yields a lower mean (0.768), supporting joint selection of the attention source and aggregation features.
Additional comparisons with multi-series fusion and sequence-encoder adaptation are reported in \appref{app:multiseries_fusion_ablation}, and \appref{app:adaptation_ablation}, respectively.

\paragraph{Downstream data efficiency.}
\label{sec:label_efficiency}

\begin{figure*}[pos=!htbp]
\centering
\includegraphics[width=0.9\textwidth]{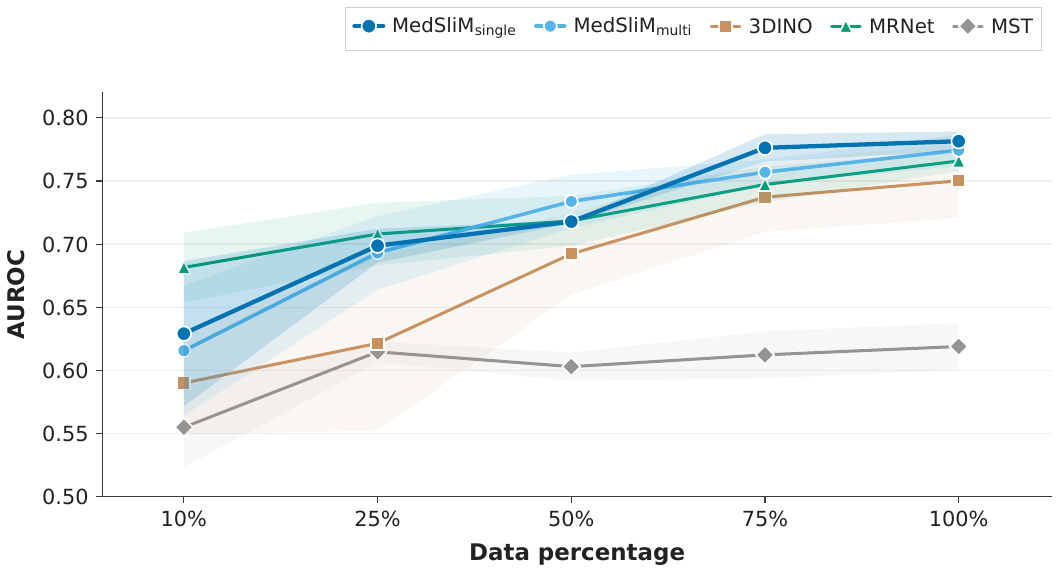}
\caption{\textbf{Downstream data efficiency on kneeMRI ACL grading.} Results are mean macro AUROC across downstream folds, with shaded bands showing \(\pm1\) standard deviation. Fractions refer to annotated training data only, with validation and test sets held fixed. MedSliM\textsubscript{single} and MedSliM\textsubscript{multi} compute slice attention using MRI-CORE and all seven pretraining FMs, respectively. Both modes aggregate original MRI-CORE embeddings.}
\label{fig:label_efficiency}
\end{figure*}

We assess downstream data efficiency by reducing the fraction of annotated training cases in each kneeMRI fold while keeping validation and test data fixed (\figref{fig:label_efficiency}).
Single-FM MedSliM achieves a mean macro AUROC of 0.776 with 75\% of the training annotations, close to 0.782 with the full training set.
At the 10\% fraction, MRNet has the highest mean AUROC (0.682 versus 0.629 for single-FM MedSliM).
These results support MedSliM under moderate reductions in diagnostic supervision, while MRNet retains an advantage when very few annotations are available.

\FloatBarrier

%% file: sections/06_discussion.tex
\section{Discussion}
\label{sec:discussion}

MedSliM learns volume embeddings by combining pretrained slice representations while keeping the two-dimensional image encoders frozen.
The aggregation model is pretrained without diagnostic labels and reused across tasks within each imaging domain by training only a downstream classifier.
Separating the features used to compute attention from those being aggregated allows the diagnostic feature source to be selected after pretraining.

On MRNet, MST leads on coronal and axial abnormality detection, whereas MedSliM achieves higher mean AUROC than MST for ACL and meniscal-tear detection across all three acquisition planes (Table~\ref{tab:knee_mri_results}).
Performance across these targets and ACL severity grading supports reuse across diagnostic objectives, although the strongest representation depends on the task and acquisition.
MRNet and 3DINO numerically exceed all MedSliM modes on axial abnormality detection (0.916 and 0.909 versus 0.878 at best).
MRNet also leads on axial meniscal-tear detection (0.772 versus 0.761), whereas 3DINO narrowly leads on coronal ACL-tear detection (0.855 versus 0.852).
On axial ACL-tear detection, single-FM and multi-FM MedSliM exceed 3DINO numerically (0.878 and 0.873 versus 0.863).

On SKM-TEA, MRNet achieves the highest macro AUROC on DESS E2 (0.715 versus 0.671 for single-FM MedSliM) but not on DESS E1 (0.597), and no pairwise difference in macro AUROC between models is statistically significant (Appendix Table~\ref{tab:app_pvalues_skmtea}).
The gain is concentrated in effusion (\figref{fig:skmtea_echo_change}), where MRNet rises from 0.670 to 0.951 (+0.28), the largest per-finding increase among the evaluated models.
MRNet is also the only model whose confidence interval for the macro AUROC change between echoes excludes zero.
For effusion, single-FM MedSliM and MST improve similarly (+0.22 and +0.21), multi-FM and hybrid MedSliM gain less (+0.10 and +0.08), and 3DINO changes little (0.793 versus 0.788).
The larger gains partly reflect lower effusion AUROC on E1 (MST 0.478, single-FM MedSliM 0.655, and MRNet 0.670).
Effusion is a large, diffuse fluid signal that the additional T2 weighting of the second echo may make easier to detect, although its diffusion weighting could counteract this effect~\citep{chaudhari2021qdess,devries2021qdesssynovitis}.
A ConvNet could exploit stronger contrast through local intensity features, consistent with a local spatial inductive bias and potential data efficiency~\citep{dascoli2021convit}.
With only 36 test scans, smaller changes in the other findings remain uncertain.

On chest CT, classifiers trained on CT-RATE retain advantages over the main baselines for several abnormalities when applied to RadChestCT without refitting (\figref{fig:ct_finding_profiles}).
The differences from MST on RadChestCT are not statistically significant.

The aggregation ablations support selecting the attention source and diagnostic features separately (Appendix Table~\ref{tab:app_pooling_targets}).
Pretrained slice weights can be applied to embeddings from an FM excluded from MedSliM pretraining without retraining the volume encoder.
The effective pairing varies with the downstream task.

Single-FM inference also offers a practical option when feature-extraction resources are limited.
On RadChestCT, it achieves macro AUROC 0.702 compared with 0.700 for multi-FM inference.
Both modes improve as pretraining cohorts are added up to OAI, so a single FM at inference can still benefit from broader pretraining data (\figref{fig:data_scaling}).
FM-subset routing also yields higher mean AUROC than cross-FM random-pair pretraining, whereas adding natural-image encoders yields no further improvement (\appref{app:pretrain_ablations}).

During pretraining, the contrastive objective pulls the two FM-subset views of a volume together and rewards information that the subsets share.
Aggregating original FM embeddings at inference retains information specific to the selected FM, although the pretraining objective does not explicitly encourage preservation of complementary information.

The kNN and MLP evaluations give different rankings on kneeMRI, whereas all three MedSliM modes exceed 3DINO in kNN AUROC on COVID-CT-MD (\figref{fig:knn_results}).
The COVID-CT-MD result suggests that local similarity in MedSliM embeddings is more closely associated with diagnostic labels.
Exploratory UMAP projections show clearer grouping by acquisition plane than by pathology for 3DINO and all three MedSliM inference modes, suggesting that acquisition characteristics influence the visible organization of the embeddings (\figref{fig:app_embedding_projection}).
MedSliM and 3DINO learn their volume representations without diagnostic supervision, so pathology-specific clustering is not an explicit training objective.
Diagnostic information may be encoded in combinations of features in the original high-dimensional space that are not apparent in a two-dimensional UMAP projection.
The MLP results show that this visual overlap can coexist with useful diagnostic information in the original embeddings.

With 25\% fewer training annotations on kneeMRI, single-FM MedSliM achieves macro AUROC 0.776 compared with 0.782 using the full training set (\figref{fig:label_efficiency}).
This small decrease supports reuse with moderately fewer annotations, but MRNet leads at the smallest annotation budget.
MRNet's supervised training and CNN architecture may both contribute to this advantage, but their effects are not isolated by the comparison.

Uniform averaging of the same frozen slice features remains competitive with both MedSliM's self-supervised aggregation and AnyMC3D's supervised query pooling (Tables~\ref{tab:knee_aggregation_comparison} and~\ref{tab:chest_aggregation_comparison}).
AnyMC3D's gains on some tasks suggest that diagnostic supervision can help tailor slice weighting, although its original study also found average pooling competitive~\citep{liu2026revisiting2dfoundationmodels}.
COBRA, by comparison, reports higher average AUROC than mean patch embeddings in histopathology~\citep{lenz2025cobra}.
Neighboring MRI slices may repeatedly depict the same anatomy or an extensive finding such as joint effusion, allowing diagnostic evidence to be retained through uniform averaging.
Histopathology patches can sample regions with different tumor, stroma, and immune-cell composition, potentially increasing the value of selective aggregation.
Differences in encoders, tasks, and training data preclude attributing this contrast to imaging domain alone. The proposed explanations require matched comparisons of feature granularity, slice relevance, and aggregation supervision.

\figref{fig:app_attention_examples} contrasts attention within MRI slices with weighting across slices in two ACL-tear examinations.
Within slices, MRI-CORE shows broad, smooth attention over the central joint, whereas UniMedCLIP shows scattered peaks, including along bone margins.
Across slices, MedSliM\textsubscript{single} and AnyMC3D give higher weights around the annotated range, although the single-FM peaks extend beyond it.
MedSliM\textsubscript{multi} instead emphasizes more distant, unannotated slices.
One possible explanation is that routing mixes projected FM features differently at each slice, weakening cues captured mainly by one FM or introducing variation between adjacent representations unrelated to pathology.
This could shift attention toward shared anatomical cues, but the examples do not establish that routing causes the displacement.

These visualizations do not establish lesion localization or explain diagnostic predictions.
Central slices may receive higher weights because they contain the relevant anatomy, and the available slice-level annotations cannot validate the in-plane maps against lesion boundaries.
Two examinations cannot distinguish lesion sensitivity from anatomical preference or neighboring-slice redundancy.
Visually plausible weighting also need not imply better classification, as single-FM and multi-FM inference achieve similar kneeMRI macro AUROC (0.790 and 0.784).
The highest kneeMRI AUROC (0.805) is obtained by combining MRI-CORE-derived slice weights with UniMedCLIP embeddings, suggesting that the features being aggregated also matter when interpreting attention profiles.

Hybrid-FM MedSliM has lower estimated downstream emissions than 3DINO when feature extraction and model inference are included (\figref{fig:computational_efficiency}).
Its numerical AUROC advantages are not statistically significant.
The pretraining costs are not directly comparable because the models use different data scales and hardware, and the MedSliM total excludes the original pretraining of the reused 2D FMs.
The downstream comparison uses hybrid-FM inference on all four tasks, so its emissions advantage should not be generalized to every inference mode.
Multi-FM inference requires feature extraction from the full FM collection and could incur higher emissions than 3DINO, but a direct emissions comparison is needed to confirm this.

The principal pretraining ablations and scaling study evaluate only one MRNet task, and the routing comparison changes subset construction and adaptive fusion jointly.
A matched single-FM pretraining comparison is needed to isolate the contribution of multiple pretraining FMs.
The scaling experiment also adds data from different sources, so the limited gain after RSNA cannot be attributed to corpus size alone.
Adaptation benefits also vary by task. Fine-tuning does not improve kneeMRI AUROC under the evaluated settings, whereas joint adaptation improves SKM-TEA query fusion (Appendix~\ref{app:adaptation_ablation}).
Multi-series fusion does not consistently exceed the strongest individual plane or echo. On MRNet, both fusion strategies improve meniscal-tear AUROC over coronal imaging but remain below sagittal-only classification for abnormality and ACL-tear detection (Appendix Tables~\ref{tab:app_mrnet_fusion} and~\ref{tab:app_skmtea_fusion}).

The MRI-CORE--UniMedCLIP hybrid pairing was selected after inspecting test results. Its reported performance may therefore be optimistic and requires independent confirmation with pairings selected on validation data.
For chest CT, FlexiCT-2D lists CT-RATE among its pretraining sources (\secref{sec:fm_choices}).
Although the CT-RATE test volumes were excluded from its pretraining, exposure to the same data distribution may favor CT-RATE over RadChestCT and COVID-CT-MD.

The bootstrapped standard deviations in the main comparisons and the across-fold standard deviations in the five-fold ablations reflect different sources of variation and should not be interpreted interchangeably.
The main comparisons use one fitted classifier per configuration, so variability across training runs remains unassessed.

On kneeMRI, the hybrid configuration has the highest mean macro AUROC but identifies only one of the 11 complete tears at the evaluated thresholds, compared with three for single-FM and two for multi-FM inference (Appendix Figure~\ref{fig:app_kneemri_confusion}).
Frequent confusion between complete and partial tears shows why severity assignment at the chosen operating threshold must be assessed alongside AUROC.
Only 11 complete tears are available in the test set, and the small SKM-TEA and COVID-CT-MD test cohorts similarly limit conclusions about individual diagnoses.

Representing each slice by a \texttt{[CLS]} token or pooled patch features compresses local anatomical and pathological information into one global vector without retaining individual patch representations and their locations.
Subsequent aggregation cannot recover subtle lesion characteristics or local relationships discarded during slice encoding.
Such compression could limit fine-grained classification and gains from larger pretraining corpora, although its contribution to the observed scaling plateau remains untested.

Future work should test how the pretraining objective affects diagnostic transfer.
Matched comparisons could assess diagnosis-supervised contrastive learning (SupCon)~\citep{khosla2020supervisedcontrastive} alongside label-free alternatives based on DINO-style self-distillation~\citep{caron2021emerging} and JEPA-style masked latent prediction~\citep{assran2023ijepa}, with router balancing ablated separately.
Diagnostic performance and transfer to other targets should be evaluated at matched annotation budgets for supervised methods.
Retaining compact in-plane patch-token features and their locations alongside global embeddings would test whether finer information improves prediction and attention alignment with annotated lesions.
Selective slice-encoder adaptation could then be evaluated where frozen features remain insufficient.
Pretraining across anatomical regions within each modality, with evaluation on regions excluded from pretraining, would assess broader reuse while monitoring performance within each region.
Additional downstream tasks, such as lesion localization and outcome prediction, would test the usefulness of these representations beyond volume-level classification.

Learning relationships across views during pretraining could improve the current multi-series fusion.
TomoGraphView aggregates omnidirectional slices using their geometric relationships~\citep{KIECHLE2026104174}, whereas Raptor compresses patch features from three orthogonal views using train-free random projections~\citep{an2025raptorscalabletrainfreeembeddings}.
For MedSliM, these approaches motivate testing whether conditioning aggregation on view orientation and acquisition contrast improves the use of complementary information.
Such experiments should distinguish reformatted views of one volume from separately acquired MRI planes or echoes, and assess gains against the strongest individual acquisition while accounting for anisotropic resampling and additional feature-extraction costs.

A longer-term aim is to relate different medical observations of a patient to a shared representation of their physiological state, as proposed by the Latent Space Hypothesis~\citep{Patel2025LatentSpace}.
The Platonic Representation Hypothesis addresses a related question of whether independently trained models converge toward common representations~\citep{huh2024platonicrepresentationhypothesis}.
For JEPAs, \citet{balestriero2026provingimprovingplatonicrepresentation} establish equivalence up to rotation under assumptions about positive pairs representing the same underlying state.
MedSliM currently aligns FM-subset views of the same acquisition within each imaging domain.
An extension could form positive pairs from matched multimodal observations and test whether alignment preserves both shared findings and diagnostic information specific to each modality.

%% file: sections/07_conclusion.tex
\section{Conclusion}
\label{sec:conclusion}

We introduced MedSliM, a model-agnostic framework that extends frozen two-dimensional foundation models to volumetric representation learning through self-supervised aggregation.
Learning from precomputed slice features allows the pretrained aggregation model to be reused across diagnostic targets by training only a downstream classifier.
Separating attention computation from feature aggregation further enables the use of embeddings from a foundation model excluded from pretraining, without retraining MedSliM.
Evaluations across six knee MRI and chest CT datasets support transfer across tasks and cohorts, with selected configurations achieving nominally higher mean AUROC and lower estimated downstream emissions than 3DINO on four tasks.
Together, these findings demonstrate the practical value of learning volumetric representations by reusing existing image features, without additional image-encoder pretraining.
A longer-term goal is to align volumetric representations across imaging modalities in shared medical latent spaces while preserving diagnostically relevant anatomical and pathological information.

%% file: supplement/supplement.tex
\newsavebox{\medslimappendixtablebox}
\newlength{\medslimdomainwidth}
\newlength{\medslimevalwidth}

\clearpage
\appendix
\numberwithin{table}{section}
\numberwithin{figure}{section}
\numberwithin{equation}{section}

\section{Data}
\label{app:datasets}

We use ten publicly available datasets covering knee MRI and chest CT.
MedSliM is pretrained separately on each domain.
\tableref{tab:app_pretraining_datasets} and \tableref{tab:app_evaluation_datasets} summarize the datasets used for pretraining and downstream evaluation, respectively.
\tableref{tab:app_acquisition_characteristics} summarizes the number of slices per volume across datasets and anatomical planes.

\begin{lrbox}{\medslimappendixtablebox}
\setlength{\linewidth}{\textwidth}
\normalfont\normalsize
\renewcommand{\arraystretch}{1.12}
\setlength{\tabcolsep}{6pt}
\begin{tabular*}{0.66\linewidth}{@{\extracolsep{\fill}}clr@{}}
\toprule
Domain & Dataset & \#Pretrain \\
\midrule
\multirow{5}{*}{Knee MRI} & MRNet & 3,390 \\
 & fastMRI & 27,618 \\
 & KMAR-50K & 1,443 \\
 & OAI & 33,468 \\
 & RSNA-Knee & 24,371 \\
\midrule
Chest CT & CT-RATE & 6,019 \\
\bottomrule
\end{tabular*}
\end{lrbox}
\begin{table}[pos=!htbp,width=\textwidth]
\centering
\normalfont\normalsize
\begin{minipage}{\textwidth}
\caption{\textbf{Overview of datasets utilized for MedSliM pretraining.} The number of volumes is reported for two clinical imaging domains, knee MRI and chest CT, with MedSliM pretrained separately in each domain.}
\label{tab:app_pretraining_datasets}
\label{tab:app_datasets}
\noindent\makebox[\linewidth][c]{\usebox{\medslimappendixtablebox}}
\end{minipage}
\end{table}

\begin{lrbox}{\medslimappendixtablebox}
\setlength{\linewidth}{\textwidth}
\normalfont\normalsize
\renewcommand{\arraystretch}{1.12}
\setlength{\tabcolsep}{4pt}
\renewcommand{\tabularxcolumn}[1]{m{#1}}
\settowidth{\medslimdomainwidth}{Knee MRI}
\setlength{\medslimevalwidth}{\dimexpr\linewidth-\medslimdomainwidth-8pt\relax}
\begin{tabular}{@{}c@{\hspace{8pt}}c@{}}
\toprule
Domain & \begin{tabularx}{\medslimevalwidth}[c]{@{}>{\raggedright\arraybackslash}m{0.20\medslimevalwidth}>{\raggedright\arraybackslash}X>{\centering\arraybackslash}m{0.18\medslimevalwidth}*{3}{>{\centering\arraybackslash}m{0.08\medslimevalwidth}}@{}}
Dataset & Clinical conditions & Classification type & \#Train & \#Val & \#Test \\
\end{tabularx} \\
\midrule
Knee MRI & \begin{tabularx}{\medslimevalwidth}[c]{@{}>{\raggedright\arraybackslash}m{0.20\medslimevalwidth}>{\raggedright\arraybackslash}X>{\centering\arraybackslash}m{0.18\medslimevalwidth}*{3}{>{\centering\arraybackslash}m{0.08\medslimevalwidth}}@{}}
MRNet & Abnormality, ACL tear, and meniscal tear & Binary\textsuperscript{[b]} & 2,712 & 678\textsuperscript{[a]} & 360 \\
kneeMRI & ACL injury severity & Multiclass & 587 & 147\textsuperscript{[a]} & 183 \\
SKM-TEA & Meniscal tear, ligament tear, cartilage lesion, and effusion & Multilabel & 172 & 66 & 72 \\
\end{tabularx} \\
\midrule
Chest CT & \begin{tabularx}{\medslimevalwidth}[c]{@{}>{\raggedright\arraybackslash}m{0.20\medslimevalwidth}>{\raggedright\arraybackslash}X>{\centering\arraybackslash}m{0.18\medslimevalwidth}*{3}{>{\centering\arraybackslash}m{0.08\medslimevalwidth}}@{}}
CT-RATE & 18 thoracic findings & Multilabel & 4,816 & 1,203\textsuperscript{[a]} & 606 \\
RadChestCT\textsuperscript{[c]} & 16 mapped findings & Multilabel & 2,286 & 984 & 360 \\
\mbox{COVID-CT-MD} & COVID-19, CAP, and normal & Multiclass & 195 & 49\textsuperscript{[a]} & 61 \\
\end{tabularx} \\
\bottomrule
\end{tabular}
\end{lrbox}
\begin{table}[pos=!htbp,width=\textwidth]
\centering
\normalfont\normalsize
\begin{minipage}{\textwidth}
\caption{\textbf{Overview of datasets utilized for MedSliM downstream evaluation.} Clinical conditions, classification types, and the number of volumes for the main classification comparisons are reported.}
\label{tab:app_evaluation_datasets}
\noindent\makebox[\linewidth][c]{\usebox{\medslimappendixtablebox}}
\par\smallskip
{\normalfont\footnotesize
\begin{tabularx}{\linewidth}{@{}l@{\hspace{0.5em}}>{\raggedright\arraybackslash}X@{}}
\textsuperscript{[a]} & For these datasets, 20\% of the training cohort is reserved for validation using label stratification grouped by patients to ensure no patient leakage between the training or validation set.\\
\addlinespace[3pt]
\textsuperscript{[b]} & We evaluate each MRNet condition as a separate binary task. This enables comparison of transferability to ACL and meniscal tear detection between SSL models and supervised models trained with abnormality labels. \\
\addlinespace[3pt]
\textsuperscript{[c]} & RadChestCT provides official training, validation, and test splits (listed for reference) and 83 abnormalities in its original annotation vocabulary. All 3,630 volumes are used for external evaluation, since no classifier is fitted on RadChestCT. \\
\end{tabularx}
\par}
\end{minipage}
\end{table}

\subsection{Knee MRI}
\label{app:knee_mri_datasets}
\paragraph{MRNet (pretraining and evaluation).}
MRNet~\citep{Bien2018DeeplearningassistedDF} contains 1,370 knee MRI examinations acquired at Stanford University Medical Center, with sagittal T2-weighted, coronal T1-weighted, and axial proton-density series.
The original study used 1,130 training examinations (1,088 patients), 120 tuning examinations (111 patients), and 120 reader-study validation examinations (113 patients).
The public release includes the training and tuning cohorts, with the latter distributed as the validation set.
Each examination is annotated with three binary labels by radiologists, covering abnormality, anterior cruciate ligament (ACL) tear, and meniscal tear.
We use all three planes from the public release, giving 3,750 volumes.
The training set is used for pretraining and for training downstream classifiers, while the public validation set serves as the held-out test set in our downstream experiments.

\paragraph{fastMRI (pretraining).}
fastMRI releases raw k-space and DICOM images for research on accelerated MRI reconstruction \citep{knoll2020fastmri,zbontar2018fastmri}. 
Each examination typically contains coronal proton-density with and without fat suppression, sagittal proton-density, sagittal T2 with fat suppression, and axial T2 with fat suppression.
We use 27,618 DICOM series from 5,926 of the 10,000 clinical examinations, comprising 5,743 axial, 11,935 coronal, and 9,940 sagittal volumes.
All retained series are used for self-supervised pretraining.

\paragraph{KMAR-50K (pretraining).}
KMAR-50K~\citep{xi2025kmar} provides 1,444 paired motion-corrupted and ground-truth knee MRI sequences for motion-artifact removal from a reported 1,190 patients at Sichuan Provincial People’s Hospital.
For pretraining, we retain only the ground-truth series from the two version 6 releases, excluding motion-corrupted images and N4-normalized, spatially registered derivatives.
The retained cohort contains 1,443 volumes, comprising 511 sagittal, 440 coronal, and 492 axial series. 

\paragraph{Osteoarthritis Initiative (pretraining).}
The Osteoarthritis Initiative (OAI)~\citep{peterfy2008oai} provides multicenter knee MRI acquired using a standardized 3\,T protocol.
Fat-suppressed 3D double-echo steady-state (DESS) was selected for quantitative cartilage morphometry, and the protocol also includes a T2 mapping acquisition.
In this study, we kept four diagnostic series from the baseline release, i.e., sagittal 3D DESS, sagittal intermediate-weighted turbo spin echo, coronal intermediate-weighted turbo spin echo, and coronal T1-weighted 3D FLASH.
Localizers, DESS multiplanar reformats, sagittal T2 maps, radiographs, and axial thigh series were excluded.
The retained cohort contains 33,468 volumes from 4,791 participants and 9,440 knees, including 19,013 sagittal and 14,455 coronal volumes.

\paragraph{RSNA-Knee Abnormality Detection Challenge (pretraining).}
The 2026 RSNA Knee Abnormality Detection AI Challenge~\citep{rsna-knee-abnormality-detection} provides knee MRI examinations from multiple imaging sites, paired with multilingual radiology reports.
Each examination contains acquisition series that may differ in imaging plane or pulse sequence.
This study uses only the challenge training cohort for MedSliM pretraining without clinical labels or report text, retaining 24,371 acquisition series: 9,864 sagittal, 8,609 coronal, and 5,898 axial volumes.

\paragraph{kneeMRI (evaluation).}
kneeMRI~\citep{stajduhar2017knee} contains 917 sagittal proton-density-weighted, fat-suppressed volumes acquired at Clinical Hospital Centre Rijeka on a Siemens Avanto 1.5\,T scanner.
The release provides three ACL grades, with 690 volumes labeled healthy, 172 partially injured, and 55 completely ruptured.
In the absence of official splits, we hold out 20\% of examinations for testing using seed 42 and stratification by ACL grade.
All series from an examination remain in the same set.
This gives 734 training volumes and 183 test volumes.

The public metadata identifies examinations (\texttt{examId}) and series (\texttt{seriesNo}), but no patient identifier~\citep{stajduhar2017knee} is provided.
We therefore assume that distinct examinations correspond to different patients.

\paragraph{SKM-TEA (evaluation).}
SKM-TEA~\citep{desai2021skmtea} provides sagittal quantitative DESS (qDESS) knee MRI from 155 patients scanned at Stanford Healthcare on one of two 3 T GE MR750 scanners. 
Each scan has two inherently registered echoes.
We preserve the official training/validation/test split of 86/33/36 scans and retain both echoes, giving 172/66/72 volumes.
Both echoes from a scan remain in the same set.
The 16 bounding-box categories are mapped to four scan-level labels for meniscal tear, ligament tear, cartilage lesion, and effusion.

\subsection{Chest CT}
\label{app:chest_ct_datasets}
\paragraph{CT-RATE (pretraining and evaluation).}
CT-RATE~\citep{hamamci2026ctrate} pairs non-contrast chest CT from Istanbul Medipol University Mega Hospital (May 2015–January 2023) with radiology reports and 18 report-derived finding labels.
The full release contains 50,188 reconstructed volumes from 25,692 scans of 21,304 patients.
We select subsets of the official training and validation cohorts to approximate the prevalence of the 18 findings to the source cohorts (see \tableref{tab:app_ctrate_prevalence}).
The training subset contains 6,019 volumes from 6,019 scans of 5,000 patients and the held-out test subset contains 606 volumes from 606 scans of 500 patients in the official validation cohort.
The training subset is used for self-supervised pretraining and for training downstream classifiers, whereas the subset of the official validation cohort is reserved for held-out testing.

\paragraph{RadChestCT (evaluation).}
RadChestCT~\citep{Draelos_2021} originally comprises 36,316 chest CT volumes from 19,993 patients, with 83 report-derived abnormality labels.
The publicly available cohort comprises 3,630 volumes from 3,072 patients, all included in the external transfer evaluation.
The source authors have standardized the intensities to Hounsfield units, clipped them to \([-1000,1000]\) HU, and resampled volumes to \(0.8\) mm isotropic resolution during dataset preparation.
All 3,630 volumes are used for external evaluation, because no classifier is fitted on RadChestCT.
The separately CT-pretrained MedSliM encoder and CT-RATE-trained classifier are retained without refitting or model selection on RadChestCT.
Findings are mapped to the CT-RATE vocabulary, excluding mosaic attenuation because there is no corresponding label available.

\paragraph{COVID-CT-MD (evaluation).}
COVID-CT-MD~\citep{afshar2021covidctmd} contains 305 chest CT volumes from 305 patients: 169 COVID-19, 60 community-acquired pneumonia (CAP), and 76 normal cases.
This dataset is evaluated as a multi-class classification task, and 20\% of patients are reserved for testing through diagnosis-stratified splitting, yielding 61 held-out test volumes.

\begin{lrbox}{\medslimappendixtablebox}
\setlength{\linewidth}{\textwidth}
\normalfont\normalsize
\renewcommand{\arraystretch}{1.12}
\setlength{\tabcolsep}{7pt}
\begin{tabular*}{\linewidth}{@{\extracolsep{\fill}}cllcc@{}}
\toprule
Domain & Dataset & View plane & \multicolumn{2}{c}{Slice statistics} \\
\cmidrule(l){4-5}
 & & & Mean $\pm$ SD & Median (range [min, max]) \\
\midrule
\multirow{16}{*}{Knee MRI} & MRNet & Sagittal & $30.4\pm6.9$ & $30\;([17,51])$ \\
 & & Coronal & $29.7\pm8.7$ & $30\;([17,58])$ \\
 & & Axial & $34.3\pm7.5$ & $35\;([19,61])$ \\
\cmidrule(l){2-5}
 & fastMRI & Sagittal & $32.2\pm4.0$ & $32\;([14,56])$ \\
 & & Coronal & $31.8\pm4.9$ & $32\;([12,75])$ \\
 & & Axial & $34.2\pm5.0$ & $34\;([11,90])$ \\
\cmidrule(l){2-5}
 & KMAR-50K & Sagittal & $22.3\pm1.5$ & $22\;([19,32])$ \\
 & & Coronal & $22.5\pm1.7$ & $22\;([12,32])$ \\
 & & Axial & $24.8\pm3.5$ & $25\;([20,40])$ \\
\cmidrule(l){2-5}
 & OAI & Sagittal & $98.5\pm61.4$ & $43\;([29,176])$ \\
 & & Coronal & $51.8\pm20.2$ & $41\;([16,88])$ \\
\cmidrule(l){2-5}
 & RSNA-Knee & Sagittal & $34.6\pm32.4$ & $30\;([11,320])$ \\
 & & Coronal & $28.3\pm6.2$ & $30\;([11,80])$ \\
 & & Axial & $39.8\pm32.0$ & $32\;([12,254])$ \\
\cmidrule(l){2-5}
 & kneeMRI & Sagittal & $30.9\pm2.3$ & $31\;([21,45])$ \\
\cmidrule(l){2-5}
 & SKM-TEA & Sagittal & $159.9\pm1.6$ & $160\;([144,168])$ \\
\midrule
\multirow{3}{*}{Chest CT} & CT-RATE & Axial & $301.5\pm109.1$ & $255\;([100,950])$ \\
 & RadChestCT & Axial & $401.6\pm40.4$ & $403\;([275,571])$ \\
 & COVID-CT-MD & Axial & $149.1\pm14.9$ & $148\;([108,195])$ \\
\bottomrule
\end{tabular*}
\end{lrbox}
\begin{table}[pos=!htbp,width=\textwidth]
\centering
\normalfont\normalsize
\begin{minipage}{\textwidth}
\caption{\textbf{Number of slices per volume across the study datasets.} Volumes used for pretraining and downstream evaluation are summarized by view plane as mean $\pm$ standard deviation, along with the median, minimum, and maximum.}
\label{tab:app_acquisition_characteristics}
\noindent\makebox[\linewidth][c]{\usebox{\medslimappendixtablebox}}
\par\smallskip
\end{minipage}
\end{table}

\begin{lrbox}{\medslimappendixtablebox}
\normalfont\normalsize
\renewcommand{\arraystretch}{1.12}
\setlength{\tabcolsep}{6pt}
\begin{tabularx}{\linewidth}{@{}>{\raggedright\arraybackslash}Xrrrr@{}}
\toprule
 & \multicolumn{2}{c}{Training set ratio (\%)} & \multicolumn{2}{c}{Validation set ratio (\%)} \\
\cmidrule(lr){2-3}\cmidrule(l){4-5}
Abnormality & Subset & Official & Subset & Official \\
\midrule
Medical material & 11.9 & 12.3 & 9.6 & 10.3 \\
Arterial wall calcification & 28.4 & 28.4 & 28.5 & 28.5 \\
Cardiomegaly & 10.8 & 11.3 & 10.9 & 10.7 \\
Pericardial effusion & 6.7 & 7.2 & 7.8 & 7.4 \\
Coronary artery wall calcification & 25.0 & 25.5 & 25.1 & 25.2 \\
Hiatal hernia & 14.5 & 14.3 & 13.0 & 13.7 \\
Lymphadenopathy & 26.1 & 25.9 & 26.2 & 26.0 \\
Emphysema & 19.4 & 19.3 & 19.8 & 19.7 \\
Atelectasis & 26.0 & 26.0 & 22.9 & 23.5 \\
Lung nodule & 45.1 & 45.3 & 44.2 & 44.8 \\
Lung opacity & 36.4 & 36.9 & 39.4 & 39.0 \\
Pulmonary fibrotic sequela & 26.4 & 26.7 & 27.1 & 27.3 \\
Pleural effusion & 11.9 & 12.1 & 12.7 & 12.4 \\
Mosaic attenuation pattern & 7.9 & 7.7 & 8.7 & 8.3 \\
Peribronchial thickening & 10.1 & 10.5 & 11.6 & 11.7 \\
Consolidation & 17.3 & 17.6 & 19.5 & 19.1 \\
Bronchiectasis & 9.9 & 10.0 & 11.6 & 10.9 \\
Interlobular septal thickening & 8.0 & 7.9 & 7.3 & 8.2 \\
\bottomrule
\end{tabularx}
\end{lrbox}
\begin{table}[pos=!htbp,width=\wd\medslimappendixtablebox]
\centering
\normalfont\normalsize
\begin{minipage}{\wd\medslimappendixtablebox}
\caption{\textbf{Overview of CT-RATE finding prevalence.} Positive-label ratios (\%) in the training and validation subsets are compared with those in their respective official source cohorts, providing insight into dataset composition.}
\label{tab:app_ctrate_prevalence}
\usebox{\medslimappendixtablebox}
\end{minipage}
\end{table}

\section{Implementation details}
\label{app:implementation}

\subsection{Feature extraction}
\label{app:feature_extraction}

\tableref{tab:app_foundation_models} summarizes the pretrained image encoders, their pretraining domains, and the slice-feature dimensions used in MedSliM.
All encoders remain frozen, and their slice embeddings are precomputed and stored for pretraining and downstream evaluation.

Each slice is adaptively cropped, padded, or resized to match the encoder's required image size by comparing its required width and height with the corresponding original dimensions.
When the target-to-source ratio exceeds 0.7, center cropping or padding is applied directly to the required size.
Otherwise, an intermediate crop or padding step is followed by resizing using bilinear interpolation.
Curia and FlexiCT-2D receive single-channel grayscale slices. For encoders expecting RGB input, each slice is replicated across three identical channels.

Intensity normalization follows the configuration used for each pretrained encoder.
Most encoders use checkpoint-specific channel means and standard deviations.
MRI-CORE instead applies per-slice min--max normalization to \([0,1]\), while Curia and FlexiCT-2D use per-slice standardization.
For CT inputs, Curia additionally clips values below \(-1000\) Hounsfield units (HU), whereas MedDINOv3 and FlexiCT-2D clip to \([-1000,1000]\) HU.

For hybrid-FM evaluation, we additionally extract original slice embeddings from Curia-2~\citep{saporta2026curia2} and UniMedCLIP-large~\citep{khattak2024unimedclip}.
These encoders are used only for aggregation and are excluded from MedSliM pretraining and attention computation.

\begin{table*}[pos=!htbp,width=\textwidth]
\centering
\normalfont\small
\caption{\textbf{Overview of pretrained foundation models utilized in MedSliM experiments.} Models are grouped by pretraining domain. Learning types, backbone architectures, image-encoder parameter counts, and extracted feature dimensions are reported. The last two columns investigate whether there is any overlap between the pretraining source of each FM and the downstream datasets considered in this study, and how the pretrained FM features are used in MedSliM.}
\label{tab:app_foundation_models}
\begin{tblr}{
  width = \linewidth,
  colspec = {Q[c,wd=0.075\linewidth] X[1.2,l] X[1.75,l] X[1.05,l] X[1.05,c] Q[c,wd=0.065\linewidth] Q[c,wd=0.065\linewidth] X[0.95,c] Q[c,wd=0.055\linewidth]},
  cells = {valign=m},
  colsep = 2.5pt, rowsep = 3pt,
  column{1} = {leftsep=0pt}, column{9} = {rightsep=0pt},
  cell{2}{1} = {r=2}{}, cell{4}{1} = {r=11}{},
  cell{2}{2} = {r=2}{}, cell{4}{2} = {r=4}{},
  cell{8}{2} = {r=2}{}, cell{11}{2} = {r=2}{},
  cell{13}{2} = {r=2}{},
  hline{1,15} = {0.8pt}, hline{2,4} = {0.4pt},
  hline{8,10,11,13} = {2-9}{0.4pt},
}
Group & {Pretraining\\domain} & Model & {Learning\\type} & Backbone & {Params\\(M)} & {Feat.\\dim.} & {Pretraining\\overlap\textsuperscript{[a]}} & Usage\textsuperscript{[b]} \\
General & Natural images & {DINOv2\\\citep{dinov2}} & Self-supervised & ViT-L/14 & 300 & 1024 & NR & P+E \\
 &  & {DINOv3\\\citep{dinov3}} & Self-supervised & ConvNeXt-L & 198 & 1536 & NR & P+E \\
Medical & Biomedical images and texts & {BiomedCLIP\\\citep{zhang2025biomedclipmultimodalbiomedicalfoundation}} & Image--text & ViT-B/16 & 86 & 512 & NR & P+E \\
 &  & {MedSigLIP\\\citep{sellergren2026medgemmatechnicalreport}} & Image--text & SoViT & 400 & 1152 & NR & P+E \\
 &  & {MedImageInsight\\\citep{codella2024medimageinsight}} & Image--label & DaViT & 360 & 1024 & NR & P+E \\
 &  & {UniMedCLIP-large\\\citep{khattak2024unimedclip}} & Image--text & ViT-L/14 & 304 & 768\textsuperscript{[c]} & NR & E \\
 & CXR images & {RAD-DINO\\\citep{perezgarcia2025raddino}} & Self-supervised & ViT-B/14 & 86 & 768 & NR & P+E \\
 &  & {Ark\\\citep{MA2026103828}} & Supervised & Swin-L & 197 & 1376\textsuperscript{[d]} & NR & P+E \\
 & MRI images & {MRI-CORE\\\citep{mricore2025}} & Self-supervised & ViT-B/16 & 86 & 768 & NR & P+E \\
 & CT images & {MedDINOv3\\\citep{meddinov32025}} & Self-supervised & ViT-B/16 & 86 & 768 & NR & P+E \\
 &  & {FlexiCT-2D\\\citep{flexict2d}} & Self-supervised & ViT & 144 & 864 & CT-RATE & P+E \\
 & CT and MRI images & {Curia\\\citep{dancette2025curia}} & Self-supervised & ViT-B & 86 & 768 & NR & P+E \\
 &  & {Curia-2\\\citep{saporta2026curia2}} & Self-supervised & ViT-B & 86 & 768 & NR & E \\
\end{tblr}
\par\smallskip
\parbox{\linewidth}{\normalfont\footnotesize
\textsuperscript{[a]} NR denotes ``none reported'', indicating that none of our evaluation datasets is listed among the reported pretraining sources. For FMs trained on proprietary or web-derived data, the overlap cannot be independently verified.\par
\textsuperscript{[b]} P denotes MedSliM pretraining, and E denotes downstream evaluation. Models marked E alone provide the embeddings aggregated during hybrid-FM inference and are not used in MedSliM pretraining.\par
\textsuperscript{[c]} UniMedCLIP-large features are 768-dimensional image embeddings extracted after the pretrained visual projection.\par
\textsuperscript{[d]} Ark features are extracted after the pretrained linear projection from 1536 to 1376 dimensions~\citep{MA2026103828}.}
\end{table*}
\FloatBarrier

\subsection{Pretraining details}
\label{app:pretraining}

\tableref{tab:app_training_hyperparameters} summarizes the pretraining architecture and optimization settings.
The soft-routing adapters, volumetric encoder, and contrastive heads are trained on precomputed slice embeddings extracted from frozen FMs.

The contrastive projector and online predictor use input layer normalization, a SiLU hidden activation, and output batch normalization.
Their dimensions and the component-specific dropout rates are listed in \tableref{tab:app_training_hyperparameters}.

Following the MoCo-v3~\citep{chen2021mocov3}, we scale the base learning rate linearly with the global batch size~\citep{goyal2017accurate}.
The resulting scaled learning rate is reached through linear warm-up of 50 epochs, followed by cosine decay to zero.
Teacher momentum increases from the initial teacher momentum towards 1 under a cosine schedule.

In addition to the symmetric InfoNCE objective used in MoCo-v3, we introduce a router importance-balancing penalty to discourage persistent concentration of routing weight on a small number of FMs.
The penalty encourages balanced average contributions, following the squared-deviation regularization principle in Skywork-MoE~\citep{wei2024skyworkmoe}.

Let \(u_{v,k}\) denote the average routing weight of FM \(k\) across the series in which it is selected for contrastive view \(v\).
The target routing weight \(t_{v,k}\) corresponds to uniform weighting within the sampled subsets, such as \(1/3\) when each subset contains three FMs.

All FM indices selected across the batch for view \(v\) form the set \(\mathcal{M}^{\mathrm{batch}}_v\).
The resulting balancing loss, averaged over the two views, is
\begin{equation}
    \mathcal{L}_{\mathrm{bal}}
    = \frac{1}{2}\sum_{v=1}^{2}
      |\mathcal{M}^{\mathrm{batch}}_v|
      \sum_{k\in\mathcal{M}^{\mathrm{batch}}_v}(u_{v,k}-t_{v,k})^2.
    \label{eq:app_router_balance}
\end{equation}
This encourages balanced average FM contributions while allowing routing weights to vary across slices.
The coefficient \(\lambda_{\mathrm{bal}}\) is specified in \tableref{tab:app_training_hyperparameters}.

\begin{lrbox}{\medslimappendixtablebox}
\setlength{\linewidth}{\textwidth}
\renewcommand{\arraystretch}{1.08}
\setlength{\tabcolsep}{4pt}
\normalfont\normalsize
\begin{tabularx}{0.80\linewidth}{@{}l>{\raggedright\arraybackslash}X@{}}
\toprule
Hyperparameter & Value \\
\midrule
\multicolumn{2}{l}{\textbf{Architecture}} \\
\multicolumn{2}{l}{\textit{Embedding MLP}} \\
\quad Output dimension & 1024 \\
\quad Dropout & 0.25 \\
\multicolumn{2}{l}{\textit{Router}} \\
\quad Routing temperature & 0.7 \\
\multicolumn{2}{l}{\textit{Mamba-2}} \\
\quad Model dimension & 1024 \\
\quad Number of blocks & 2 \\
\quad Dropout & 0.2 \\
\multicolumn{2}{l}{\textit{ABMIL}} \\
\quad Number of attention heads & 8 \\
\quad Hidden dimension per attention head & 256 \\
\quad Dropout & 0.25 \\
\multicolumn{2}{l}{\textit{Contrastive heads}} \\
\quad Projector hidden dimension & 4096 \\
\quad Predictor hidden dimension & 512 \\
\quad Output dimension & 256 \\
\quad Dropout & 0.2 \\
\midrule
\multicolumn{2}{l}{\textbf{Optimization}} \\
Optimizer & AdamW \\
Weight decay & 0.1 \\
Global batch size & 512 \\
Maximum training epochs & 2000 \\
Contrastive loss temperature & 0.2 \\
Gradient norm clipping threshold & 2.0 \\
Router-balancing coefficient \(\lambda_{\mathrm{bal}}\) & \(10^{-3}\) \\
Initial teacher momentum & 0.99 \\
Base learning rate & \(5\times10^{-4}\) \\
\bottomrule
\end{tabularx}
\end{lrbox}
\begin{table}[pos=!htbp,width=\textwidth]
\centering
\normalfont\normalsize
\begin{minipage}{\textwidth}
\caption{\textbf{MedSliM pretraining settings.} Architectural and optimization hyperparameters are reported.}
\label{tab:app_training_hyperparameters}
\noindent\makebox[\linewidth][c]{\usebox{\medslimappendixtablebox}}
\end{minipage}
\end{table}

\subsection{Downstream evaluation}
\subsubsection{MLP downstream classification}
\label{app:downstream}

For each downstream task, a two-layer MLP maps volume embeddings to classification outputs.
The classifier applies layer normalization, followed by a 512-unit hidden layer with SiLU activation and 50\% dropout, and a linear output layer matched to the task.
Binary and multilabel tasks use sigmoid outputs and weighted binary cross-entropy, while multiclass tasks use softmax outputs and weighted cross-entropy.
Class weights are estimated from the training data to account for class imbalance.

The training configuration uses AdamW with a learning rate of \(10^{-5}\), weight decay of 0.1, and a batch size of 4.
Training runs for up to 100 epochs, with the first 10\% allocated to learning-rate warm-up and an early-stopping patience of 15 epochs.

For multiclass tasks, AUROC is computed for each class using a one-versus-rest approach and averaged across classes.
As for multilabel tasks, the metrics are computed separately for each finding and averaged across findings.

\subsection{KNN evaluation}
\label{app:knn_evaluation}

We evaluate frozen volume representations using temperature-weighted \(k\)-nearest-neighbor (kNN) classification.
The number of nearest neighbors \(k\) is chosen as \(75\) for all tasks.

\section{Analysis of pretrained FM representations}
\label{app:fm_representation_analysis}

\subsection{Representational similarity}
\label{app:representation_analysis}

\begin{figure*}[pos=!htbp]
\centering
\includegraphics[width=\textwidth]{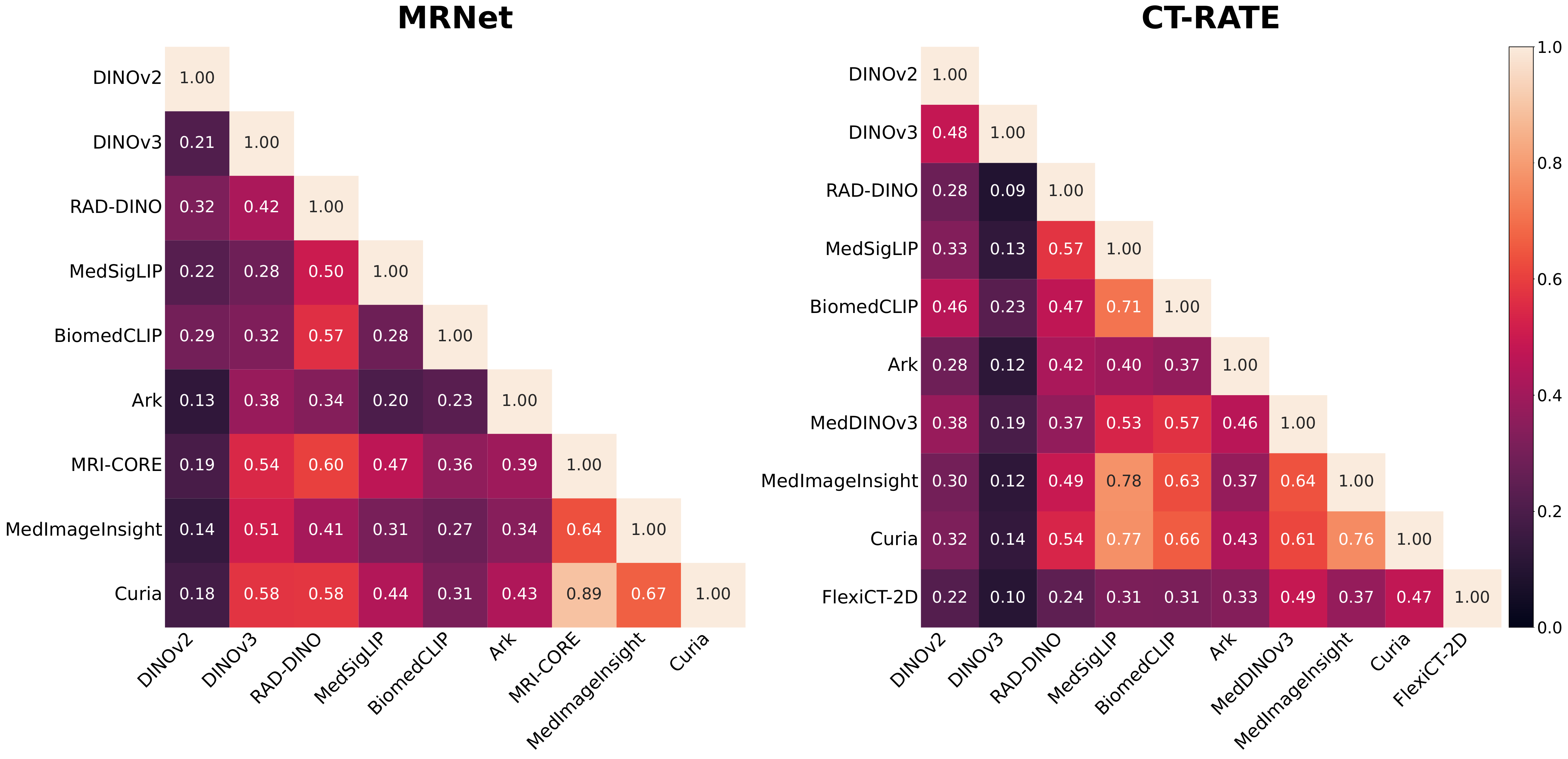}
\caption{\textbf{Similarity of frozen FM slice embeddings on MRNet and CT-RATE.} Pairwise linear CKA is shown for MRNet (left) and CT-RATE (right), using the same sampled slices across FMs within each dataset. Higher values indicate greater representational similarity. The lower triangle is displayed, with self-similarity equal to one on the diagonal.}
\label{fig:app_fm_cka}
\end{figure*}

To characterize the diversity of FM representations used by MedSliM, we compare original slice embeddings from frozen FMs on MRNet and CT-RATE using linear centered kernel alignment (CKA)~\citep{kornblith2019similarity}.
We compute CKA using an unbiased estimator of the Hilbert--Schmidt independence criterion~\citep{song2012dependence}, with higher values indicating greater representational similarity.
Within each dataset, all FMs are evaluated on the same slices sampled from the central portion of each volume.
\figref{fig:app_fm_cka} shows the resulting pairwise similarities for each imaging domain.

\FloatBarrier

The same FMs show different patterns of representational similarity on knee MRI and chest CT.
For example, MedSigLIP and MedImageInsight have a CKA of 0.31 on MRNet and 0.78 on CT-RATE.
MRI-CORE and Curia show the greatest overlap on MRNet (0.89).
Conversely, CT-pretrained FlexiCT-2D shows relatively low similarity to other FMs on CT-RATE, including the CT-pretrained MedDINOv3 (0.49), demonstrating that a shared pretraining domain does not imply similar representations.
Thus, the relationships among FM feature spaces depend on the imaging domain rather than following a fixed grouping across datasets.

These patterns motivate separate knee MRI and chest CT pretraining and the use of different FM subsets as alternative feature space views of the same series. 
We therefore treat the frozen FM features as potentially complementary sources of information, with adaptive routing learning their relative contributions at each slice.
CKA characterizes their representational diversity but does not assess whether these differences provide additional information for diagnosis.

\subsection{Learned FM routing}
\label{app:router_usage}

\begin{figure*}[pos=!htbp]
\centering
\includegraphics[width=\textwidth]{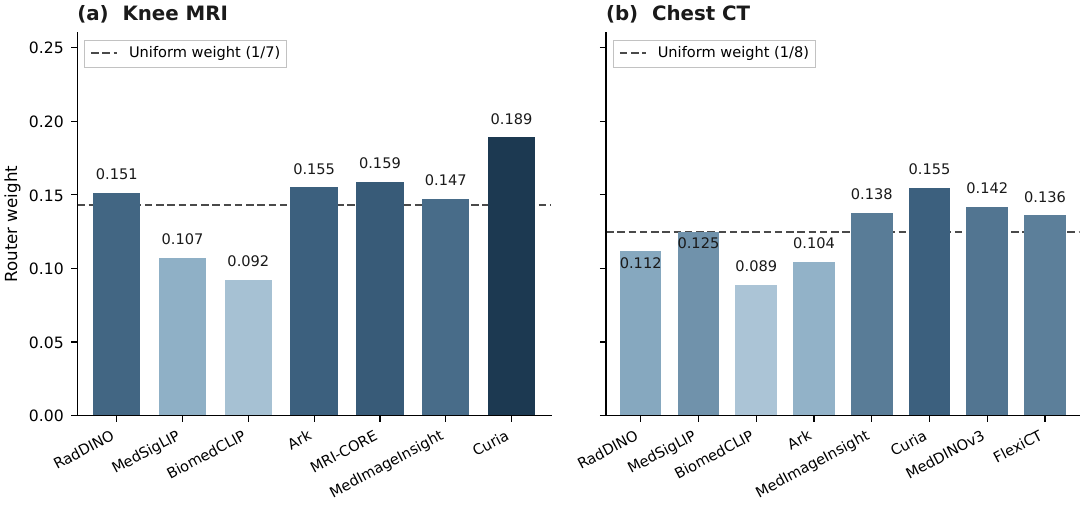}
\caption{\textbf{Foundation model routing weights for knee MRI and chest CT.} Bars summarize routing weights from the separately pretrained models. Dashed lines indicate uniform weighting across the seven knee MRI FMs and eight chest CT FMs, respectively. The router combines projected FM features adaptively through routing weights before passing into the sequence encoder to obtain slice attention.}
\label{fig:app_router_usage}
\end{figure*}

\figref{fig:app_router_usage} summarizes the learned FM routing weights for knee MRI and chest CT.
MRI-CORE and FlexiCT-2D receive above-uniform weights in knee MRI and chest CT, respectively, consistent with the router favoring features from models trained on the corresponding imaging domain.
Curia, pretrained on both CT and MRI, receives the largest router weight in both domains, further supporting the router's preference for features from models pretrained on the relevant imaging modalities.

\FloatBarrier

\section{Ablation studies}
\label{app:ablations}

We first describe the inference modes and evaluate inference choices, followed by ablations of the pretraining design.
Inference ablations use sagittal kneeMRI ACL severity, with additional datasets and tasks specified in the corresponding studies.
Pretraining ablations use sagittal MRNet meniscal-tear classification.

\subsection{Inference modes}
\label{app:inference_modes}

Building on COBRA's flexible inference design~\citep{lenz2025cobra}, MedSliM supports single-FM, multi-FM, and hybrid-FM inference.
These modes specify which FMs are used to compute slice attention and which FM provides the original embeddings for aggregation.
Here, \(\mathcal{M}\) denotes the subset of FMs used to compute slice attention.

\paragraph{Single-FM inference.}
A single FM \(k\) from the pretraining collection is selected, giving \(\mathcal{M}=\{k\}\).
The router leaves its projected features unchanged, so \(\mathbf{H}_{\mathrm{r}}=\mathbf{H}_k\).
Attention is computed as
\begin{equation}
    \mathbf{a}^{\mathrm{single}}
    = f_{\mathrm{att}}\!\left(f_{\mathrm{seq}}(\mathbf{H}_k)\right),
    \label{eq:single_fm_attention}
\end{equation}
and applied to the same FM's original embeddings, with \(k_{\mathrm{agg}}=k\).

\paragraph{Multi-FM inference.}
The router combines projected features from several pretraining FMs in \(\mathcal{M}\) into \(\mathbf{H}_{\mathrm{r}}\) according to \eqnref{eq:router_fusion}.
Attention is computed as
\begin{equation}
    \mathbf{a}^{\mathrm{multi}}
    = f_{\mathrm{att}}\!\left(f_{\mathrm{seq}}(\mathbf{H}_{\mathrm{r}})\right),
    \label{eq:multi_fm_attention}
\end{equation}
and applied to original embeddings from one selected FM, \(k_{\mathrm{agg}}\in\mathcal{M}\).
The number of selected FMs does not need to match the subset size used during pretraining.

\paragraph{Hybrid-FM inference.}
Slice attention is computed from one or more pretraining FMs using \eqnref{eq:single_fm_attention} or \eqnref{eq:multi_fm_attention}, then applied to original embeddings from a separate FM, \(k_{\mathrm{agg}}\notin\mathcal{M}\).
The aggregation FM may have been included in pretraining or may be previously unseen.
Its embeddings enter only the final aggregation step and do not pass through the pretrained projection adapters or router.

\par\addvspace{0.6\baselineskip}
All three modes use attention and aggregation features from the same acquisition series.
The resulting weights aggregate original FM embeddings according to \eqnref{eq:raw_pooling}.

We evaluate feature aggregation across the single-FM, multi-FM, and hybrid-FM modes described above, using MedSliM pretrained on all knee MRI pretraining cohorts.
With MedSliM frozen, we train task-specific MLP classifiers on the resulting volume embeddings (\tableref{tab:app_pooling_targets}).
For single-FM and multi-FM inference, we compare aggregation of original FM embeddings \(\mathbf{X}_{k_{\mathrm{agg}}}\), routed features \(\mathbf{H}_{\mathrm{r}}\) before Mamba-2, and contextualized features \(\mathbf{H}_{\mathrm{s}}\) after Mamba-2.
Within each FM configuration, all three targets use slice-attention weights computed from \(\mathbf{H}_{\mathrm{s}}\).
Original-feature aggregation uses the corresponding FM in single-FM mode and MRI-CORE in both multi-FM configurations.
The combination of MRI-CORE, MedImageInsight, and Curia is motivated by their pairwise CKA values on MRNet, which are the three highest among the evaluated FMs (0.64--0.89; \figref{fig:app_fm_cka}).
This subset provides a focused comparison of attention estimation from similar feature spaces.
For hybrid-FM inference, we aggregate original UniMedCLIP embeddings using attention computed from either MRI-CORE or all seven pretraining FMs.
We also pair MedImageInsight-derived attention with MRI-CORE embeddings and Curia-derived attention with Curia-2 embeddings.
UniMedCLIP~\citep{khattak2024unimedclip} is unseen during MedSliM pretraining and provides only the raw aggregation features.
Hybrid-FM inference aggregates only the original embeddings of the separate aggregation FM.
Post-adapter and post-encoder targets are therefore not applicable.

\begin{lrbox}{\medslimappendixtablebox}
\setlength{\linewidth}{\textwidth}
\normalfont\normalsize
\renewcommand{\arraystretch}{1.08}
\setlength{\tabcolsep}{4pt}
\renewcommand{\tabularxcolumn}[1]{m{#1}}
\begin{tabularx}{\linewidth}{@{}l*{3}{>{\centering\arraybackslash}X}@{}}
\toprule
\multirow{2}{*}{\shortstack[l]{FMs used to compute\\slice attention}} & \multicolumn{3}{c}{Aggregation features} \\
\cmidrule(l){2-4}
  & \shortstack{Raw (\(\mathbf{X}_{k_{\mathrm{agg}}}\))} & \shortstack{Post-adapter (\(\mathbf{H}_{\mathrm{r}}\))} & \shortstack{Post-encoder (\(\mathbf{H}_{\mathrm{s}}\))} \\
\midrule
\multicolumn{4}{@{}l@{}}{\textit{Single-FM inference}\textsuperscript{[a]}} \\
RAD-DINO & \(0.584\pm0.053\) & \(0.677\pm0.007\) & \(0.505\pm0.036\) \\
MedSigLIP & \(0.550\pm0.045\) & \(0.646\pm0.049\) & \(0.656\pm0.035\) \\
BiomedCLIP & \(0.570\pm0.012\) & \(0.621\pm0.020\) & \(0.629\pm0.014\) \\
Ark & \(0.558\pm0.029\) & \(0.672\pm0.012\) & \(0.616\pm0.031\) \\
MedImageInsight & \(0.684\pm0.017\) & \(0.705\pm0.024\) & \(0.662\pm0.016\) \\
Curia & \(0.744\pm0.007\) & \(0.724\pm0.015\) & \(0.566\pm0.061\) \\
MRI-CORE & \(\underline{0.782\pm0.008}\) & \(0.758\pm0.005\) & \(0.665\pm0.022\) \\
\addlinespace[5pt]
\multicolumn{4}{@{}l@{}}{\textit{Multi-FM inference}\textsuperscript{[b]}} \\
MedImageInsight, Curia, MRI-CORE & \(0.762\pm0.013\) & \(0.733\pm0.018\) & \(0.468\pm0.074\) \\
All pretraining FMs & \(0.774\pm0.013\) & \(0.706\pm0.013\) & \(0.604\pm0.054\) \\
\addlinespace[5pt]
\multicolumn{4}{@{}l@{}}{\textit{Hybrid-FM inference}} \\
All pretraining FMs\textsuperscript{[c]} & \(0.768\pm0.012\) & N/A & N/A \\
MRI-CORE\textsuperscript{[c]} & \(\mathbf{0.793\pm0.010}\) & N/A & N/A \\
MedImageInsight\textsuperscript{[d]} & \(0.775\pm0.018\) & N/A & N/A \\
Curia\textsuperscript{[e]} & \(0.718\pm0.005\) & N/A & N/A \\
\bottomrule
\end{tabularx}
\end{lrbox}
\begin{table*}[pos=!htbp,width=\textwidth]
\centering
\normalfont\normalsize
\begin{minipage}{\textwidth}
\caption{\textbf{Aggregation features and inference modes for kneeMRI ACL grading.} Results are reported as macro AUROC (mean \(\pm\) standard deviation across folds). ``Raw'' denotes original FM embeddings, ``Post-adapter'' features after projection and routing, and ``Post-encoder'' features after sequence encoding. ``All pretraining FMs'' includes the seven FMs listed under single-FM inference. Bold and underlining indicate the highest and second-highest mean AUROC, respectively. N/A denotes feature sources not applicable to hybrid-FM inference.}
\label{tab:app_pooling_targets}
\label{tab:app_readout_ablation}
\noindent\makebox[\linewidth][c]{\usebox{\medslimappendixtablebox}}
\par\smallskip
{\normalfont\footnotesize
\begin{tabularx}{\linewidth}{@{}l@{\hspace{0.5em}}>{\raggedright\arraybackslash}X@{}}
\textsuperscript{[a]} & The same FM supplies features for raw aggregation and attention computation. \\
\textsuperscript{[b]} & Raw aggregation uses MRI-CORE in both multi-FM configurations. \\
\textsuperscript{[c]} & Raw aggregation uses UniMedCLIP. \\
\textsuperscript{[d]} & Raw aggregation uses MRI-CORE. \\
\textsuperscript{[e]} & Raw aggregation uses Curia-2. \\
\end{tabularx}\par}
\end{minipage}
\end{table*}
\FloatBarrier

These results suggest a possible tradeoff between learning a shared feature space across FMs and retaining information specific to the target imaging domain.
Using post-adapter embeddings rather than raw FM embeddings for volume aggregation improves mean AUROC for all five FMs pretrained on chest radiographs or broad biomedical data, suggesting that the projected features help to better align to this MRI classification task.
In contrast, MRI-CORE and Curia, whose pretraining focuses on MRI or CT/MRI images, perform better with raw pooling, suggesting that their original embeddings already capture useful MRI information that further projection need not improve.
Post-encoder aggregation is generally weaker than post-adapter aggregation, with small gains only for MedSigLIP and BiomedCLIP.
This suggests that features used to model relationships between slices and compute attention are not necessarily the most effective features for downstream classification.
Retaining strong original FM embeddings for volume aggregation can therefore be beneficial, consistent with original-feature pooling in CHIEF and COBRA~\citep{wang2024chief,lenz2025cobra}.

Hybrid-FM inference using MRI-CORE-derived attention to aggregate UniMedCLIP embeddings achieves the highest mean AUROC (0.793), exceeding MRI-CORE single-FM inference (0.782) and both multi-FM configurations.
This demonstrates that an FM unseen during MedSliM pretraining can provide effective volume-aggregation features without participating in attention computation.
With the same UniMedCLIP aggregation features, attention computed from all seven pretraining FMs yields a lower mean (0.768), indicating that adding FMs to attention computation does not necessarily improve downstream performance.
MedImageInsight-derived attention also benefits from changing the aggregation source to MRI-CORE (0.775 versus 0.684 with MedImageInsight embeddings).
Unexpectedly, applying Curia's attention weights to Curia-2 embeddings lowers the AUROC score from 0.744 to 0.718.
The reason for such performance drop remains an open question for future investigation.
These contrasting results show that hybrid-FM inference offers flexibility in feature selection, with performance dependent on the particular FM combination.

\subsection{Downstream adaptation}
\label{app:adaptation_ablation}

For kneeMRI ACL grading, we compare classifier-only training, ABMIL fine-tuning, and full volume-model fine-tuning using multi-FM inference with MRI-CORE aggregation.
All configurations use the same MedSliM model pretrained on all knee MRI pretraining cohorts described in \appref{app:knee_mri_datasets}.

\begin{lrbox}{\medslimappendixtablebox}
\setlength{\linewidth}{\textwidth}
\normalfont\normalsize
\renewcommand{\arraystretch}{1.12}
\setlength{\tabcolsep}{4pt}
\begin{tabularx}{0.75\linewidth}{@{}>{\raggedright\arraybackslash}Xr@{}}
\toprule
Trainable modules & Macro AUROC \\
\midrule
MLP classifier & \(0.774\pm0.013\) \\
ABMIL pooling and MLP classifier & \(0.772\pm0.014\) \\
MedSliM sequence encoder and MLP classifier & \(0.765\pm0.013\) \\
\bottomrule
\end{tabularx}
\end{lrbox}
\begin{table*}[pos=!htbp,width=\textwidth]
\centering
\normalfont\normalsize
\begin{minipage}{\textwidth}
\caption{\textbf{Effect of downstream fine-tuning on kneeMRI ACL grading.} Results are macro AUROC (mean \(\pm\) standard deviation across five cross-validation folds). All experiments use multi-FM inference with MRI-CORE aggregation, and all slice encoders remain frozen.}
\label{tab:app_adaptation_ablation}
\noindent\makebox[\linewidth][c]{\usebox{\medslimappendixtablebox}}
\end{minipage}
\end{table*}
\FloatBarrier

Neither ABMIL pooling nor sequence-encoder fine-tuning improves the downstream AUROC over linear probing.
With using pretrained slice features, adaptation changes slice weighting and aggregation rather than the underlying image representations.
Such performance drops may reflect task-specific overfitting or sensitivity to optimization.
On the other hand, on SKM-TEA, fine-tuning the sequence encoder together with query-based fusion achieves a macro AUROC of 0.684, compared with 0.635 when the sequence encoder remains frozen.
These contrasting results suggest that the benefit of adaptation is task-dependent.

\subsection{Pretraining ablations}
\label{app:pretrain_ablations}
\subsubsection{Contrastive pretraining strategy}
\label{app:router_vs_random_pair}
We assess the benefit of combining FM representations within each contrastive view by comparing FM-subset routing with cross-FM random-pair pretraining adapted from COBRA~\citep{lenz2025cobra}.
The baseline choose two different randomly selected FMs for contrastive views, whereas FM-subset routing adaptively combines four sampled FMs per view.
Both models are pretrained on MRNet using the following FMs: DINOv2, DINOv3, RAD-DINO, MedSigLIP, BiomedCLIP, Ark, MRI-CORE, MedImageInsight, and Curia.
At inference, both models aggregate original MRI-CORE embeddings.
We vary the FMs used to compute attention weights to test whether the pretraining advantage persists across different inference configurations (\tableref{tab:app_router_vs_random_pair}).

\begin{lrbox}{\medslimappendixtablebox}
\setlength{\linewidth}{\textwidth}
\normalfont\normalsize
\renewcommand{\arraystretch}{1.12}
\setlength{\tabcolsep}{4pt}
\begin{tabularx}{\linewidth}{@{}>{\raggedright\arraybackslash}Xcc@{}}
\toprule
 & \multicolumn{2}{c}{AUROC} \\
\cmidrule(l){2-3}
Inference FMs & Cross-FM random pair & FM-subset routing \\
\midrule
MRI-CORE & \(0.704\pm0.055\) & \(\mathbf{0.748\pm0.004}\) \\
MRI-CORE, Curia, MedImageInsight & \(0.727\pm0.004\) & \(\mathbf{0.745\pm0.007}\) \\
All nine pretraining FMs\textsuperscript{\(\dagger\)} & \(0.704\pm0.039\) & \(\mathbf{0.736 \pm 0.010}\) \\
\bottomrule
\end{tabularx}
\end{lrbox}
\begin{table*}[pos=!htbp,width=\textwidth]
\centering
\normalfont\normalsize
\begin{minipage}{\textwidth}
\caption{\textbf{Contrastive pretraining strategies evaluated on MRNet meniscal-tear classification.} All experiments use original MRI-CORE embeddings to aggregate with attention weights derived from the listed inference FMs. Results are reported as mean \(\pm\) standard deviation across 5 folds using sagittal volumes. Bold denotes the higher mean AUROC within each inference configuration.}
\label{tab:app_router_vs_random_pair}
\noindent\makebox[\linewidth][c]{\usebox{\medslimappendixtablebox}}
\par\smallskip
{\normalfont\footnotesize
\hangindent=1.2em\hangafter=1
\noindent\makebox[1.2em][l]{\textsuperscript{\(\dagger\)}}DINOv2, DINOv3, RAD-DINO, MedSigLIP, BiomedCLIP, Ark, MRI-CORE, MedImageInsight, and Curia.\par}
\end{minipage}
\end{table*}

FM-subset routing achieves better downstream performance than random-pair pretraining across all three inference FM subsets.
This improvement suggests that fusing complementary FM features within each contrastive view during pretraining is beneficial.
The comparison changes subset construction and fusion together, so it does not isolate learned weighting.

\subsubsection{Sequence encoder. }
\label{app:encoder_ablation}
We compare Mamba-2 with a Transformer under the same router-based fusion, ABMIL pooling, and inference configuration to assess the choice of sequence encoder.
We then replace ABMIL in the Transformer with a learned CLS token to test whether summarizing the volume within the sequence encoder provides an effective alternative to a separate attention-pooling module.
All three configurations are pretrained on MRNet using the same configurations.

\begin{lrbox}{\medslimappendixtablebox}
\normalfont\normalsize
\renewcommand{\arraystretch}{1.12}
\setlength{\tabcolsep}{8pt}
\begin{tabular}{@{}llrr@{}}
\toprule
Sequence encoder & Slice pooling & Parameters & AUROC \\
\midrule
Mamba-2 & ABMIL & 15.8M & \(0.736 \pm 0.008\) \\
Transformer & ABMIL & 25.7M & \(0.738\pm0.010\) \\
Transformer & CLS & 25.2M & \(0.631\pm0.090\) \\
\bottomrule
\end{tabular}
\end{lrbox}
\begin{table*}[pos=!htbp,width=\textwidth]
\centering
\normalfont\normalsize
\begin{minipage}{\textwidth}
\caption{\textbf{Comparison of sequence encoder architectures.} AUROCs evaluated on MRNet meniscal-tear classification using sagittal volumes are reported as mean \(\pm\) standard deviation across downstream folds. Parameter counts cover only the sequence encoder and slice-pooling module.}
\label{tab:app_mamba_transformer_ablation}
\noindent\makebox[\linewidth][c]{\usebox{\medslimappendixtablebox}}
\par\smallskip
\end{minipage}
\end{table*}

With ABMIL pooling, Mamba-2 achieves mean AUROC comparable to the Transformer while using approximately 38\% fewer parameters in the encoder and pooling module.
ABMIL also outperforms CLS-token pooling within the Transformer configurations.
Together, these findings support Mamba-2 with ABMIL as the default architecture, offering competitive performance with fewer parameters.

\subsubsection{Pretraining FM choice}
\label{app:fm_ablation}

We pretrain MedSliM on MRNet using different FM collections to examine how the choice of pretrained representations affects downstream meniscal-tear classification (\tableref{tab:app_fm_collection_ablation}).
To examine the role of pretraining domain, we compare a radiology-focused collection of FMs pretrained on chest radiographs, CT, or MRI with a biomedical collection that also includes encoders trained across broader biomedical domains.
Alongside these ablations of the FMs’ pretraining data domains, the DINO-family configuration tests contrastive pretraining across feature spaces within a single model family spanning natural-image and radiological domains.

\begin{lrbox}{\medslimappendixtablebox}
\setlength{\linewidth}{\textwidth}
\normalfont\normalsize
\renewcommand{\arraystretch}{1.12}
\setlength{\tabcolsep}{4pt}
\renewcommand{\tabularxcolumn}[1]{m{#1}}
\begin{tabularx}{\linewidth}{@{}>{\raggedright\arraybackslash}m{0.20\linewidth}>{\raggedright\arraybackslash}Xcr@{}}
\toprule
FM collection & Included FMs & \(m / o_{\min} / o_{\max}\) & AUROC \\
\midrule
Radiology-focused & MRI-CORE, Curia, Ark, RAD-DINO & 2 / 0 / 0 & \(0.740 \pm 0.013\) \\
\addlinespace[5pt]
DINO family & DINOv2, DINOv3, RAD-DINO, MRI-CORE, Curia & 3 / 1 / 1 & \(\underline{0.741 \pm 0.010}\) \\
\addlinespace[5pt]
Biomedical excluding\newline CT/MRI-focused FMs\textsuperscript{\(\dagger\)} & RAD-DINO, MedImageInsight, MedSigLIP, BiomedCLIP, Ark & 3 / 1 / 1 & \(0.723 \pm 0.016\) \\
\addlinespace[5pt]
Biomedical & RAD-DINO, MedSigLIP, BiomedCLIP, Ark, MRI-CORE, MedImageInsight, Curia & 3 / 0 / 0 & \(\mathbf{0.743 \pm 0.010}\) \\
\addlinespace[5pt]
Biomedical and\newline natural images & DINOv2, DINOv3, RAD-DINO, MedSigLIP, BiomedCLIP, Ark, MRI-CORE, MedImageInsight, Curia & 3 / 0 / 0 & \(0.736 \pm 0.008\) \\
\bottomrule
\end{tabularx}
\end{lrbox}
\begin{table*}[pos=!htbp,width=\textwidth]
\centering
\normalfont\normalsize
\begin{minipage}{\textwidth}
\caption{\textbf{Comparison of pretraining FM collections.} AUROC for sagittal MRNet meniscal-tear classification is reported as mean \(\pm\) standard deviation across downstream folds. Labels describe collection composition by pretraining domain, with DINO family providing an additional grouping by pretraining approach. All configurations use FM-subset routing and aggregate original MRI-CORE embeddings at inference. \(m\) denotes the number of FMs per view, and \(o_{\min}\) and \(o_{\max}\) specify the minimum and maximum numbers of shared FMs. Bold and underlining indicate the highest and second-highest mean AUROC, respectively.}
\label{tab:app_fm_collection_ablation}
\noindent\makebox[\linewidth][c]{\usebox{\medslimappendixtablebox}}
\par\smallskip
{\normalfont\footnotesize
\hangindent=1.2em\hangafter=1
\noindent\makebox[1.2em][l]{\textsuperscript{\(\dagger\)}}This collection excludes the CT/MRI-focused encoders MRI-CORE and Curia. The remaining FMs are pretrained on chest radiographs or broad biomedical data, which may include CT/MRI images. MRI-CORE is used only for raw aggregation through hybrid-FM inference.\par}
\end{minipage}
\end{table*}

All five collections achieve similar mean AUROCs when original MRI-CORE embeddings are pooled at inference.
This is consistent with MedSliM's FM-agnostic design, which combines cross-FM contrastive learning with adaptive feature fusion.
The hybrid configuration further illustrates this flexibility by using MRI-CORE for aggregation even though it was absent from pretraining.
However, adding DINOv2 and DINOv3 to the biomedical collection yields no further gain, suggesting that larger FM collections are not necessarily better.

The DINO-family collection achieves a competitive mean AUROC of 0.741 despite encoders pretrained across natural and radiological images.
RAD-DINO, MRI-CORE, and Curia are all trained with the DINOv2 self-distillation objective on medical images. 
Curia is initialized from DINOv2 and pretrained further, whereas MRI-CORE~\citep{mricore2025} starts from SAM weights rather than DINOv2 weights.
This shared training objective may make their features easier to align through the adapters during contrastive learning, although we did not test this explanation. 
The biomedical collection has the highest mean (0.743), while the collection excluding CT/MRI-focused FMs has the lowest (0.723).
This modest gap suggests that frozen features aligned with the target imaging domain may remain valuable for feature-space contrastive pretraining.

\subsubsection{Slice sampling and sequence packing}
\label{app:slice_policy_ablation}

During pretraining on MRNet, fastMRI, KMAR-50K, and OAI, we compare subsampling and padding to a fixed input length per series with sequence packing that retains all slices.
Including OAI introduces longer 3D DESS and FLASH acquisitions alongside shorter 2D TSE series, providing substantial variation in slices. 
For example, the sagittal imaging volumes in OAI show severe differences, ranging from 29 to 176 slices (see \tableref{tab:app_acquisition_characteristics}).

For this knee MRI comparison, the sampling configuration retains the central 80\% of each series and uses 32-slice inputs, following the subsampling, padding, and masking procedure described in \secref{sec:implementation}.
The packed configuration processes complete series without cropping, subsampling, or padding.
Both runs use the same pretraining settings except for slice processing.
Evaluation uses sagittal MRNet meniscal-tear classification with all FMs for attention computation, and original MRI-CORE embeddings for aggregation.
Both models use entire slice sequences during downstream evaluation, with shorter sequences zero-padded within each batch and excluded from attention aggregation.

\begin{lrbox}{\medslimappendixtablebox}
\setlength{\linewidth}{0.75\textwidth}
\normalfont\normalsize
\renewcommand{\arraystretch}{1.12}
\setlength{\tabcolsep}{4pt}
\begin{tabularx}{\linewidth}{@{}>{\raggedright\arraybackslash}Xcr@{}}
\toprule
Slice sequence processing & Pretraining time & AUROC \\
\midrule
Central 80\% crop, 32 slices & 9 h & \(\mathbf{0.762\pm0.009}\) \\
Packed sequences, all slices & 20 h & \(0.751\pm0.016\) \\
\bottomrule
\end{tabularx}
\end{lrbox}
\begin{table*}[pos=!htbp,width=\textwidth]
\centering
\normalfont\normalsize
\begin{minipage}{\textwidth}
\caption{\textbf{Comparison of different slice processing during pretraining.} Results are AUROC (mean \(\pm\) standard deviation across downstream folds) for sagittal MRNet meniscal-tear classification and wall-clock pretraining time using the same hardware. Bold indicates the higher mean AUROC.}
\label{tab:app_slice_sampling}
\noindent\makebox[\linewidth][c]{\usebox{\medslimappendixtablebox}}
\par\smallskip
{\normalfont\footnotesize
\noindent The policies change anatomical coverage and sequence length as well as batching. The timing comparison therefore does not isolate packing overhead or establish an encoder-level speed advantage.\par}
\end{minipage}
\end{table*}
\FloatBarrier

Central cropping followed by fixed-length subsampling yields a slightly higher AUROC and reduces pretraining time from 20 to 9 h as well.
Using a fixed number of slices simplifies batch construction while reducing the number of slices processed from longer acquisitions.
These results support cropped, fixed-length sampling as a practical approach to efficient pretraining across heterogeneous MRI acquisitions under the evaluated probing settings.

\section{Additional results of downstream evaluation}
\label{app:additional_downstream_evaluation}

This section reports detailed classification results supporting the main evaluation. It also compares with supervised aggregation with AnyMC3D~\citep{liu2026revisiting2dfoundationmodels} and examines fusion across acquisition series.

\subsection{Knee MRI}

\begin{table*}[pos=!htbp,width=\textwidth]
\centering
\normalfont\small
\renewcommand{\arraystretch}{1.14}
\setlength{\tabcolsep}{3pt}
\begin{minipage}{\textwidth}
\caption{\textbf{ACL grading performance by severity on kneeMRI.} Per-grade one-versus-rest AUROC and macro AUROC are reported from a single test pass per fitted classifier. Values are AUROC \(\pm\) sample standard deviation from 1,000 bootstrap resamples of the same 183 test examinations (seed 42). Bold and underlining indicate the highest and second-highest AUROC per row, respectively.}
\label{tab:app_kneemri_per_class}
\begin{tabularx}{\linewidth}{@{}>{\raggedright\arraybackslash}m{0.18\linewidth}*{6}{>{\centering\arraybackslash}X}@{}}
\toprule
\multirow{2}{*}{ACL grade} & \multicolumn{6}{c}{Model} \\
\cmidrule(l){2-7}
 & MRNet & MST & 3DINO &  MedSliM\textsubscript{single} & MedSliM\textsubscript{multi} & MedSliM\textsubscript{hybrid} \\
\midrule
Healthy & \(0.776\pm0.042\) & \(0.653\pm0.048\) & \(0.752\pm0.046\) & \(\underline{0.799\pm0.039}\) & \(0.787\pm0.041\) & \(\mathbf{0.814\pm0.041}\) \\
Partial tear & \(0.730\pm0.049\) & \(0.610\pm0.051\) & \(0.708\pm0.055\) & \(\mathbf{0.752\pm0.050}\) & \(0.719\pm0.054\) & \(\underline{0.749\pm0.052}\) \\
Complete tear & \(0.792\pm0.087\) & \(0.670\pm0.106\) & \(0.734\pm0.091\) & \(0.820\pm0.064\) & \(\underline{0.846\pm0.059}\) & \(\mathbf{0.852\pm0.072}\) \\
\midrule
Macro AUROC & \(0.766\pm0.042\) & \(0.644\pm0.050\) & \(0.731\pm0.045\) & \(\underline{0.790\pm0.036}\) & \(0.784\pm0.036\) & \(\mathbf{0.805\pm0.038}\) \\
\bottomrule
\end{tabularx}
\end{minipage}
\end{table*}

\begin{table*}[pos=!htbp,width=\textwidth]
\centering
\normalfont\small
\renewcommand{\arraystretch}{1.16}
\setlength{\tabcolsep}{4pt}
\begin{minipage}{\textwidth}
\caption{\textbf{Pairwise AUROC comparisons for kneeMRI ACL grading.} Two-sided paired permutation tests use 10,000 permutations of the same test-set predictions used for the reported AUROC scores. The upper triangle reports all pairwise \(p\)-values. Bold indicates nominal \(p<0.05\).}
\label{tab:app_pvalues_kneemri}
\begin{tabularx}{\linewidth}{@{}>{\raggedright\arraybackslash}X*{5}{>{\centering\arraybackslash}X}@{}}
\toprule
Model & MST & 3DINO & MedSliM\textsubscript{single} & MedSliM\textsubscript{multi} & MedSliM\textsubscript{hybrid} \\
\midrule
MRNet & \(0.120\) & \(0.479\) & \(0.651\) & \(0.746\) & \(0.511\) \\
MST & -- & \(0.224\) & \(\mathbf{0.015}\) & \(\mathbf{0.013}\) & \(\mathbf{0.003}\) \\
3DINO & -- & -- & \(0.314\) & \(0.388\) & \(0.235\) \\
MedSliM\textsubscript{single} & -- & -- & -- & \(0.731\) & \(0.486\) \\
MedSliM\textsubscript{multi} & -- & -- & -- & -- & \(0.417\) \\
\bottomrule
\end{tabularx}
\end{minipage}
\end{table*}

\begin{figure*}[pos=!htbp]
\centering
\includegraphics[width=\textwidth]{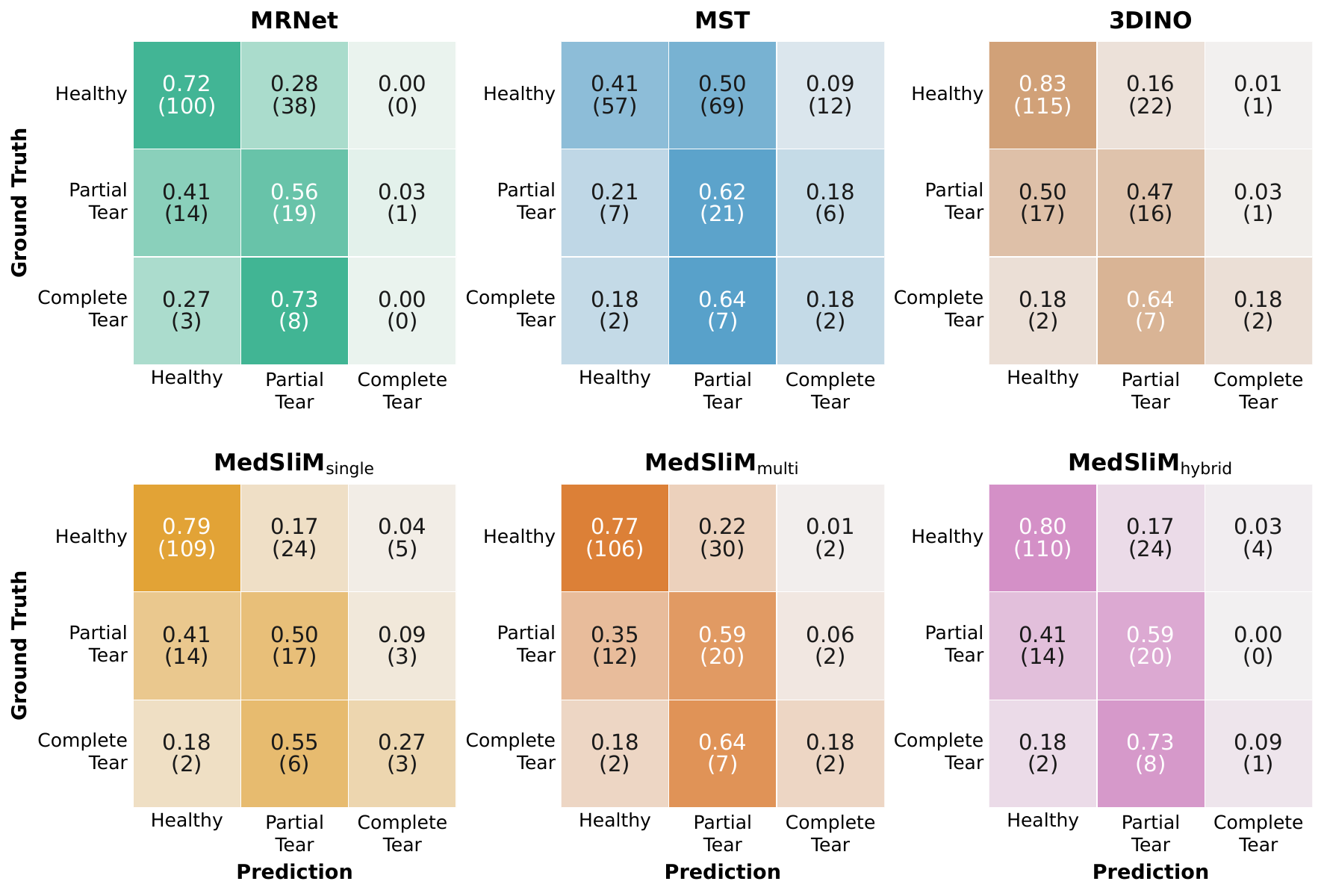}
\caption{\textbf{Confusion matrices for ACL grading on kneeMRI.} The 183 test volumes comprise 138 healthy knees, 34 partial tears, and 11 complete tears. Rows denote true grades and columns predicted grades. Values are row-normalized, with case counts in parentheses. Decision thresholds are selected using Youden's index on validation data.  MedSliM\textsubscript{single},  MedSliM\textsubscript{multi}, and MedSliM\textsubscript{hybrid} denote single-FM, multi-FM, and hybrid-FM inference, respectively.}
\label{fig:app_kneemri_confusion}
\end{figure*}

\begin{table*}[pos=!htbp,width=\textwidth]
\centering
\normalfont\small
\renewcommand{\arraystretch}{1.16}
\setlength{\tabcolsep}{3pt}
\begin{minipage}{\textwidth}
\caption{\textbf{SKM-TEA classification by echo and pathology.} Results are AUROC \(\pm\) standard deviation from 1,000 patient-level bootstrap resamples of 36 test scans. Bold and underlining indicate the highest and second-highest AUROC within each echo. MedSliM\textsubscript{single}, MedSliM\textsubscript{multi} and MedSliM\textsubscript{hybrid} denote single-FM, multi-FM, and hybrid-FM inference.}
\label{tab:app_skmtea_echo_results}
\begin{tabularx}{\linewidth}{@{}>{\raggedright\arraybackslash}m{0.09\linewidth}>{\raggedright\arraybackslash}m{0.13\linewidth}*{5}{>{\centering\arraybackslash}X}@{}}
\toprule
Echo & Model & \mbox{Meniscal tear} & \mbox{Ligament tear} & \mbox{Cartilage lesion} & Effusion & \mbox{Macro AUROC} \\
\midrule
DESS E1 & MRNet & \(0.565\pm0.104\) & \(\mathbf{0.605\pm0.103}\) & \(0.549\pm0.115\) & \(0.670\pm0.135\) & \(0.597\pm0.063\) \\
 & MST & \(0.581\pm0.104\) & \(\underline{0.595\pm0.099}\) & \(0.433\pm0.098\) & \(0.478\pm0.155\) & \(0.522\pm0.058\) \\
 & 3DINO & \(0.573\pm0.100\) & \(0.452\pm0.106\) & \(\mathbf{0.771\pm0.079}\) & \(\mathbf{0.793\pm0.083}\) & \(0.647\pm0.049\) \\
 & MedSliM\textsubscript{single} & \(\mathbf{0.776\pm0.078}\) & \(\underline{0.595\pm0.110}\) & \(0.360\pm0.101\) & \(0.655\pm0.101\) & \(0.597\pm0.041\) \\
 & MedSliM\textsubscript{multi} & \(\underline{0.750\pm0.082}\) & \(0.548\pm0.104\) & \(0.527\pm0.108\) & \(\underline{0.773\pm0.090}\) & \(\underline{0.650\pm0.049}\) \\
 & MedSliM\textsubscript{hybrid} & \(0.698\pm0.088\) & \(0.548\pm0.103\) & \(\underline{0.622\pm0.098}\) & \(0.749\pm0.137\) & \(\mathbf{0.654\pm0.052}\) \\
\midrule
DESS E2 & MRNet & \(0.630\pm0.095\) & \(\mathbf{0.652\pm0.102}\) & \(0.629\pm0.115\) & \(\mathbf{0.951\pm0.037}\) & \(\mathbf{0.715\pm0.053}\) \\
 & MST & \(0.578\pm0.105\) & \(\underline{0.585\pm0.099}\) & \(0.567\pm0.119\) & \(0.685\pm0.135\) & \(0.604\pm0.063\) \\
 & 3DINO & \(0.584\pm0.099\) & \(0.488\pm0.101\) & \(\underline{0.633\pm0.106}\) & \(0.788\pm0.082\) & \(0.623\pm0.060\) \\
 & MedSliM\textsubscript{single} & \(\underline{0.672\pm0.087}\) & \(0.565\pm0.103\) & \(0.575\pm0.097\) & \(0.872\pm0.063\) & \(\underline{0.671\pm0.048}\) \\
 & MedSliM\textsubscript{multi} & \(\mathbf{0.727\pm0.082}\) & \(0.508\pm0.102\) & \(0.531\pm0.099\) & \(\underline{0.877\pm0.062}\) & \(0.661\pm0.046\) \\
 & MedSliM\textsubscript{hybrid} & \(0.594\pm0.096\) & \(0.542\pm0.099\) & \(\mathbf{0.691\pm0.090}\) & \(0.828\pm0.109\) & \(0.664\pm0.044\) \\
\bottomrule
\end{tabularx}
\end{minipage}
\end{table*}

\begin{figure*}[pos=!htbp]
\centering
\includegraphics[width=\textwidth]{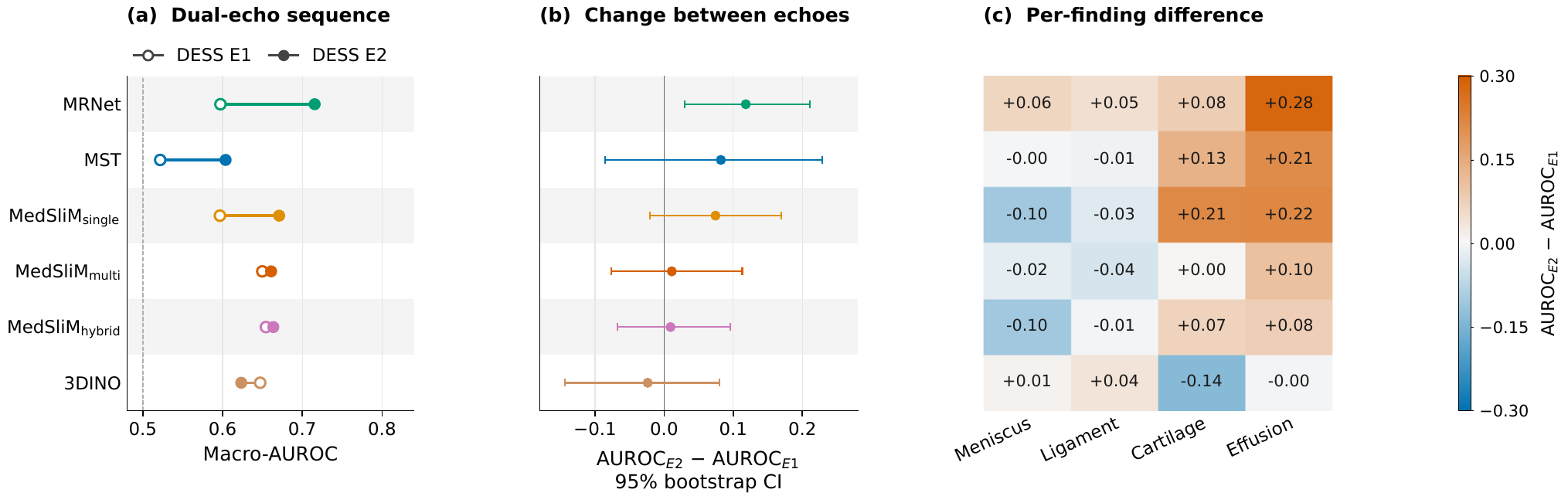}
\caption{\textbf{Changes in SKM-TEA classification between qDESS echoes.} (a) Macro AUROC on DESS E1 and E2. (b) Macro AUROC difference (E2 minus E1) with 95\% bootstrap confidence intervals. (c) Per-finding AUROC differences. Both echoes use the same 36 test scans, with models fitted separately per echo. MedSliM\textsubscript{single}, MedSliM\textsubscript{multi}, and MedSliM\textsubscript{hybrid} denote single-FM, multi-FM, and hybrid-FM inference, respectively.}
\label{fig:skmtea_echo_change}
\end{figure*}

\begin{table*}[pos=!htbp,width=\textwidth]
\centering
\normalfont\small
\renewcommand{\arraystretch}{1.16}
\setlength{\tabcolsep}{4pt}
\begin{minipage}{\textwidth}
\caption{\textbf{Pairwise macro-AUROC comparisons on SKM-TEA.} Two-sided paired permutation tests use 10,000 permutations of the same test-set predictions used for the reported AUROC scores. The upper triangle reports all pairwise \(p\)-values. Bold indicates nominal \(p<0.05\).}
\label{tab:app_pvalues_skmtea}
\begin{tabularx}{\linewidth}{@{}>{\raggedright\arraybackslash}X*{5}{>{\centering\arraybackslash}X}@{}}
\toprule
\multicolumn{6}{@{}l@{}}{\textit{DESS E1}} \\
\addlinespace[2pt]
Model & MST & 3DINO & MedSliM\textsubscript{single} & MedSliM\textsubscript{multi} & MedSliM\textsubscript{hybrid} \\
\midrule
MRNet & \(0.515\) & \(0.458\) & \(0.994\) & \(0.546\) & \(0.453\) \\
MST & -- & \(0.091\) & \(0.468\) & \(0.243\) & \(0.234\) \\
3DINO & -- & -- & \(0.447\) & \(0.967\) & \(0.916\) \\
MedSliM\textsubscript{single} & -- & -- & -- & \(0.111\) & \(0.337\) \\
MedSliM\textsubscript{multi} & -- & -- & -- & -- & \(0.934\) \\
\midrule
\multicolumn{6}{@{}l@{}}{\textit{DESS E2}} \\
\addlinespace[2pt]
Model & MST & 3DINO & MedSliM\textsubscript{single} & MedSliM\textsubscript{multi} & MedSliM\textsubscript{hybrid} \\
\midrule
MRNet & \(0.258\) & \(0.252\) & \(0.559\) & \(0.479\) & \(0.458\) \\
MST & -- & \(0.811\) & \(0.518\) & \(0.573\) & \(0.555\) \\
3DINO & -- & -- & \(0.555\) & \(0.653\) & \(0.627\) \\
MedSliM\textsubscript{single} & -- & -- & -- & \(0.726\) & \(0.854\) \\
MedSliM\textsubscript{multi} & -- & -- & -- & -- & \(0.946\) \\
\bottomrule
\end{tabularx}
\end{minipage}
\end{table*}
\FloatBarrier

\subsection{Chest CT}
\label{app:chest_ct_summary}

\begin{figure*}[pos=!htbp]
\centering
\includegraphics[width=\textwidth]{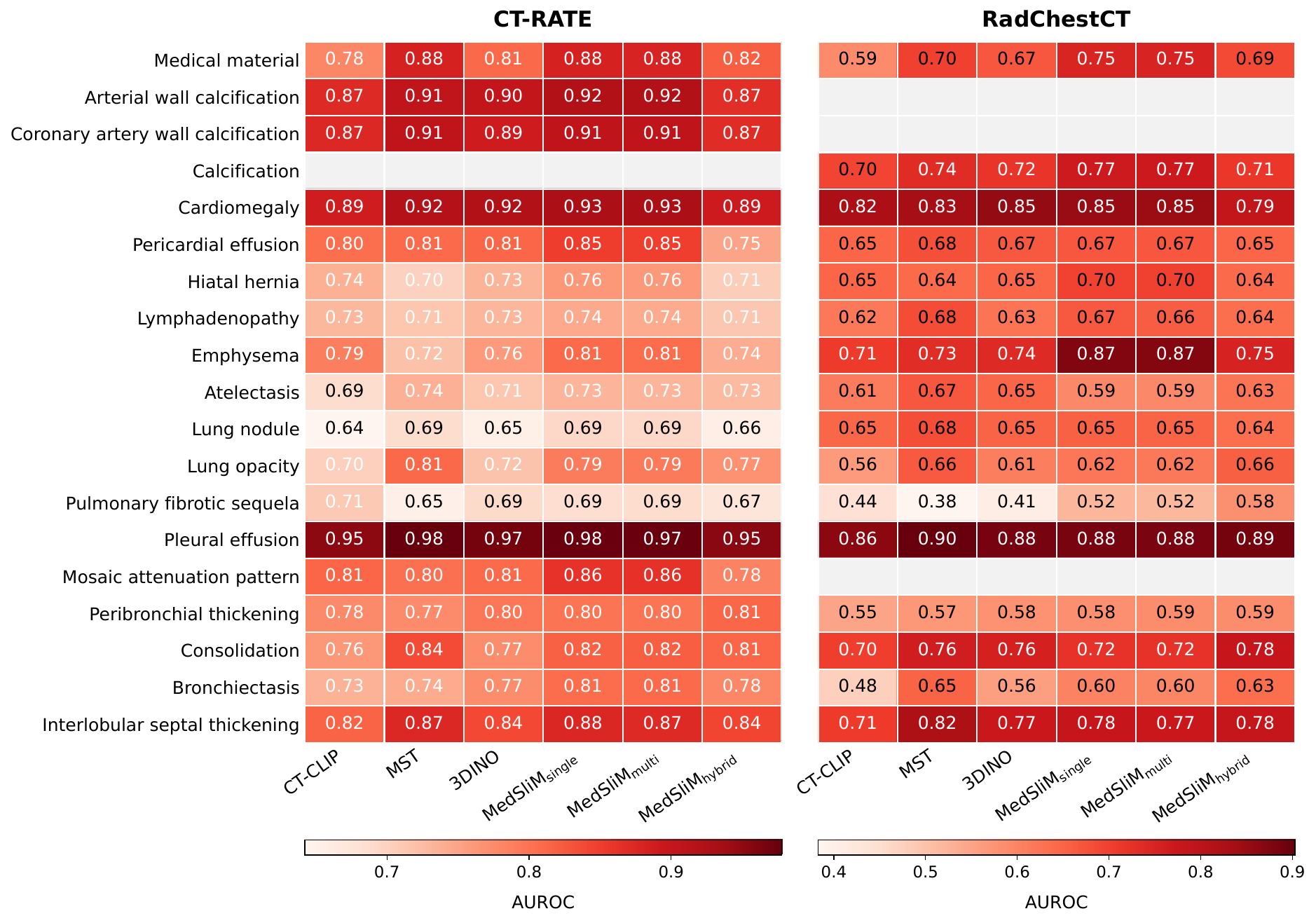}
\caption{\textbf{Per-finding AUROC on CT-RATE and RadChestCT.} Heatmaps report AUROC for 18 CT-RATE findings (606 volumes) and 16 mapped RadChestCT findings (3,630 volumes). RadChestCT evaluation applies CT-RATE-trained classifiers without refitting, with outputs mapped to the available reference labels. Gray cells indicate findings outside each cohort's evaluated label set. Mosaic attenuation is excluded from RadChestCT because no corresponding label is available, while arterial and coronary artery wall calcification outputs are combined into a single calcification prediction using their maximum probability. MedSliM\textsubscript{single}, MedSliM\textsubscript{multi}, and MedSliM\textsubscript{hybrid} denote single-FM, multi-FM, and hybrid-FM inference, respectively.}
\label{fig:app_ct_per_finding}
\end{figure*}

\begin{table*}[pos=!htbp,width=\textwidth]
\centering
\normalfont\small
\renewcommand{\arraystretch}{1.14}
\setlength{\tabcolsep}{3pt}
\begin{minipage}{\textwidth}
\caption{\textbf{Diagnostic performance by category on COVID-CT-MD.} Results are one-versus-rest AUROC on test set along with the standard deviation from 1,000 patient-level bootstrap resamples of 61 test volumes. CAP denotes community-acquired pneumonia. Bold and underlining indicate the highest and second-highest mean AUROC within each diagnosis, respectively.}
\label{tab:app_covid_per_class}
\begin{tabularx}{\linewidth}{@{}>{\raggedright\arraybackslash}m{0.25\linewidth}*{6}{>{\centering\arraybackslash}X}@{}}
\toprule
\multirow{2}{*}{Diagnosis} & \multicolumn{6}{c}{Model} \\
\cmidrule(l){2-7}
 & CT-CLIP & MST & 3DINO &  MedSliM\textsubscript{single} & MedSliM\textsubscript{multi} & MedSliM\textsubscript{hybrid} \\
\midrule
Normal & \(0.741\pm0.061\) & \(\mathbf{0.952\pm0.026}\) & \(0.862\pm0.047\) & \(0.862\pm0.052\) & \(0.862\pm0.052\) & \(\underline{0.946\pm0.027}\) \\
CAP & \(0.842\pm0.053\) & \(0.796\pm0.084\) & \(0.900\pm0.053\) & \(\underline{0.925\pm0.041}\) & \(\mathbf{0.932\pm0.040}\) & \(0.866\pm0.061\) \\
COVID-19 & \(0.707\pm0.066\) & \(\mathbf{0.889\pm0.049}\) & \(0.849\pm0.051\) & \(0.844\pm0.053\) & \(0.847\pm0.052\) & \(\underline{0.863\pm0.051}\) \\
\bottomrule
\end{tabularx}
\end{minipage}
\end{table*}

\begin{table*}[pos=!htbp,width=\textwidth]
\centering
\normalfont\small
\renewcommand{\arraystretch}{1.16}
\setlength{\tabcolsep}{4pt}
\begin{minipage}{\textwidth}
\caption{\textbf{Statistical significance on RadChestCT.} Two-sided paired permutation tests use 10,000 permutations of the same test-set predictions used for the reported AUROC scores. The upper triangle reports all pairwise \(p\)-values. Bold indicates nominal \(p<0.05\).}
\label{tab:app_pvalues_radchestct}
\begin{tabularx}{\linewidth}{@{}>{\raggedright\arraybackslash}X*{5}{>{\centering\arraybackslash}X}@{}}
\toprule
Model & MST & 3DINO & MedSliM\textsubscript{single} & MedSliM\textsubscript{multi} & MedSliM\textsubscript{hybrid} \\
\midrule
CT-CLIP & \(\mathbf{<0.001}\) & \(\mathbf{<0.001}\) & \(\mathbf{<0.001}\) & \(\mathbf{<0.001}\) & \(\mathbf{<0.001}\) \\
MST & -- & \(\mathbf{<0.001}\) & \(0.074\) & \(0.162\) & \(0.190\) \\
3DINO & -- & -- & \(\mathbf{<0.001}\) & \(\mathbf{<0.001}\) & \(\mathbf{0.002}\) \\
MedSliM\textsubscript{single} & -- & -- & -- & \(\mathbf{0.002}\) & \(\mathbf{<0.001}\) \\
MedSliM\textsubscript{multi} & -- & -- & -- & -- & \(\mathbf{0.002}\) \\
\bottomrule
\end{tabularx}
\end{minipage}
\end{table*}

\begin{table*}[pos=!htbp,width=\textwidth]
\centering
\normalfont\small
\renewcommand{\arraystretch}{1.16}
\setlength{\tabcolsep}{4pt}
\begin{minipage}{\textwidth}
\caption{\textbf{Statistical significance on CT-RATE.} Two-sided paired permutation tests use 10,000 permutations of predictions on 606 test volumes. The upper triangle reports all pairwise \(p\)-values. Bold indicates nominal \(p<0.05\).}
\label{tab:app_pvalues_ctrate}
\begin{tabularx}{\linewidth}{@{}>{\raggedright\arraybackslash}X*{5}{>{\centering\arraybackslash}X}@{}}
\toprule
Model & MST & 3DINO & MedSliM\textsubscript{single} & MedSliM\textsubscript{multi} & MedSliM\textsubscript{hybrid} \\
\midrule
CT-CLIP & \(0.159\) & \(\mathbf{0.014}\) & \(\mathbf{<0.001}\) & \(\mathbf{<0.001}\) & \(0.653\) \\
MST & -- & \(0.545\) & \(\mathbf{0.001}\) & \(\mathbf{<0.001}\) & \(\mathbf{0.034}\) \\
3DINO & -- & -- & \(\mathbf{<0.001}\) & \(\mathbf{<0.001}\) & \(0.500\) \\
MedSliM\textsubscript{single} & -- & -- & -- & \(0.963\) & \(\mathbf{<0.001}\) \\
MedSliM\textsubscript{multi} & -- & -- & -- & -- & \(\mathbf{<0.001}\) \\
\bottomrule
\end{tabularx}
\end{minipage}
\end{table*}

\begin{table*}[pos=!htbp,width=\textwidth]
\centering
\normalfont\small
\renewcommand{\arraystretch}{1.16}
\setlength{\tabcolsep}{4pt}
\begin{minipage}{\textwidth}
\caption{\textbf{Statistical significance on COVID-CT-MD.} Two-sided paired permutation tests use 10,000 permutations of the same test-set predictions used for the reported AUROC scores. The upper triangle reports all pairwise \(p\)-values. Bold indicates nominal \(p<0.05\).}
\label{tab:app_pvalues_covid}
\begin{tabularx}{\linewidth}{@{}>{\raggedright\arraybackslash}X*{5}{>{\centering\arraybackslash}X}@{}}
\toprule
Model & MST & 3DINO & MedSliM\textsubscript{single} & MedSliM\textsubscript{multi} & MedSliM\textsubscript{hybrid} \\
\midrule
CT-CLIP & \(\mathbf{0.023}\) & \(\mathbf{0.046}\) & \(\mathbf{0.013}\) & \(\mathbf{0.013}\) & \(\mathbf{0.006}\) \\
MST & -- & \(0.844\) & \(0.973\) & \(0.975\) & \(0.822\) \\
3DINO & -- & -- & \(0.849\) & \(0.784\) & \(0.647\) \\
MedSliM\textsubscript{single} & -- & -- & -- & \(0.477\) & \(0.765\) \\
MedSliM\textsubscript{multi} & -- & -- & -- & -- & \(0.821\) \\
\bottomrule
\end{tabularx}
\end{minipage}
\end{table*}
\FloatBarrier

\subsection{Multi-series fusion}
\label{app:multiseries_fusion_ablation}

We evaluate fusion across the three acquisition planes of MRNet and the two qDESS echoes of SKM-TEA.
Logistic fusion combines predictions from individual series, while query-based attention pooling combines their embeddings.
Both methods are compared with classification using each series alone.
All experiments use the same frozen pretrained MedSliM model with multi-FM inference, MRI-CORE aggregation, and a two-layer MLP classifier.

On MRNet, neither fusion strategy exceeds sagittal-only classification for abnormality detection and ACL tears (\tableref{tab:app_mrnet_fusion}).
For meniscal tears, query-based pooling (0.791) and logistic fusion (0.788) both exceed the best individual plane, coronal imaging (0.785).

\begin{table*}[pos=!htbp,width=\textwidth]
\centering
\normalfont\small
\renewcommand{\arraystretch}{1.16}
\setlength{\tabcolsep}{3pt}
\begin{minipage}{\textwidth}
\caption{\textbf{Single-plane classification and multi-plane fusion on MRNet.} Each configuration uses one classifier evaluated on the same 120 official test examinations. Results are AUROC \(\pm\) sample standard deviation from 1,000 patient-level bootstrap resamples (seed 42). All columns use multi-FM MedSliM with MRI-CORE aggregation. Logistic fusion combines plane-level predictions, and query pooling combines plane embeddings. Bold and underlining indicate the highest and second-highest mean AUROC per row, respectively. }
\label{tab:app_mrnet_fusion}
\renewcommand{\tabularxcolumn}[1]{m{#1}}
\begin{tabularx}{\linewidth}{@{}>{\raggedright\arraybackslash}m{0.20\linewidth}*{5}{>{\centering\arraybackslash}X}@{}}
\toprule
Task & Sagittal & Coronal & Axial & Logistic ensemble & Query-based pooling  \\
\midrule
Abnormality & \(\mathbf{0.924\pm0.025}\) & \(0.861\pm0.044\) & \(0.878\pm0.041\) & \(\underline{0.917\pm0.031}\) & \(0.900\pm0.033\) \\
\addlinespace[4pt]
ACL tear & \(\mathbf{0.915\pm0.025}\) & \(0.820\pm0.039\) & \(0.873\pm0.032\) & \(\underline{0.912\pm0.025}\) & \(0.892\pm0.028\) \\
\addlinespace[4pt]
Meniscal tear & \(0.766\pm0.043\) & \(0.785\pm0.044\) & \(0.756\pm0.046\) & \(\underline{0.788\pm0.043}\) & \(\mathbf{0.791\pm0.042}\) \\
\bottomrule
\end{tabularx}
\end{minipage}
\end{table*}
\FloatBarrier

\paragraph{SKM-TEA.} Logistic fusion slightly increases macro AUROC over E2 (0.670 versus 0.661), while query fusion scores below both echoes (\tableref{tab:app_skmtea_fusion}).
The logistic gain combines improved ligament classification with lower meniscal-tear AUROC than the stronger single echo.

\begin{table*}[pos=!htbp,width=\textwidth]
\centering
\normalfont\small
\renewcommand{\arraystretch}{1.16}
\setlength{\tabcolsep}{3pt}
\begin{minipage}{\textwidth}
\caption{\textbf{Single-echo classification and dual-echo fusion on SKM-TEA.} Results are AUROC \(\pm\) standard deviation estimated from 1,000 patient-level bootstrap resamples of 36 test scans. The same resamples, containing both classes for every finding, are used for macro and per-finding AUROC. Logistic fusion combines predictions from DESS E1 and E2, while query-based pooling combines their embeddings. All results use multi-FM MedSliM. Bold indicates the highest AUROC per row.}
\label{tab:app_skmtea_fusion}
\renewcommand{\tabularxcolumn}[1]{m{#1}}
\begin{tabularx}{\linewidth}{@{}>{\raggedright\arraybackslash}m{0.22\linewidth}*{4}{>{\centering\arraybackslash}X}@{}}
\toprule
Finding & DESS E1 & DESS E2 & Logistic ensemble & Query-based pooling \\
\midrule
Macro AUROC & \(0.650\pm0.049\) & \(0.661\pm0.046\) & \(\mathbf{0.670\pm0.042}\) & \(0.635\pm0.042\) \\
Meniscal tear & \(\mathbf{0.750\pm0.082}\) & \(0.727\pm0.082\) & \(0.688\pm0.090\) & \(0.708\pm0.096\) \\
Ligament tear & \(0.548\pm0.104\) & \(0.508\pm0.102\) & \(\mathbf{0.595\pm0.097}\) & \(0.538\pm0.099\) \\
Cartilage lesion & \(0.527\pm0.108\) & \(\mathbf{0.531\pm0.099}\) & \(0.524\pm0.099\) & \(0.491\pm0.112\) \\
Effusion & \(0.773\pm0.090\) & \(\mathbf{0.877\pm0.062}\) & \(0.872\pm0.067\) & \(0.803\pm0.084\) \\
\bottomrule
\end{tabularx}
\end{minipage}
\end{table*}
\FloatBarrier

\subsection{Interpretability}
\label{app:interpretability}

\begin{figure*}[pos=!htbp]
\centering
\includegraphics[width=0.78\textwidth]{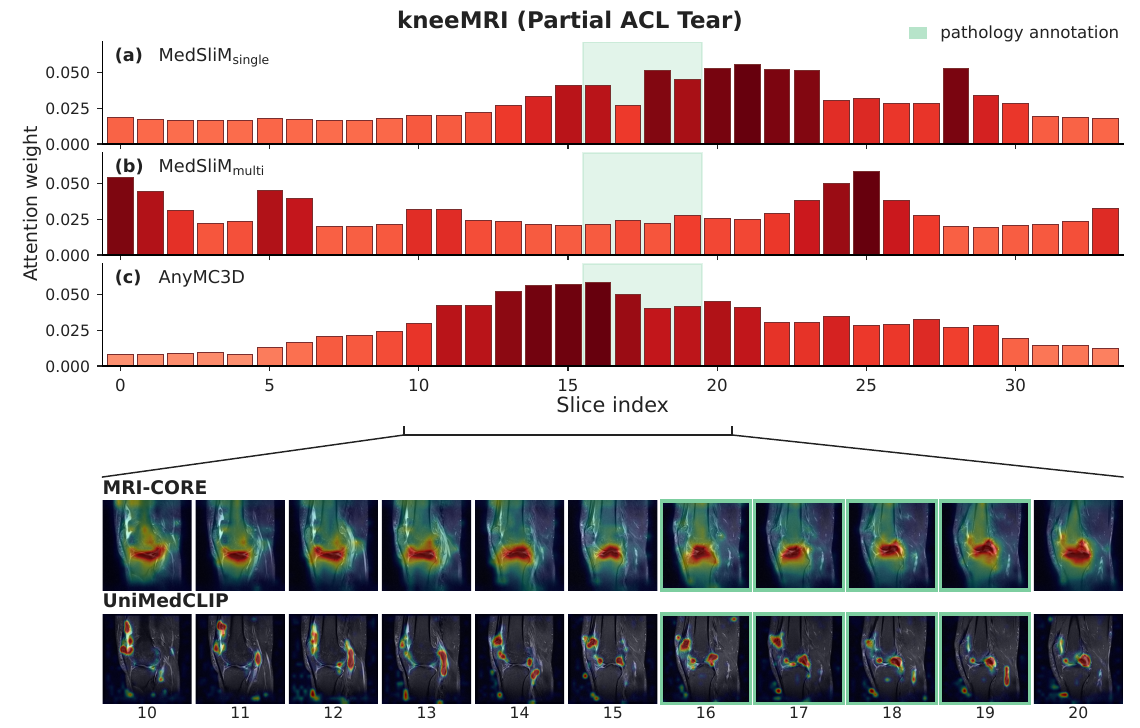}\\[4pt]
\includegraphics[width=0.78\textwidth]{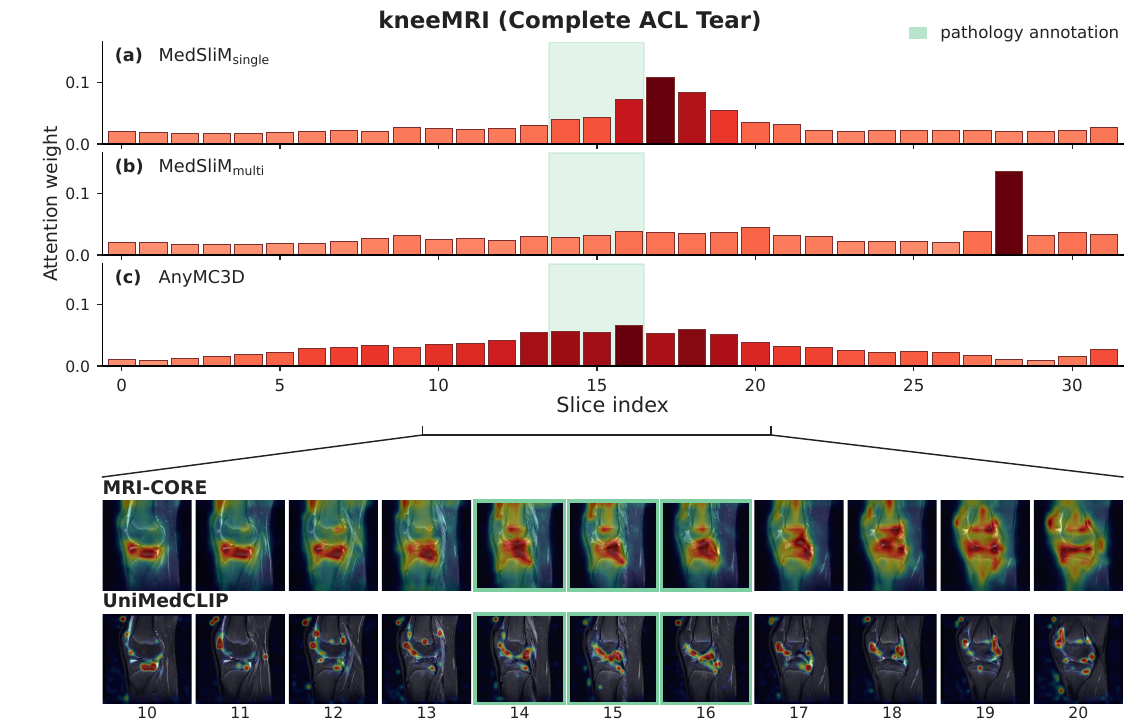}
\caption{\textbf{Slice-attention weights and attention maps on two examinations with partial (top) and complete (bottom) ACL tears on kneeMRI test set.} In each example, (a) and (b) show normalized slice attention weights extracted from ABMIL in MedSliM with single-FM (MRI-CORE) and multi-FM inference, and (c) shows the weights of AnyMC3D, which learns its query pooling from diagnostic labels, on the same features. Green shaded boxes mark the slices annotated as pathological. The maps below each plot show [CLS]-to-patch attention of the frozen MRI-CORE and UniMedCLIP encoders for slices 10 to 20, taken from the last transformer layer and averaged across attention heads.}
\label{fig:app_attention_examples}
\end{figure*}

\figref{fig:app_attention_examples} shows slice-attention weights for two kneeMRI examinations with partial and complete ACL tears, alongside in-plane \texttt{[CLS]}-to-patch-token attention maps from the frozen encoders, and \figref{fig:app_embedding_projection} shows projections of MRNet volume embeddings.

\newlength{\umapw}\newlength{\umaph}\newlength{\umapcut}\newlength{\umapcutb}
\newcommand{\umappanel}[1]{%
  \settowidth{\umapw}{\includegraphics{#1}}\settoheight{\umaph}{\includegraphics{#1}}%
  \setlength{\umapcut}{0.14\umaph}%
  \setlength{\fboxsep}{0pt}\setlength{\fboxrule}{0.4pt}%
  \edef\umapcmd{\noexpand\fcolorbox{gray!60}{white}{\noexpand\includegraphics[width=\the\dimexpr\linewidth-0.8pt\relax,trim=0pt \the\umapcut\space 0pt 0pt,clip]{#1}}}%
  \umapcmd}
\newcommand{\umaplegend}[3]{%
  \settowidth{\umapw}{\includegraphics{#1}}\settoheight{\umaph}{\includegraphics{#1}}%
  \setlength{\umapcut}{#2\umapw}\setlength{\umapcutb}{0.93\umaph}%
  \edef\umapcmd{\noexpand\includegraphics[width=#3,trim=\the\umapcut\space 0.005pt \the\umapcut\space \the\umapcutb,clip]{#1}}%
  \umapcmd}

\begin{figure*}[pos=!htbp]
\centering
\begin{minipage}[t]{0.243\textwidth}\centering\parbox[b][1.5em][b]{\linewidth}{\centering\small\vphantom{\textsubscript{gy}}3DINO}\\[2pt]\umappanel{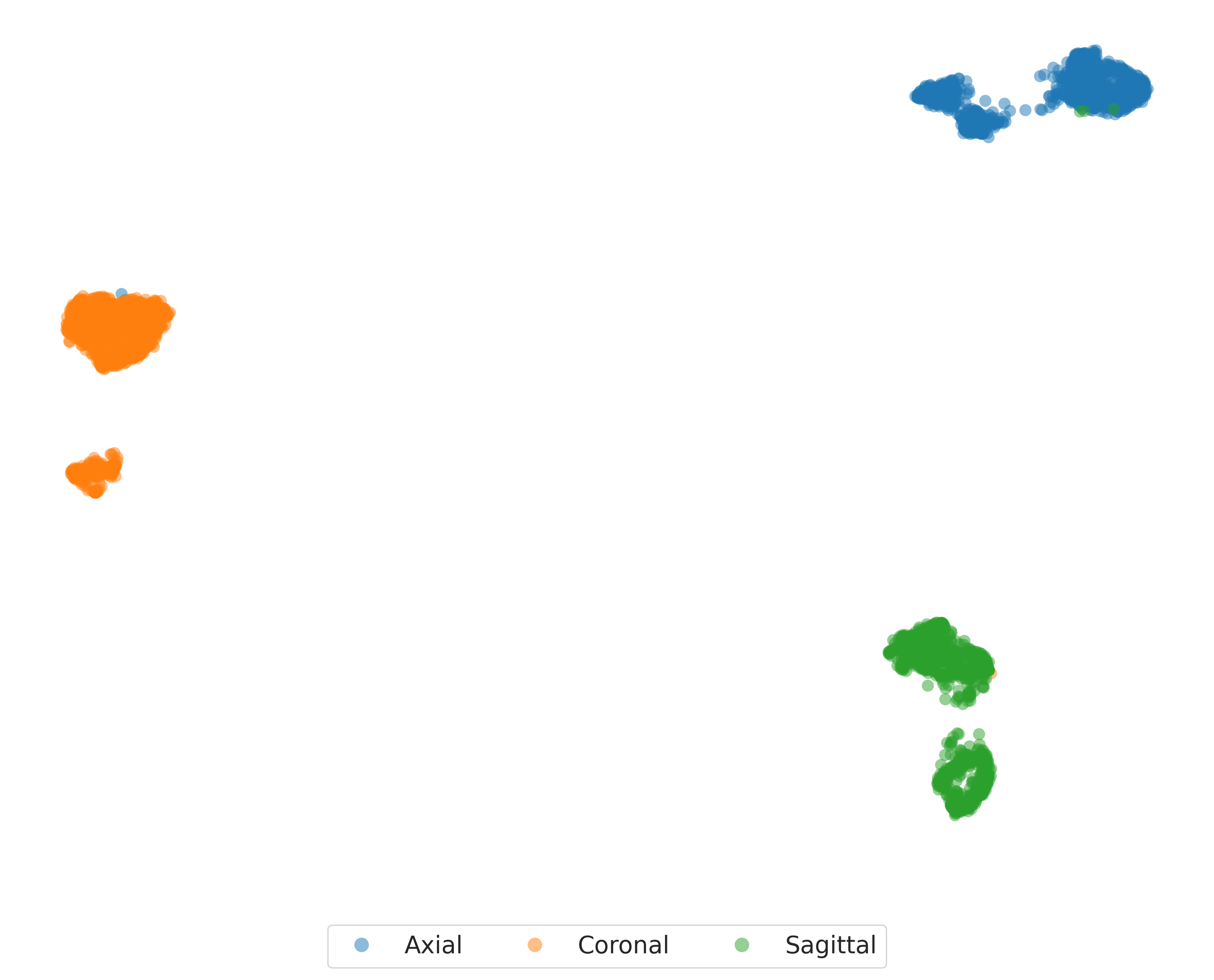}\end{minipage}%
\hfill
\begin{minipage}[t]{0.243\textwidth}\centering\parbox[b][1.5em][b]{\linewidth}{\centering\small\vphantom{\textsubscript{gy}}MedSliM\textsubscript{single}}\\[2pt]\umappanel{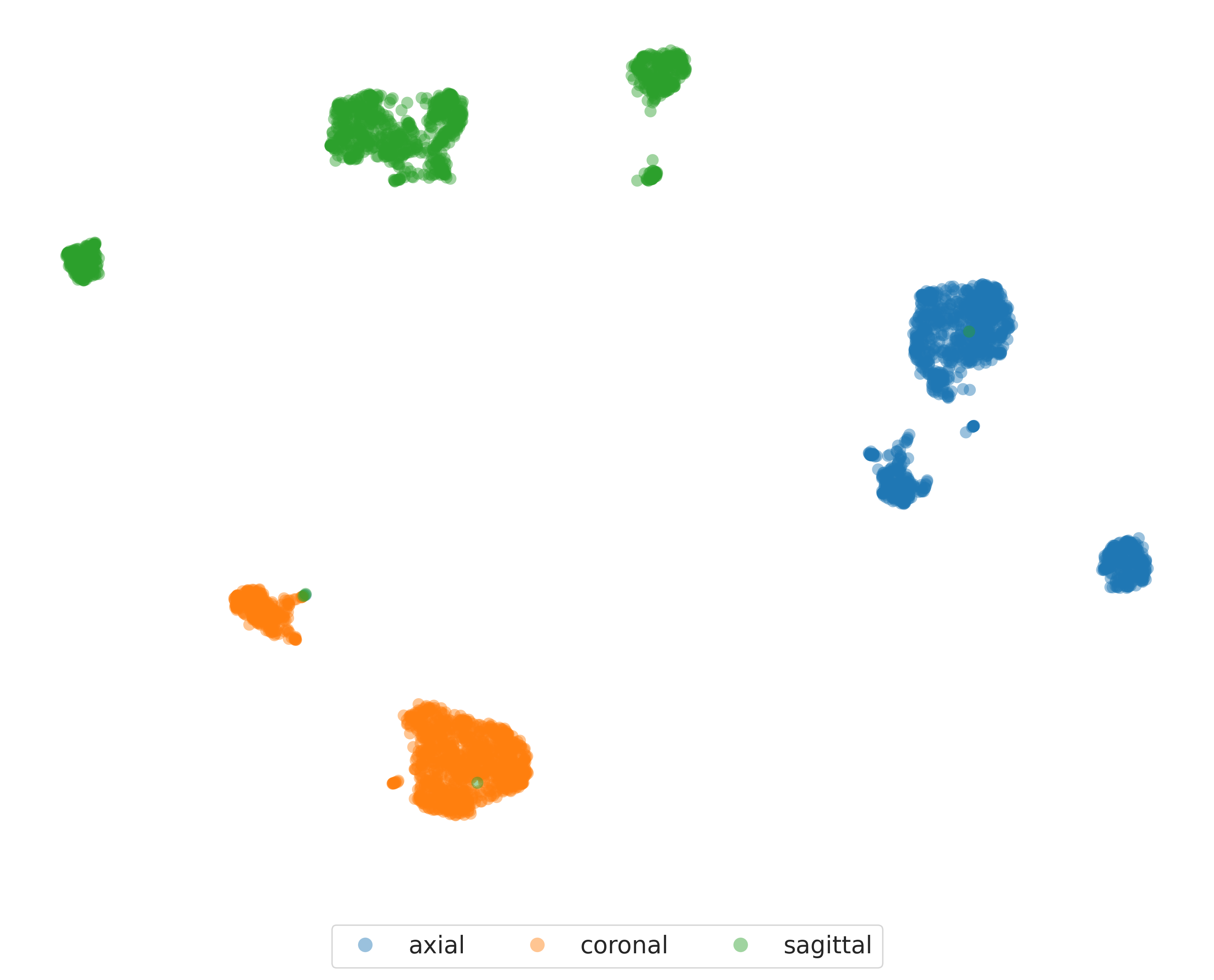}\end{minipage}%
\hfill
\begin{minipage}[t]{0.243\textwidth}\centering\parbox[b][1.5em][b]{\linewidth}{\centering\small\vphantom{\textsubscript{gy}}MedSliM\textsubscript{multi}}\\[2pt]\umappanel{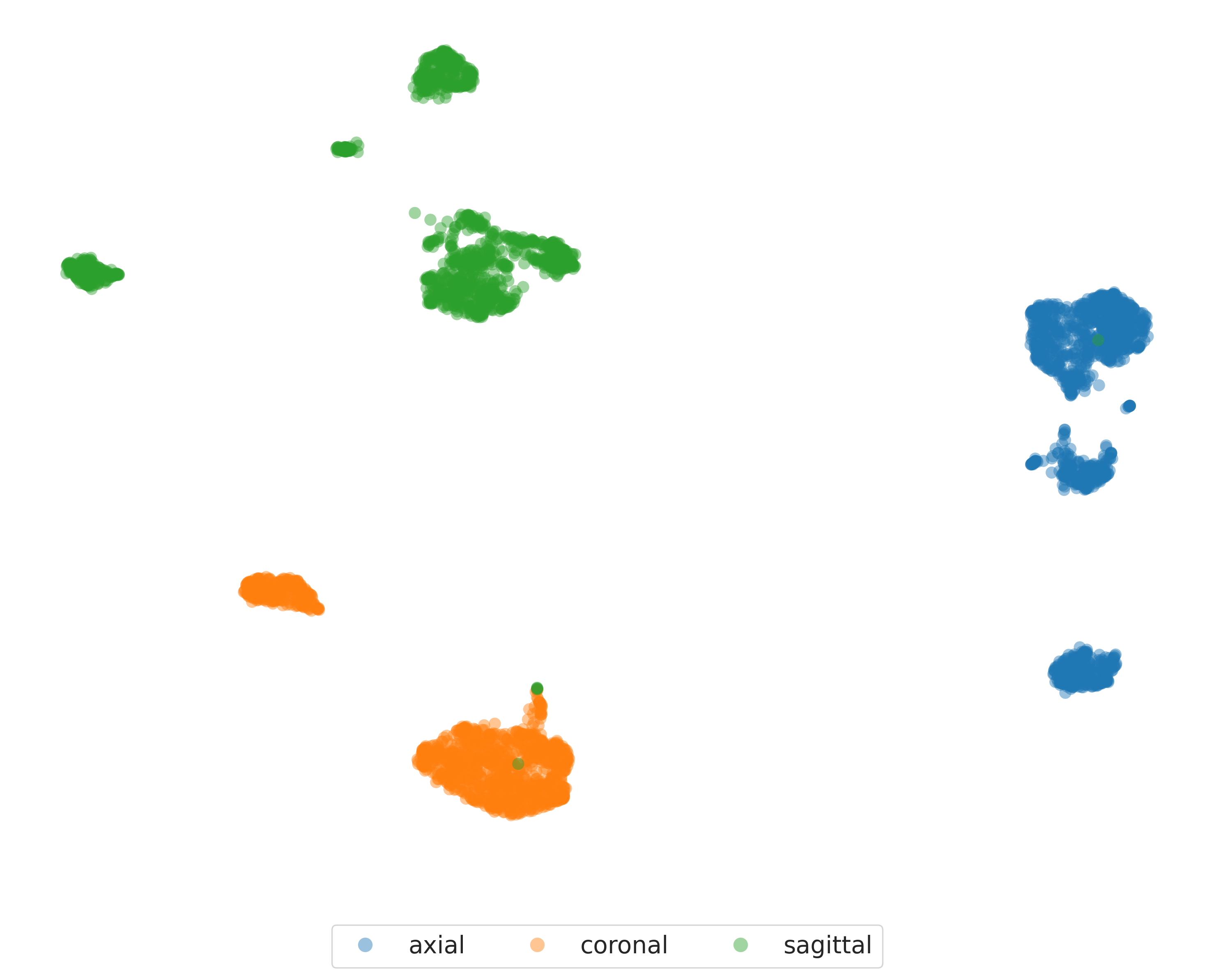}\end{minipage}%
\hfill
\begin{minipage}[t]{0.243\textwidth}\centering\parbox[b][1.5em][b]{\linewidth}{\centering\small\vphantom{\textsubscript{gy}}MedSliM\textsubscript{hybrid}}\\[2pt]\umappanel{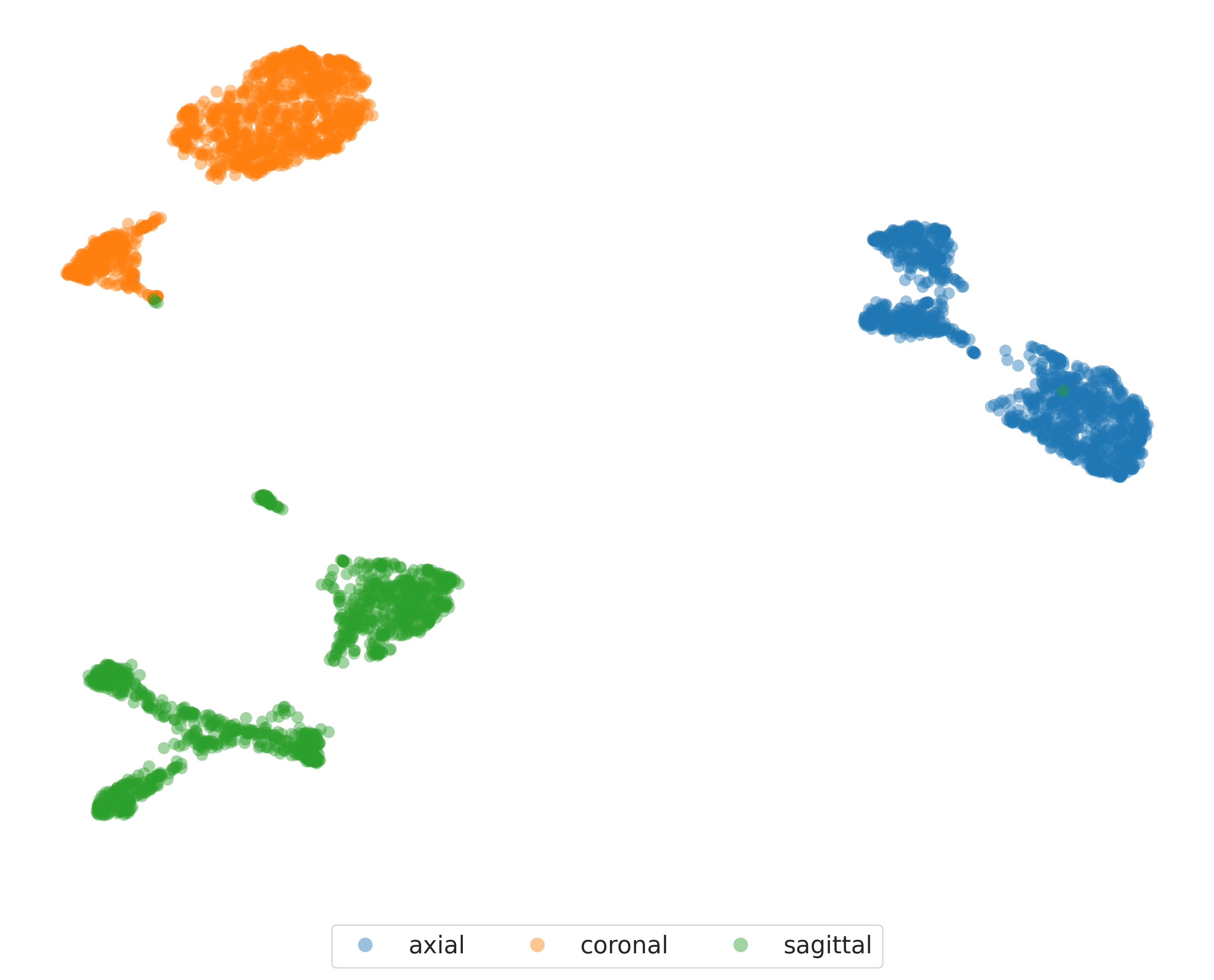}\end{minipage}\\[3pt]
\umaplegend{figures/results/embeddings/3DINO/MRNet-views_umap_embedding.png}{0.265}{0.36\textwidth}\\[2pt]
{\small \textbf{(a)} Colored by view plane.}\\[10pt]
\begin{minipage}[t]{0.243\textwidth}\centering\parbox[b][1.5em][b]{\linewidth}{\centering\small\vphantom{\textsubscript{gy}}3DINO}\\[2pt]\umappanel{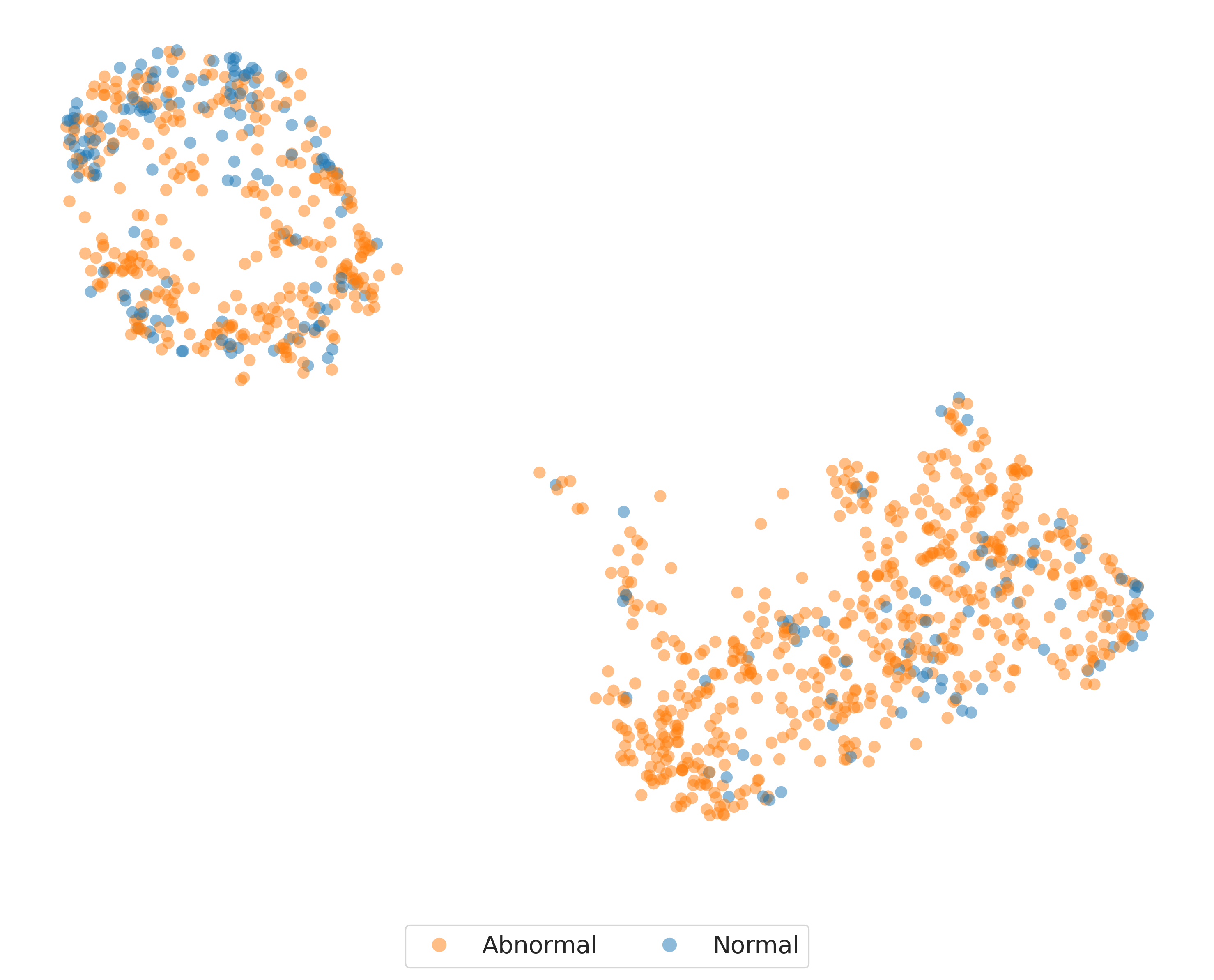}\end{minipage}%
\hfill
\begin{minipage}[t]{0.243\textwidth}\centering\parbox[b][1.5em][b]{\linewidth}{\centering\small\vphantom{\textsubscript{gy}}MedSliM\textsubscript{single}}\\[2pt]\umappanel{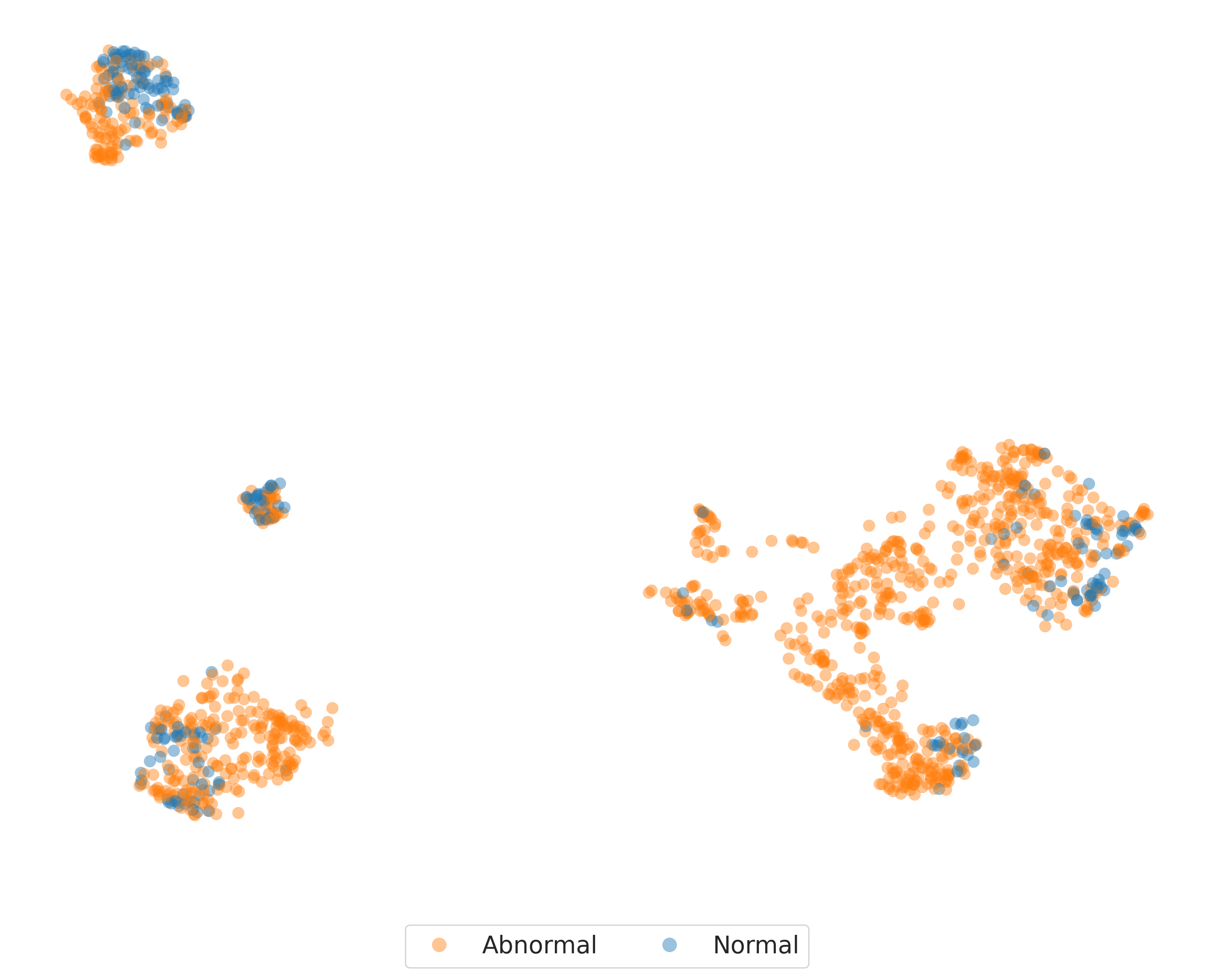}\end{minipage}%
\hfill
\begin{minipage}[t]{0.243\textwidth}\centering\parbox[b][1.5em][b]{\linewidth}{\centering\small\vphantom{\textsubscript{gy}}MedSliM\textsubscript{multi}}\\[2pt]\umappanel{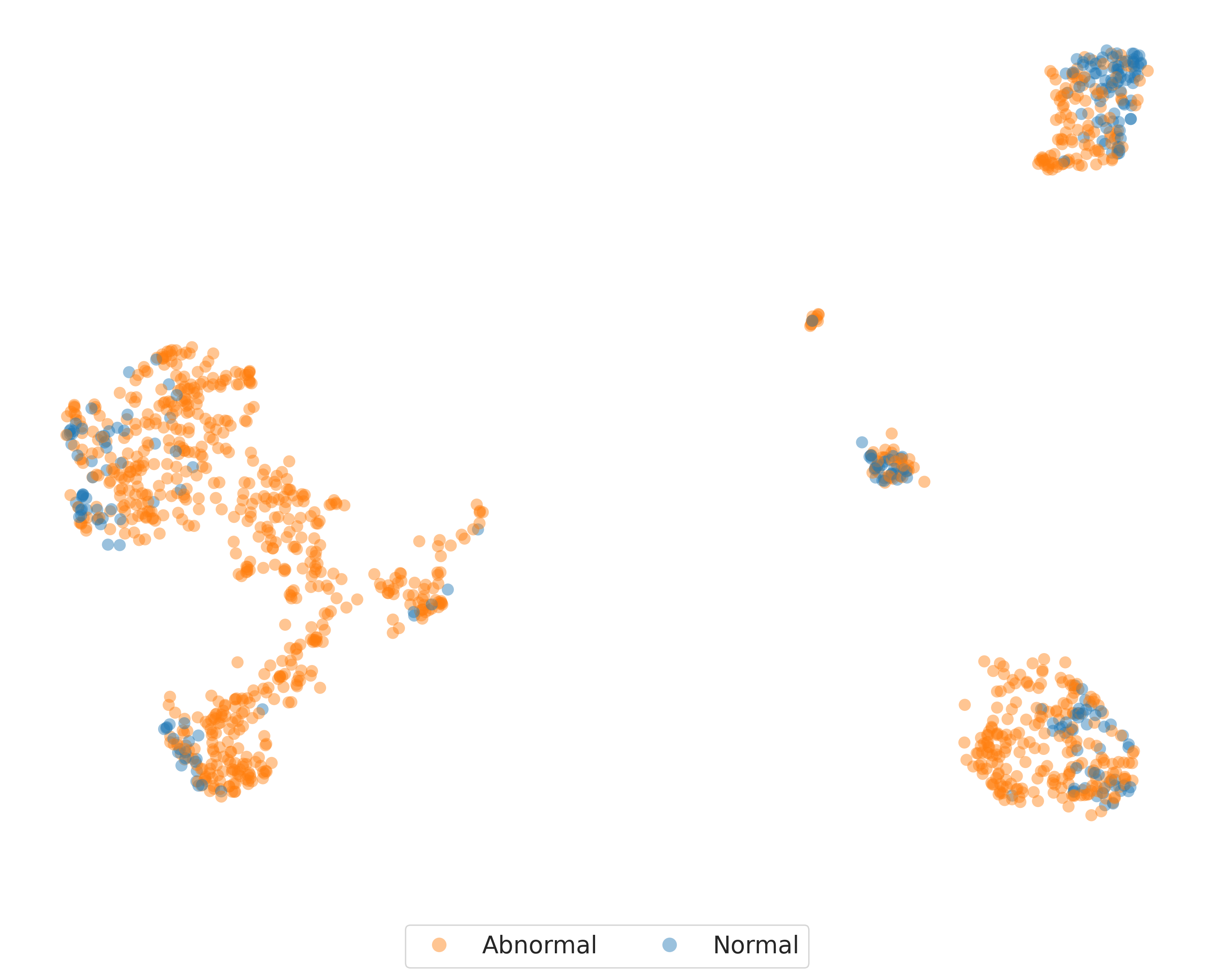}\end{minipage}%
\hfill
\begin{minipage}[t]{0.243\textwidth}\centering\parbox[b][1.5em][b]{\linewidth}{\centering\small\vphantom{\textsubscript{gy}}MedSliM\textsubscript{hybrid}}\\[2pt]\umappanel{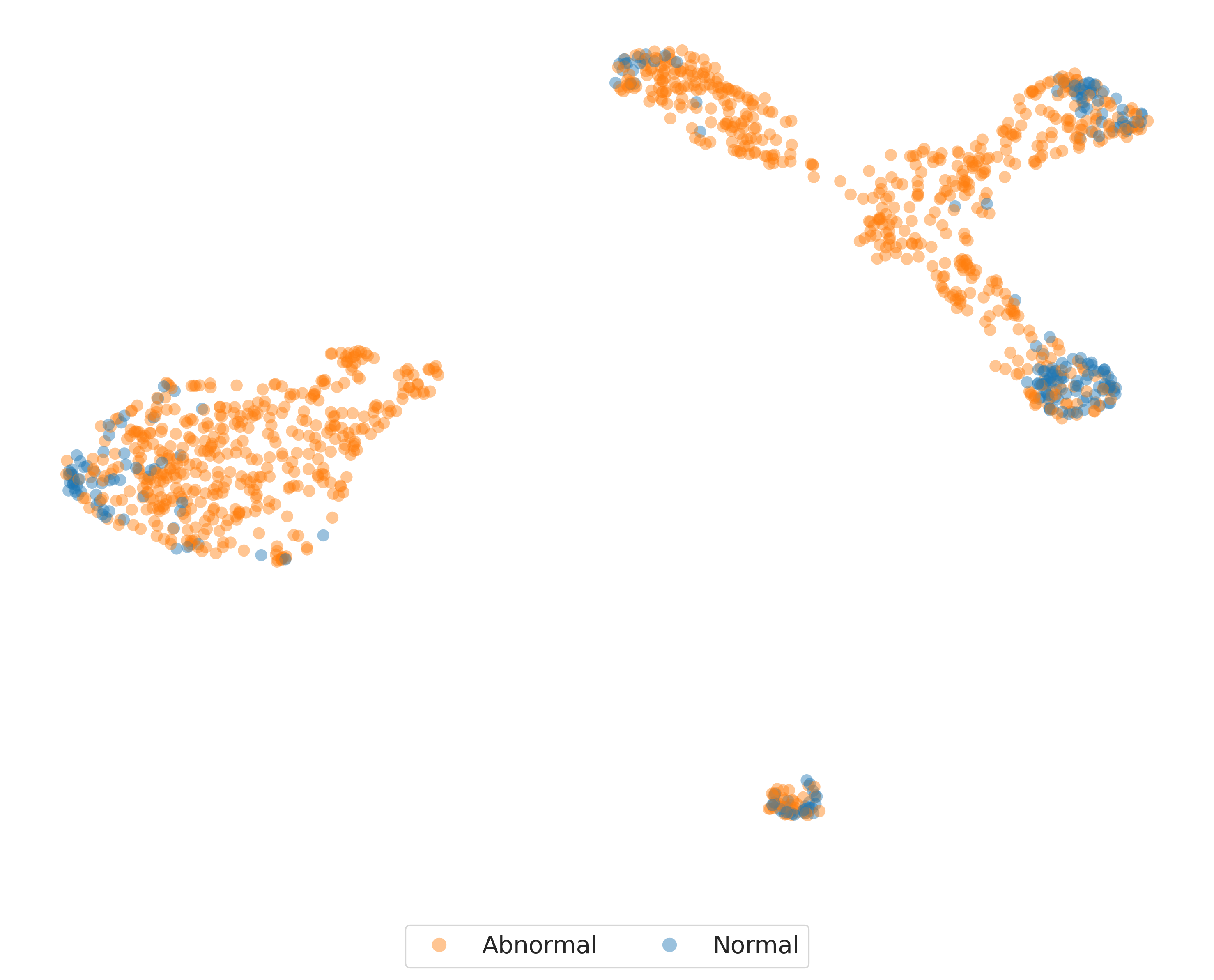}\end{minipage}\\[3pt]
\umaplegend{figures/results/embeddings/3DINO/MRNet-sagittal-abnormal_umap_embedding.png}{0.328}{0.26\textwidth}\\[2pt]
{\small \textbf{(b)} Colored by pathology labels.}
\caption{\textbf{Two-dimensional UMAP projections of MRNet volume embeddings comparing 3DINO with $\text{MedSliM}_{\text{single}}$, $\text{MedSliM}_{\text{multi}}$, and $\text{MedSliM}_{\text{hybrid}}$.} \textbf{(a)} All acquisition planes combined, colored by view plane acquisition (i.e., axial, coronal, and sagittal). \textbf{(b)} Sagittal-plane volumes only, colored by abnormality label (Abnormal vs.\ Normal). All data samples from training and test sets are visualized in this plot. Across all models, embeddings form well-separated clusters by view plane, whereas pathology labels show no clear separation within the sagittal plane.}
\label{fig:app_embedding_projection}
\end{figure*}
\FloatBarrier